\documentclass[10pt]{article} 
\usepackage[preprint]{tmlr}

\usepackage{amsmath,amsfonts,bm}

\def\eqref#1{equation~\ref{#1}}

\def\1{\bm{1}}

\DeclareMathAlphabet{\mathsfit}{\encodingdefault}{\sfdefault}{m}{sl}
\SetMathAlphabet{\mathsfit}{bold}{\encodingdefault}{\sfdefault}{bx}{n}

\usepackage{graphicx}
\usepackage{float}
\usepackage{hyperref}
\usepackage{url}
\usepackage{mathtools}
\usepackage{titletoc}
\usepackage{fontawesome5}
\usepackage{enumitem}
\mathtoolsset{showonlyrefs=true}

\usepackage{amsmath,amssymb,amsthm}
\usepackage[most]{tcolorbox}
\usepackage{xcolor}
\usepackage{booktabs}
\usepackage{tabularx}
\usepackage{array}
\usepackage{float}

\newcommand{\theoryref}[2]{%
    \hyperref[#1]{\S\,\ref*{#1}\enspace #2}%
}
\hypersetup{
    colorlinks=true,
    linkcolor=blue!55!black,
    citecolor=blue!55!black,
    urlcolor=blue!55!black
}

\newtheoremstyle{routingstyle}
  {8pt}             
  {8pt}             
  {\itshape}        
  {}                
  {\bfseries}       
  {.}               
  {0.5em}            
  {}                

\theoremstyle{routingstyle}

\newtheorem{theorem}{Theorem}[section]
\newtheorem{proposition}[theorem]{Proposition}

\newtheorem{corollary}[theorem]{Corollary}

\theoremstyle{definition}
\newtheorem{example}[theorem]{Example}

\theoremstyle{remark}

\definecolor{ExampleBG}{RGB}{246,248,251}
\definecolor{ExampleLine}{RGB}{139,159,181}

\newtcolorbox{examplebox}{
    enhanced,
    breakable,
    colback=ExampleBG,
    colframe=ExampleBG,
    boxrule=0pt,
    borderline west={1.5pt}{0pt}{ExampleLine},
    arc=1pt,
    left=9pt,
    right=9pt,
    top=5pt,
    bottom=5pt,
    before skip=9pt,
    after skip=9pt
}

\title{\centering Three Types of Cost-Aware LLM Routing}

\author{
    \parbox{\textwidth}{
        \centering
        \textbf{Guannan Lai, Gelin Bian, Jun-Peng Jiang, 
        Han-Jia Ye\thanks{Corresponding author.}} \\[3pt]
        \textit{School of Artificial Intelligence, Nanjing University} \\
        \textit{National Key Laboratory for Novel Software Technology, Nanjing University} \\[3pt]
        \texttt{\small \{laign, biangl, jiangjp, yehj\}@lamda.nju.edu.cn}
    }
}

\def\month{MM}  
\def\year{YYYY} 
\def\openreview{\url{https://openreview.net/forum?id=XXXX}} 

\begin{document}

\maketitle
\vspace{-0.7cm}
\begin{center}
    \small
    \href{https://github.com/LAMDA-Model-Reuse/Cost-Aware-LLM-Routing}
    {\faGithub\ \textbf{GitHub}}
    \qquad
    \href{https://lamda-model-reuse.github.io/Cost-Aware-LLM-Routing/}
    {\faTrophy\ \textbf{Leaderboard}}
\end{center}

\begin{abstract}
Achieving comparable or higher levels of intelligence with fewer resources is a central goal of cost-aware artificial intelligence. Large language model (LLM) routing offers a simple and economical way to pursue this goal through dynamic model selection, exploiting heterogeneity in model capabilities and inference costs without modifying model parameters. However, existing cost-aware routing methods often address different economic needs but are described in similar terms and evaluated using similar metrics, making fair comparisons between methods difficult. Here, from an economic perspective, we identify three fundamental types of cost-aware LLM routing according to how inference resources are valued, constrained, and allocated: marginal-cost routing (MCR), individual-cost routing (ICR), and aggregate-cost routing (ACR). MCR weighs quality gains against additional costs, ICR seeks the best response quality within individual budgets, and ACR allocates a shared budget across queries to achieve the best overall response quality. We establish a unified evaluation framework that considers prediction accuracy, quality--cost trade-offs, and metrics tailored to each routing type. Through systematic experiments with eight routing methods using financial costs and estimated energy consumption, we show that methods with similar quality--cost frontiers can differ considerably in how well they meet specific cost objectives. We further characterize the mathematical properties and relationships of the three routing types, identify their conditions of equivalence, and analyze how prediction errors affect routing decisions. Our work aims to restructure the field of cost-aware LLM routing by clarifying its fundamental problems and guiding the design, selection, and evaluation of routing methods according to real-world needs.

\end{abstract}

\section{Introduction}

The advancement of artificial intelligence (AI) should be measured not only by the level of intelligence but also by the resources required to achieve it. As large language models (LLMs) become increasingly capable and widely deployed, their growing resource consumption poses significant economic and environmental challenges. According to the International Energy Agency (IEA), electricity consumption by AI-focused data centers increased by approximately 50\% in 2025, while global data center electricity consumption is projected to nearly double to around 950 TWh by 2030 \citep{iea2026energyai}. The rapid expansion of AI infrastructure also contributes to rising carbon emissions, increased water consumption, and growing pressure on electricity grids \citep{xiao2025environmental}. These challenges highlight the importance of making AI more affordable, environmentally sustainable, and scalable \citep{schwartz2020green,luccioni2024power}.

From this perspective, AI development follows two complementary directions: improving model capabilities and reducing the cost of using them. We refer to the latter as \emph{cost-aware artificial intelligence}, which aims to achieve comparable or even better task performance with fewer resources. This goal has motivated extensive research on reducing financial costs, energy consumption,  and inference latency. Representative methods include knowledge distillation \citep{hinton2015distilling}, model pruning \citep{han2016deep}, quantization \citep{dettmers2022gpt3}, and speculative decoding \citep{leviathan2023speculative}.

Large language model (LLM) routing offers a simple and economical approach to achieving this goal by dynamically selecting an appropriate model for each query without modifying model parameters. LLM routing relies on heterogeneity in model capabilities and inference costs, as well as differences in query difficulty. More capable and expensive models are often unnecessary for simpler queries, while cheaper models may struggle with more challenging ones \citep{arxiv_2308_06077,arxiv_2502_00409}. Previous studies have shown that LLM routing can reduce financial costs while maintaining competitive response quality \citep{arxiv_2406_18665,arxiv_2404_14618} and reduce inference energy consumption \citep{arxiv_2601_17551}.

However, existing cost-aware LLM routing methods differ in how they incorporate cost into routing decisions. Some methods balance predicted response quality against inference cost \citep{arxiv_2502_03261}, while others seek the best response quality within a given budget \citep{arxiv_2405_15130,arxiv_2508_21141}. These methods address different economic needs and therefore follow different decision rules. Yet these different routing problems are often described in similar terms and evaluated using similar metrics. This makes fair comparisons between routing methods difficult and may even lead to conflicting conclusions about which method performs better. It is therefore important to rethink cost-aware LLM routing, clearly define its different problems, and establish appropriate evaluation criteria for each.

\begin{figure}[t]
    \centering
    \includegraphics[width=0.9\linewidth]{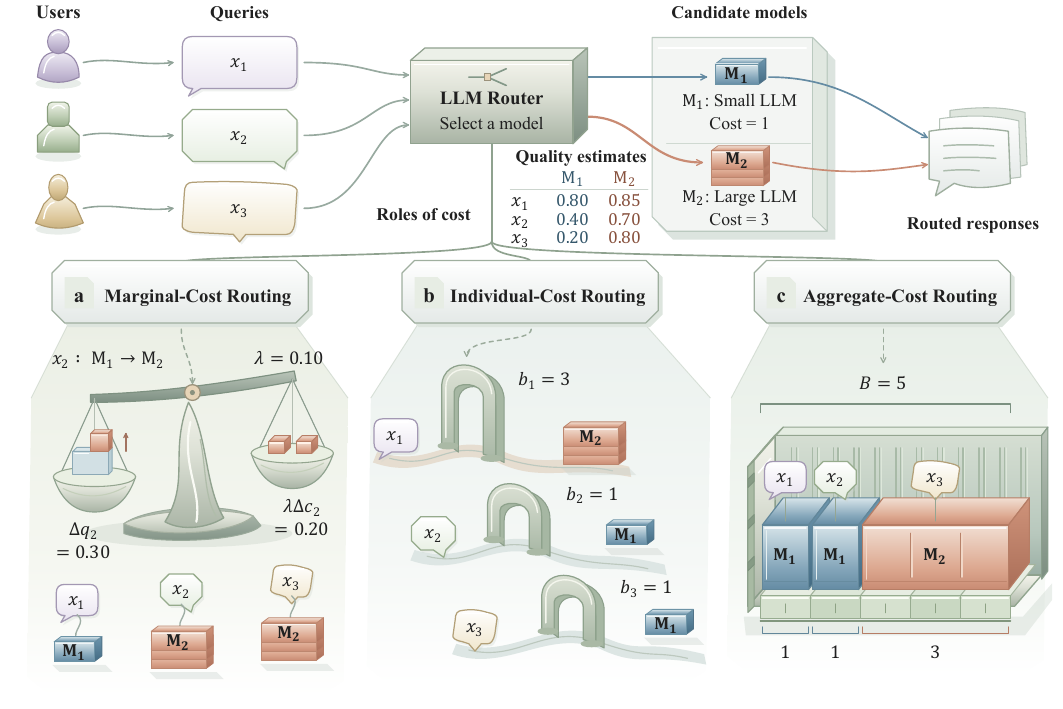}
    \caption{\textbf{Three types of cost-aware LLM routing from an economic perspective.} Users submit three queries ($x_1$, $x_2$, and $x_3$) to the router, which estimates the response quality of two candidate models, a small LLM ($M_1$) with cost $1$ and a large LLM ($M_2$) with cost $3$, and selects one model for each query. \textbf{(a)}, Marginal-cost routing (MCR) weighs the quality gain $\Delta q_i$ from switching from $M_1$ to $M_2$ against the additional cost $\Delta c_i$, weighted by the cost penalty $\lambda=0.10$. For $x_2$, the quality gain $\Delta q_2=0.30$ exceeds the weighted cost $\lambda\Delta c_2=0.20$. Following the same rule, MCR selects $M_1$ for $x_1$ and $M_2$ for $x_2$ and $x_3$. \textbf{(b)}, Individual-cost routing (ICR) selects the best-performing model within each query budget $b_i$. Given $b_1=3$, $b_2=1$, and $b_3=1$, only $x_1$ can afford $M_2$. \textbf{(c)}, Aggregate-cost routing (ACR) allocates a shared budget $B=5$ across queries. Only one query can use $M_2$, and ACR assigns it to $x_3$, which has the largest quality gain ($0.60$), resulting in a total cost of $1+1+3=5$. The same quality and cost estimates thus lead to different routing decisions under different economic objectives.}
    \label{fig:three_types}
\end{figure}

Here, from an economic perspective, we distinguish three fundamental types of cost-aware LLM routing according to how inference cost are valued, constrained, and allocated (Fig.~\ref{fig:three_types}). We first distinguish between marginal cost considerations and constraints on actual costs, and further divide the latter according to whether the constraints apply to individual queries or a collection of queries. The first type, \textbf{Marginal-Cost Routing (MCR)}, evaluates whether an improvement in response quality is worth the additional cost, as in AI assistants with flexible spending. The second type, \textbf{Individual-Cost Routing (ICR)}, constrains the inference cost of each query and seeks the best response quality within its budget, as in AI services with per-request spending limits. The third type, \textbf{Aggregate-Cost Routing (ACR)}, allocates a shared budget across queries to achieve the highest overall response quality, as in large-scale AI services operating under a fixed total budget. These three types represent distinct economic objectives within a common model selection framework.

To systematically investigate these three routing types, we establish a unified evaluation framework with metrics tailored to each formulation. These metrics measure utility regret under different cost preferences for MCR, budget violations and response quality within individual budgets for ICR, and allocation quality and budget violations across queries for ACR. Within this framework, we evaluate oracle routing and eight routing algorithms using financial costs and estimated energy consumption. Our results show that different routing scenarios favor different algorithms, highlighting the importance of selecting routing methods according to the economic needs of their intended applications. We further analyze the mathematical properties of the three formulations, their relationships, and their sensitivity to prediction errors. Together, our analysis redefines cost-aware LLM routing from an economic perspective, helping researchers formulate clearer routing problems and design and evaluate algorithms according to real-world needs.

Our contributions are threefold.
\begin{itemize}[leftmargin=*, itemsep=0pt, topsep=2pt, parsep=0pt, partopsep=0pt]
\item We redefine cost-aware LLM routing from an economic perspective by identifying three fundamental routing types, clarifying the different problems addressed by existing routing methods.
\item We establish a unified evaluation framework with new metrics for the three routing types and conduct systematic experiments using financial costs and estimated energy consumption.
\item We analyze the optimization properties and mathematical relationships of the three routing types, identify their conditions of equivalence, and examine how prediction errors affect routing decisions.
\end{itemize}
\section{Related Work}
\label{sec:related_work}

\subsection{Cost-Aware AI}
\label{sec:rw_ai}

Improving the resource efficiency of artificial intelligence
has received increasing attention alongside advances in
model capabilities. The concept of Green AI emphasizes
computational efficiency as an important dimension of AI
research~\citep{schwartz2020green}, while subsequent studies
have highlighted the energy and environmental costs of
model deployment~\citep{luccioni2024power}.
These considerations motivate diverse approaches to
achieving comparable or improved task performance with
fewer resources.

At the model level, knowledge distillation transfers
capabilities from larger models to more compact ones
~\citep{hinton2015distilling}, while model compression
reduces storage and computational requirements through
techniques such as pruning and quantization
~\citep{han2016deep}.
Efficient architectures, such as sparsely activated
mixture-of-experts models, improve computational efficiency
through conditional computation~\citep{fedus2022switch}.
At the inference and system levels, techniques such as
IO-aware attention~\citep{dao2022flashattention},
speculative decoding~\citep{leviathan2023speculative},
and efficient memory management~\citep{kwon2023pagedattention}
reduce the resource requirements of model execution
or improve serving efficiency.

Complementary to these approaches, model selection
improves resource efficiency by exploiting the
heterogeneous capabilities and costs of existing models.
It determines which models should be invoked
for particular requests instead of modifying how individual models produce
responses.
This decision-level approach provides an alternative
means of improving resource efficiency in increasingly
diverse LLM ecosystems.

\subsection{LLM Selection}
\label{sec:rw_selection}

LLM routing dynamically selects suitable models from
a candidate pool according to the characteristics of
incoming queries.
Existing approaches employ similarity-based retrieval
~\citep{arxiv_2408_12320,arxiv_2505_12601},
contrastive learning~\citep{arxiv_2409_19886},
performance prediction~\citep{arxiv_2309_15789},
and learned representations of model capabilities and
query--model compatibility
~\citep{arxiv_2410_02223,arxiv_2410_03834,arxiv_2506_01048}.
Further studies investigate distributional capability
estimation~\citep{arxiv_2606_06924},
reasoning- and evidence-based assessments of query--model
compatibility~\citep{arxiv_2602_02823,arxiv_2609_34736,
arxiv_2610_27822},
generalization to unseen models and evolving model pools
~\citep{arxiv_2502_08773,arxiv_2609_37362},
and learning from sparse model
evaluations~\citep{arxiv_2601_22318}.

Model cascading provides a related paradigm for LLM
selection.
Unlike single-stage routing, cascading progressively
invokes additional models based on intermediate responses.
Representative methods, including FrugalGPT
~\citep{arxiv_2305_05176},
AutoMix~\citep{arxiv_2310_12963}, and
SATER~\citep{acl_2025_emnlp-main_531},
employ response scoring, self-verification, or confidence
estimation to determine whether further model calls are
necessary.
\citet{dekoninck2025unified} establish a unified framework
for routing and cascading, while other studies investigate
sequential model selection during multi-step reasoning
~\citep{arxiv_2506_09033}.
Comprehensive surveys of LLM routing and related model
selection strategies are provided by
\citet{arxiv_2502_00409,arxiv_2603_04445}.

The development of LLM selection methods has been
accompanied by growing efforts toward systematic
evaluation.
RouterBench~\citep{arxiv_2403_12031} and
LLMRouterBench~\citep{li2026llmrouterbench} provide
standardized model outcomes and evaluation infrastructure
for comparing routing methods.
Subsequent studies extend routing evaluation to live model
interfaces, user preferences, multimodal inputs, and
broader evaluation settings
~\citep{arxiv_2510_00202,arxiv_2606_18774,
arxiv_2601_17814,arxiv_2602_11877}.
Complementing these benchmarks, \citet{arxiv_2608_06867}
introduce LLMRouter, a modular framework for developing,
evaluating, and deploying routing methods.

\subsection{Cost-Aware LLM Routing}
\label{sec:rw_formulations}

Beyond identifying suitable models for individual queries,
cost-aware LLM routing accounts for inference
cost when making model selection decisions.
One line of research incorporates cost considerations
into routing policy learning.
\citet{arxiv_2406_18665} introduce RouteLLM, which learns
routing decisions from pairwise model preferences,
while Hybrid LLM predicts whether a smaller model can
provide sufficiently competitive responses
~\citep{arxiv_2404_14618}.
Prompt-to-Leaderboard estimates prompt-dependent model
preferences to guide model selection
~\citep{arxiv_2502_14855}.
Other approaches employ decision-oriented learning from
observational data, contextual bandits, and
preference-conditioned feedback
~\citep{arxiv_2505_16037,arxiv_2405_16587,arxiv_2510_07429}.
Beyond financial cost, GreenServ investigates
energy-aware routing through online policy learning
~\citep{arxiv_2601_17551}.

Another line of research estimates model performance
and inference cost to inform routing decisions.
Tryage combines predicted model performance with
user-specified objectives and model attributes
~\citep{arxiv_2308_11601},
while CARROT~\citep{arxiv_2502_03261} and
MixLLM~\citep{arxiv_2502_18482} use estimated
performance and cost to guide model selection.
Related studies examine model capabilities under
different reasoning budgets~\citep{arxiv_2509_25426},
as well as the cost of acquiring supervision for
router training and its relationship to subsequent
inference savings~\citep{arxiv_2609_37402}.

Optimization-based approaches investigate how model
performance and cost information can be translated into
resource-efficient routing decisions.
Existing methods employ cost-aware ranking and
budget-based filtering~\citep{arxiv_2602_03478},
multi-objective optimization~\citep{arxiv_2405_15130},
and joint model assignment under workload-level resource
constraints~\citep{arxiv_2308_06077,arxiv_2603_26796}.
Related studies examine model allocation under uncertainty
~\citep{arxiv_2608_29560}, budget-adaptive routing
~\citep{arxiv_2508_21141,arxiv_2502_20576},
and resource allocation in online serving environments
~\citep{arxiv_2509_02718,arxiv_2607_23765,arxiv_2506_17254}.

While existing studies have developed diverse methods
for learning and optimizing cost-aware routing decisions,
the differences and relationships among their cost
objectives have received limited attention.
Our work examines these objectives from an economic
perspective, distinguishing three fundamental routing
formulations according to how inference costs are valued,
constrained, and allocated, and establishing a unified
framework for their theoretical and empirical study.
\section{Three Types of Cost-Aware LLM Routing}
\label{sec:routing_types}

To clarify these different cost objectives, we first introduce a common mathematical formulation of LLM routing and then define three routing types according to how cost enters the decision-making process. For each type, we describe its economic meaning, practical scenarios, and optimal routing strategy.

\subsection{Preliminaries}
\label{sec:preliminaries}

\subsubsection{Routing Policy, Quality and Cost}

Different LLMs exhibit different capabilities and
inference costs, and their relative performance varies
across queries. LLM routing exploits this heterogeneity
by selecting an appropriate model for each query
~\citep{arxiv_2403_12031,arxiv_2502_03261}.
Consider a collection of $N$ queries
$\mathcal{X}=\{x_1,\ldots,x_N\}$ and a pool of
$K$ candidate LLMs
$\mathcal{M}=\{m_1,\ldots,m_K\}$.

A routing policy $\pi$ maps the available
information $\mathcal{I}$ to a model assignment
\[
    \pi(\mathcal{I})=(\pi_1,\ldots,\pi_N)
    \in \Pi,
    \qquad
    \Pi=\{1,\ldots,K\}^N,
\]
where $\pi_i$ denotes the index of the model selected
for query $x_i$, and $\Pi$ is the set of all possible
model assignments.
For brevity, we also use $\pi$ to denote the
resulting assignment.

For each query--model pair $(x_i,m_j)$, let
$q_{ij}\in[0,1]$ denote the quality of the response
generated by model $m_j$ for query $x_i$, and
$c_{ij}\geq 0$ denote the corresponding inference cost.

Given a model assignment $\pi$, we define its average
response quality and total inference cost as
\begin{equation}
\label{eq:routing_outcomes}
    Q(\pi)
    =\frac{1}{N}\sum_{i=1}^{N}q_{i,\pi_i},
    \qquad
    C(\pi)
    =\sum_{i=1}^{N}c_{i,\pi_i}.
\end{equation}
The average inference cost is denoted by
$\bar{C}(\pi)=C(\pi)/N$.

\subsubsection{Oracle Routing}

An \textbf{oracle router} knows the true response quality
and inference cost of every query--model pair
~\citep{arxiv_2403_12031,li2026llmrouterbench}.
It can therefore achieve the theoretically optimal
routing performance for any given objective and
feasible cost constraint.

Let $\mathcal{R}$ denote a routing formulation,
$J_{\mathcal{R}}(\pi)$ its objective function, and
$\Pi_{\mathcal{R}}\subseteq\Pi$ its feasible set.
Assuming $\Pi_{\mathcal{R}}\neq\emptyset$, an oracle
assignment is given by
\begin{equation}
\label{eq:oracle_routing}
    \pi_{\mathcal{R}}^{\star}
    \in \arg\max_{\pi\in\Pi_{\mathcal{R}}}
    J_{\mathcal{R}}(\pi).
\end{equation}

Oracle routing provides a formulation-specific
performance benchmark and enables the study of
routing properties without prediction errors.

\subsection{Routing Formulations}
\label{sec:routing_formulations}

From an economic perspective, cost plays two different
roles in LLM routing. It can reflect a user's preference
for whether the quality gain from a more costly model
is worth the additional cost, or determine whether the
user can afford to use that model within a given budget.
In the latter case, the budget can apply to each query
separately or to a collection of queries as a whole.
We thus distinguish three types of cost-aware LLM routing:
marginal-cost routing (MCR), individual-cost routing (ICR),
and aggregate-cost routing (ACR).

\subsubsection{Marginal-Cost Routing (MCR)}
\label{sec:p_routing}

When the inference budget is sufficient and flexible,
users may focus on whether the marginal gain in
response quality is worth the additional cost
~\citep{arxiv_2502_03261}.
For example, a user may be willing to pay for a
costlier model on a complex reasoning task but prefer
a cheaper model on a simple task where the expected
quality gain is small.

Let $\lambda\geq 0$ denote a cost-penalty coefficient
that determines how much inference cost is penalized
relative to response quality.
The oracle MCR problem is formulated as
\begin{equation}
\label{eq:p_routing}
    \pi_{\mathrm{MCR}}^{\star}(\lambda)
    \in \arg\max_{\pi\in\Pi}
    \left[
        Q(\pi)-\lambda\bar{C}(\pi)
    \right].
\end{equation}

In MCR, each query can be routed independently:
\begin{equation}
\label{eq:p_routing_decision}
    \pi_{\mathrm{MCR},i}^{\star}(\lambda)
    \in
    \arg\max_{j\in\{1,\ldots,K\}}
    \left(q_{ij}-\lambda c_{ij}\right).
\end{equation}

To understand the economic meaning of MCR,
consider two candidate models $m_j$ and $m_k$
for query $x_i$, where $c_{ij}>c_{ik}$.
The costlier model $m_j$ is no worse than $m_k$
in terms of utility if and only if
\[
    q_{ij}-q_{ik}
    \geq
    \lambda(c_{ij}-c_{ik}),
\]
or equivalently,
\[
    \frac{q_{ij}-q_{ik}}
         {c_{ij}-c_{ik}}
    \geq \lambda.
\]
In other words, the additional cost is justified
when the quality gain per unit of additional cost
is at least $\lambda$.
When $\lambda=0$, MCR maximizes response quality
without considering cost, while a larger $\lambda$
places greater weight on cost efficiency.

\subsubsection{Individual-Cost Routing (ICR)}
\label{sec:b_routing}

A platform offering LLM services at a fixed price
per request may set an inference budget for each
query to ensure that its cost does not exceed the
revenue from that request.
The routing objective is to achieve the best response
quality within the budget of each query.
Any unused budget for one query cannot be
transferred to another query.

Let $b_i\geq 0$ denote the inference budget for
query $x_i$, and
$\mathbf{b}=(b_1,\ldots,b_N)$ denote the budgets
of all queries.
The oracle ICR problem is formulated as
\begin{equation}
\label{eq:b_routing}
\begin{aligned}
    \pi_{\mathrm{ICR}}^{\star}
    \in \arg\max_{\pi\in\Pi}\quad
    & Q(\pi)\\
    \mathrm{s.t.}\quad
    & c_{i,\pi_i}\leq b_i,
    \quad \forall i\in\{1,\ldots,N\}.
\end{aligned}
\end{equation}
The problem is feasible if and only if each query
has at least one candidate model within its budget:
\[
    b_i\geq\min_{j\in\{1,\ldots,K\}}c_{ij},
    \qquad \forall i\in\{1,\ldots,N\}.
\]

Since the objective is separable across queries
and each query has its own budget constraint,
each query can be routed independently:
\begin{equation}
\label{eq:b_routing_decision}
    \pi_{\mathrm{ICR},i}^{\star}
    \in
    \arg\max_{j:\,c_{ij}\leq b_i}q_{ij}.
\end{equation}

From an economic perspective, ICR uses cost to
determine which models are affordable for each query
and selects the one with the highest response quality.

\subsubsection{Aggregate-Cost Routing (ACR)}
\label{sec:g_routing}

Beyond the per-query budgets considered in ICR,
a collection of queries may arrive together and
share a common inference budget.
For example, a company may have a fixed budget for
processing a large collection of documents using LLMs,
without setting a separate budget for each document
~\citep{arxiv_2405_15130,arxiv_2603_26796}.
The routing objective is to achieve the best overall
response quality within the shared budget.

Let $B\geq 0$ denote the total inference budget
for the query collection.
The oracle ACR problem is formulated as
\begin{equation}
\label{eq:g_routing}
\begin{aligned}
    \pi_{\mathrm{ACR}}^{\star}(B)
    \in \arg\max_{\pi\in\Pi}\quad
    & Q(\pi)\\
    \mathrm{s.t.}\quad
    & C(\pi)\leq B.
\end{aligned}
\end{equation}
The problem is feasible if and only if the shared budget is sufficient to cover the minimum cost across all queries:
\[
    B\geq
    \sum_{i=1}^{N}
    \min_{j\in\{1,\ldots,K\}}c_{ij}.
\]

Unlike MCR and ICR, queries in ACR generally cannot
be routed independently, since spending more on one
query leaves less budget for others.
From an economic perspective, this introduces an
opportunity cost: spending more on one query may
compromise response quality on other queries.
The optimal model choice for each query in ACR
therefore depends on the quality and cost of candidate
models across all queries, whereas MCR and ICR only
consider those of the query itself.

ACR is a multiple-choice knapsack problem (MCKP)
~\citep{szkaliczki2025mckp}.
For each query, each candidate model represents an
item with response quality as its value and inference
cost as its weight.
Each query thus represents a group of items.
The goal is to select one item from each group
to achieve the highest total value without exceeding
the shared capacity.

The three formulations differ in how cost is
considered in routing decisions: MCR weighs
quality gains against additional costs, ICR
sets a cost limit for each query, and ACR
shares a budget across queries.
In practice, response quality and inference cost
are generally unknown before routing and need
to be estimated.
We next introduce a unified evaluation framework
for comparing routing methods under the three
formulations.
\section{Unified Evaluation Framework}
\label{sec:evaluation_framework}

Section~\ref{sec:routing_types} defines three types
of cost-aware LLM routing with different objectives
and constraints. To compare routing methods across
these formulations, we introduce a unified evaluation
framework that considers both the accuracy of quality
and cost predictions and the quality of the resulting
routing decisions.

\subsection{Decoupled Routing Framework}
\label{sec:decoupled_framework}

We decompose a cost-aware LLM routing system into three functional layers: prediction, decision, and evaluation. This decomposition allows us to examine the effects of different cost objectives using the same predictions.

\paragraph{Prediction Layer.}

The prediction layer estimates the response quality
and inference cost of each query--model pair:
\begin{equation}
\label{eq:prediction_layer}
    \hat q_{ij}=f_\theta(x_i,m_j),
    \qquad
    \hat c_{ij}=g_\phi(x_i,m_j),
\end{equation}
where $f_\theta$ and $g_\phi$ denote the quality
and cost predictors, respectively.
Different routing methods may employ different
architectures, training objectives, and learning
strategies.
For each method, however, its training procedure,
trained predictors, and prediction outputs are
held fixed across the three routing formulations.

\paragraph{Decision Layer.}

The decision layer converts the predicted quality
and cost values into model assignments according
to the optimization formulations introduced in
Section~\ref{sec:routing_types}.
MCR maximizes predicted cost-adjusted quality
under a specified cost preference.
ICR maximizes predicted response quality subject
to individual budget constraints.
ACR jointly optimizes model assignments under
an aggregate budget constraint.
Thus, identical predictions can induce different
routing decisions depending on how cost enters
the optimization problem.

\paragraph{Evaluation Layer.}
Routing assignments are evaluated using ground-truth quality 
and cost values $q_{ij}$ and $c_{ij}$, according to their 
respective objectives, resource constraints, and oracle 
solutions. By using the same quality and cost predictions, we can directly compare the effects of different cost objectives on routing decisions.

\subsection{Prediction-Level Evaluation}
\label{sec:prediction_evaluation}

We evaluate prediction accuracy independently
of downstream routing decisions using the mean
absolute error (MAE) and root mean squared error
(RMSE) of quality and cost predictions.

\paragraph{Quality Prediction.}

The MAE and RMSE of response quality predictions are defined as
\begin{equation}
\label{eq:quality_prediction_metrics}
\mathrm{MAE}_{Q}
=
\frac{1}{NK}\sum_{i=1}^{N}\sum_{j=1}^{K}|\hat q_{ij}-q_{ij}|,
\qquad
\mathrm{RMSE}_{Q}
=
\sqrt{\frac{1}{NK}\sum_{i=1}^{N}\sum_{j=1}^{K}(\hat q_{ij}-q_{ij})^2}.
\end{equation}

\paragraph{Cost Prediction.}
Similarly, the MAE and RMSE of inference cost predictions are defined as
\begin{equation}
\label{eq:cost_prediction_metrics}
\mathrm{MAE}_{C}
=
\frac{1}{NK}\sum_{i=1}^{N}\sum_{j=1}^{K}|\hat c_{ij}-c_{ij}|,
\qquad
\mathrm{RMSE}_{C}
=
\sqrt{\frac{1}{NK}\sum_{i=1}^{N}\sum_{j=1}^{K}(\hat c_{ij}-c_{ij})^2}.
\end{equation}

MAE measures the average magnitude of prediction errors, 
while RMSE assigns greater weight to large errors. We compute these metrics over all test query--model pairs to evaluate prediction accuracy independently of the routing formulation.
The consequences of prediction errors for downstream routing 
decisions are examined empirically in Section~\ref{sec:routing_experiments} and 
theoretically in Section~\ref{sec:prediction_errors}.

\subsection{Objective-Specific Routing Evaluation}
\label{sec:objective_specific_evaluation}

\subsubsection{Evaluation of MCR}
\label{sec:evaluation_p}
\label{sec:frontier_invariance}

MCR aims to achieve the highest cost-adjusted quality
for a given cost preference. For query $x_i$ and
model $m_j$, the true utility is defined as
\begin{equation}
\label{eq:p_true_utility}
    U_{ij}(\lambda)
    =
    q_{ij}-\lambda c_{ij}.
\end{equation}
A learned MCR policy parameterized by
$\lambda\in\Lambda$, where
$\Lambda\subseteq[0,\infty)$, selects a model
according to
\begin{equation}
\label{eq:learned_p_routing}
    \pi_\lambda(x_i)
    \in
    \arg\max_{j\in\{1,\ldots,K\}}
    \left\{
        \hat q_{ij}-\lambda\hat c_{ij}
    \right\},
\end{equation}
with a fixed deterministic tie-breaking rule
based on the set of maximizing models.
By varying the cost preference, the policy family
$\{\pi_\lambda\}_{\lambda\in\Lambda}$ induces a
set of attainable operating points, evaluated
using true response quality and inference cost:
\begin{equation}
\label{eq:frontier_set}
    \mathcal S_\pi(\Lambda)
    =
    \left\{
        \left(
            \bar C(\pi_\lambda),
            Q(\pi_\lambda)
        \right):
        \lambda\in\Lambda
    \right\}.
\end{equation}
Frontier-based metrics, such as the normalized
area under the quality--cost curve (nAUC),
characterize the attainable quality--cost trade-offs
of a routing policy family. The economic objective
of MCR additionally motivates the evaluation of
decision quality under given cost preferences.

\paragraph{Frontier Invariance under Preference Reparameterization.}

The attainable operating-point set captures the
outcomes achievable by a routing policy family,
independently of how these outcomes are indexed
by the preference parameter. This property leads
to the following invariance result.

\begin{proposition}[Preference Reparameterization Invariance]
\label{prop:frontier_invariance}

Consider two routing policy families
$\{\pi_\lambda\}_{\lambda\in\Lambda}$
and
$\{\widetilde\pi_\lambda\}_{\lambda\in\Lambda}$.
Suppose there exists a bijection
$h:\Lambda\rightarrow\Lambda$ such that
\begin{equation}
\label{eq:preference_reparam}
    \widetilde\pi_\lambda(x_i)
    =
    \pi_{h(\lambda)}(x_i),
    \qquad \forall i,\lambda.
\end{equation}
Then their attainable operating-point sets coincide:
\[
    \mathcal S_{\widetilde\pi}(\Lambda)
    =
    \mathcal S_\pi(\Lambda).
\]
Consequently, any frontier-based nAUC constructed
solely from these sets under the same frontier
construction, normalization, and integration
protocol satisfies
\begin{equation}
\label{eq:nauc_invariance}
    \mathrm{nAUC}_{\mathrm{frontier}}
    (\widetilde\pi)
    =
    \mathrm{nAUC}_{\mathrm{frontier}}(\pi).
\end{equation}

\end{proposition}

Frontier-based evaluation is therefore invariant
to bijective preference reparameterizations,
even when they alter routing decisions at
individual preference values. A concrete instance
of this invariance arises from affine
transformations of predicted inference costs.

\begin{proposition}[Affine Cost Reparameterization]
\label{prop:affine_cost_reparam}

Consider a learned MCR policy using predicted
quality $\hat q_{ij}$ and predicted cost
$\hat c_{ij}$.
Keep the quality predictions fixed and transform
the predicted costs as
\begin{equation}
\label{eq:affine_cost}
    \hat c_{ij}^{\mathrm{aff}}
    =
    a\hat c_{ij}+d_i,
    \qquad a>0,
\end{equation}
where $d_i$ is identical across all candidate
models for query $x_i$.
Under the same fixed tie-breaking rule, the
resulting routing decisions satisfy
\begin{equation}
\label{eq:affine_reparameterization}
    \widetilde\pi_\lambda(x_i)
    =
    \pi_{a\lambda}(x_i).
\end{equation}
When $\Lambda=[0,\infty)$,
$h(\lambda)=a\lambda$ is a bijection.
Hence, the two policy families have identical
attainable quality--cost operating-point sets
and frontier-based nAUC values, when evaluated
using the same true quality and cost values.

\end{proposition}

The query-specific offset $d_i$ contributes
the same additive term to the predicted utility
of every candidate model, leaving model selection
unchanged, while the common scaling factor $a$
changes the effective cost preference from
$\lambda$ to $a\lambda$.
These properties reflect the marginal nature of
MCR, in which model selection depends on relative
quality and cost differences.
Systematic changes in the predicted cost scale
can thus alter routing decisions for a given
cost preference while preserving the attainable
quality--cost frontier. Exact invariance holds
over preference domains preserved by the
reparameterization, with the affine cost
predictions used directly in the routing
objective.

\paragraph{Preference-Conditioned Regret.}

The preceding results identify preference-conditioned
decision quality as a distinct dimension of MCR
performance. To quantify it, we measure the loss
in true utility relative to the oracle under
the same preference.
Let
\[
    V_{\mathrm{MCR}}(\lambda)
    =
    \max_{\pi\in\Pi}
    \left[
        Q(\pi)-\lambda\bar C(\pi)
    \right]
\]
denote the oracle optimal utility.
The preference-conditioned regret of a routing
policy family is defined as
\begin{equation}
\label{eq:preference_regret}
    \mathrm{Regret}_{\mathrm{MCR}}(\lambda;\pi)
    =
    V_{\mathrm{MCR}}(\lambda)
    -
    \left[
        Q(\pi_\lambda)
        -
        \lambda\bar C(\pi_\lambda)
    \right].
\end{equation}
Since MCR decomposes into independent per-query
decisions, the regret of a learned routing
assignment $\hat\pi_{\mathrm{MCR}}(\lambda)$
can equivalently be expressed as
\begin{equation}
\label{eq:p_raw_regret}
    R_{\mathrm{MCR}}(\lambda)
    =
    \frac{1}{N}\sum_{i=1}^{N}
    \left[
        \max_j U_{ij}(\lambda)
        -
        U_{i,\hat\pi_{\mathrm{MCR},i}(\lambda)}
        (\lambda)
    \right].
\end{equation}
The following example illustrates how identical
attainable frontiers can induce different
preference-conditioned regrets.

\begin{examplebox}
\begin{example}[Identical Frontier, Different Preference Regret]
\label{ex:frontier_regret}

Consider a single query and two candidate models
with true quality--cost pairs
\[
    (q_1,c_1)=(0.5,1),
    \qquad
    (q_2,c_2)=(1,2).
\]
The first router uses perfect quality and cost
predictions, while the second uses the same
quality predictions but doubles all predicted
costs. By Proposition~\ref{prop:affine_cost_reparam},
the two routers have identical attainable
quality--cost frontiers over
$\Lambda=[0,\infty)$, with model-selection
thresholds at $\lambda=0.5$ and $\lambda=0.25$,
respectively.

At the given preference $\lambda=0.4$,
the first router selects $m_2$, whereas the
second router selects $m_1$. Their respective
true utilities are
\[
\begin{aligned}
    U_2(0.4)&=1-0.4\times2=0.2,\\
    U_1(0.4)&=0.5-0.4\times1=0.1.
\end{aligned}
\]
Since $m_2$ is oracle-optimal at $\lambda=0.4$,
the resulting regrets are
\[
\begin{aligned}
    \mathrm{Regret}_{\mathrm{MCR}}(0.4;\pi)
    &=0,\\
    \mathrm{Regret}_{\mathrm{MCR}}
    (0.4;\widetilde\pi)
    &=0.1.
\end{aligned}
\]
Thus, two routing policy families with identical
attainable quality--cost frontiers can exhibit
different utility regrets under the same cost preference.

\end{example}
\end{examplebox}

When cost preferences reflect economic or practical needs, preference-conditioned regret measures the utility loss under these preferences, complementing frontier-based evaluation.

\paragraph{Preference-Integrated Regret (PIR).}

To characterize routing performance across
different cost preferences, we aggregate
preference-conditioned regret over a bounded
preference domain. Since the original preference
parameter $\lambda$ is unbounded and its
associated utility regret may grow arbitrarily
large, we first normalize inference costs using
common bounds $c_{\min}$ and $c_{\max}$ that
cover all ground-truth costs in the evaluation
setting. Let $s_C=c_{\max}-c_{\min}>0$ denote the
corresponding cost range. The normalized true
and predicted costs are defined as
\begin{equation}
\label{eq:p_cost_normalization}
    \widetilde c_{ij}
    =
    \frac{c_{ij}-c_{\min}}{s_C},
    \qquad
    \widehat{\widetilde c}_{ij}
    =
    \frac{\hat c_{ij}-c_{\min}}{s_C}.
\end{equation}
All routing methods share the same normalization
parameters within a given evaluation setting,
and predicted costs are normalized without
clipping to preserve the original model
comparisons.

Since response quality and normalized true
cost both lie in $[0,1]$, we introduce a bounded
preference parameter $\alpha\in[0,1]$ and define
the normalized true utility as
\begin{equation}
\label{eq:p_normalized_utility}
    U_{ij}^{\mathrm{norm}}(\alpha)
    =
    (1-\alpha)q_{ij}
    -
    \alpha\widetilde c_{ij}.
\end{equation}
The original and normalized preference parameters
are related by
\begin{equation}
\label{eq:p_preference_mapping}
    \alpha
    =
    \frac{\lambda s_C}{1+\lambda s_C},
    \qquad
    \lambda
    =
    \frac{\alpha}{(1-\alpha)s_C}.
\end{equation}
This mapping establishes a bijection between
$\lambda\in[0,\infty)$ and $\alpha\in[0,1)$.
Under this mapping, the normalized utility
satisfies
\[
    U_{ij}^{\mathrm{norm}}(\alpha)
    =
    \frac{
        U_{ij}(\lambda)+\lambda c_{\min}
    }{
        1+\lambda s_C
    }.
\]
The transformation therefore preserves
utility-maximizing model choices:
\[
    \arg\max_j U_{ij}^{\mathrm{norm}}(\alpha)
    =
    \arg\max_j U_{ij}(\lambda).
\]
The endpoints $\alpha=0$ and $\alpha=1$
correspond to pure quality maximization and
pure cost minimization, respectively, with
$\alpha=1$ defined directly through the
normalized utility.

The learned routing decision in the normalized
preference domain is obtained by maximizing
the corresponding predicted utility:
\begin{equation}
\label{eq:p_normalized_decision}
    \hat\pi_{\mathrm{MCR},i}(\alpha)
    \in
    \arg\max_j
    \left[
        (1-\alpha)\hat q_{ij}
        -
        \alpha\widehat{\widetilde c}_{ij}
    \right].
\end{equation}
The resulting assignment is evaluated using
the normalized true utility:
\begin{equation}
\label{eq:p_normalized_regret}
    R_{\mathrm{MCR}}^{\mathrm{norm}}(\alpha)
    =
    \frac{1}{N}\sum_{i=1}^{N}
    \left[
        \max_j U_{ij}^{\mathrm{norm}}(\alpha)
        -
        U_{i,\hat\pi_{\mathrm{MCR},i}(\alpha)}
        ^{\mathrm{norm}}(\alpha)
    \right].
\end{equation}
Under consistent tie-breaking, the normalized
regret is related to the original regret by
\begin{equation}
\label{eq:p_regret_equivalence}
    R_{\mathrm{MCR}}^{\mathrm{norm}}(\alpha)
    =
    \frac{
        R_{\mathrm{MCR}}(\lambda)
    }{
        1+\lambda s_C
    },
    \qquad
    \alpha\in[0,1).
\end{equation}
Moreover, since
\[
    -\alpha
    \leq
    U_{ij}^{\mathrm{norm}}(\alpha)
    \leq
    1-\alpha,
\]
the normalized regret satisfies
\[
    0
    \leq
    R_{\mathrm{MCR}}^{\mathrm{norm}}(\alpha)
    \leq
    1
\]
over the entire normalized preference domain.
The equivalence and boundedness are established
in Appendix~\ref{app:pir_normalization}.

We define \textbf{Preference-Integrated Regret
(PIR)} as the expected normalized utility regret
under a uniform distribution over $\alpha$:
\begin{equation}
\label{eq:pir}
\begin{aligned}
    \mathrm{PIR}
    &=
    \mathbb E_{\alpha\sim\mathcal U(0,1)}
    \left[
        R_{\mathrm{MCR}}^{\mathrm{norm}}(\alpha)
    \right]\\
    &=
    \int_0^1
    R_{\mathrm{MCR}}^{\mathrm{norm}}(\alpha)
    \,\mathrm d\alpha.
\end{aligned}
\end{equation}
By construction, $\mathrm{PIR}\in[0,1]$,
with smaller values indicating better
preference-conditioned routing performance.
A value of zero indicates utility-optimal
routing for almost every preference under
the specified integration measure.
Since both the oracle and learned routing
decisions change at finitely many preference
breakpoints, the normalized regret is piecewise
affine between consecutive breakpoints.
PIR can therefore be computed exactly by
integrating over these intervals, as adopted
in our experiments. Uniform weighting over
$\alpha$ provides a standardized evaluation
across the normalized preference domain.

Together, nAUC and PIR characterize two
complementary aspects of MCR performance:
the attainable quality--cost trade-offs and
the utility achieved under prescribed cost
preferences. Their joint evaluation captures
both attainable resource efficiency and
preference-conditioned decision quality.

\subsubsection{Evaluation of ICR}
\label{sec:evaluation_b}

In practice, when a budget cannot be satisfied for some queries, we compute these metrics only over queries with at least one feasible candidate model, as detailed in Appendix~\ref{app:metric_implementation}.
ICR aims to maximize response quality subject
to individual resource constraints.
Its evaluation therefore considers both budget violations and the quality of budget-feasible decisions.

For clarity, we consider a uniform individual
budget $b$, although the metrics extend
directly to heterogeneous budgets $b_i$.
The oracle decision for query $x_i$ is
\begin{equation}
\label{eq:b_evaluation_oracle}
\pi_{\mathrm{ICR},i}^{\star}(b)
\in
\arg\max_{j:c_{ij}\leq b}q_{ij},
\end{equation}
assuming that every query has at least
one truly feasible candidate model.

Let $j_i=\hat\pi_{\mathrm{ICR},i}(b)$
denote the model selected using predicted
quality and cost, and let
\[
F_i=\mathbb I(c_{i,j_i}\leq b)
\]
denote its realized feasibility indicator,
where $\mathbb I(\cdot)$ is the indicator
function.

\paragraph{Individual Budget Violation Rate (IBVR).}

We measure the fraction of queries whose
realized inference costs exceed their individual budgets:
\begin{equation}
\label{eq:bvr}
\mathrm{IBVR}(b)
=
\frac{1}{N}\sum_{i=1}^{N}(1-F_i).
\end{equation}

IBVR measures how reliably routing decisions stay within individual budgets. Unlike average inference cost, it directly measures how often individual budget constraints are violated.

\paragraph{Individual Budget Violation Magnitude (IBVM).}

To quantify the severity of budget violations,
we define
\begin{equation}
\label{eq:bvm}
\mathrm{IBVM}(b)
=
\frac{1}{N}\sum_{i=1}^{N}
(c_{i,j_i}-b)_+,
\end{equation}
where $(z)_+=\max(z,0)$.
IBVM measures the average excess cost per query in the original 
cost unit, complementing IBVR by quantifying the severity 
of individual budget violations.

\paragraph{Feasible Quality Regret (FQR).}

For budget-feasible routing decisions,
we measure the quality loss relative to
the corresponding ICR oracle:
\begin{equation}
\label{eq:fqr}
\mathrm{FQR}(b)
=
\frac{
\sum_{i=1}^{N}
F_i
\left[
q_{i,\pi_{\mathrm{ICR},i}^{\star}(b)}
-
q_{i,j_i}
\right]
}{
\sum_{i=1}^{N}F_i
}.
\end{equation}

FQR measures constrained quality optimality among budget-compliant 
decisions, complementing IBVR and IBVM, which characterize budget 
violations. It is defined whenever at least one query satisfies 
its individual budget.

\paragraph{Feasibility Set Error (FSE).}

Since ICR determines model eligibility through
individual budget constraints, cost prediction
errors can alter the feasible set of candidate
models before quality optimization takes place.
We quantify this effect by measuring the disagreement
between predicted and true feasibility:

\begin{equation}
\label{eq:fse}
\mathrm{FSE}(b)
=
\frac{1}{NK}
\sum_{i=1}^{N}\sum_{j=1}^{K}
\mathbb I
\left\{
(\hat c_{ij}\leq b)
\neq
(c_{ij}\leq b)
\right\}.
\end{equation}

FSE measures feasibility misclassification across all candidate 
query--model pairs, including both false-feasible and 
false-infeasible predictions. By evaluating cost predictions 
relative to individual budget boundaries, it characterizes 
errors in the decision space of ICR before model selection.

\subsubsection{Evaluation of ACR}
\label{sec:evaluation_g}

ACR aims to maximize overall response quality
through the allocation of shared inference resources.
Its evaluation therefore considers both allocation
quality and aggregate budget violations.
To facilitate comparisons across query collections
of different sizes, we express the aggregate budget
in average cost units as $\beta=B/N$.

\paragraph{Oracle Reference.}

Let $V_{\mathrm{ACR}}(B)$ denote the optimal average
quality of deterministic ACR defined in
Section~\ref{sec:g_routing}.
To establish a tractable evaluation reference,
we relax deterministic model assignments to
probabilistic assignments and impose the budget
constraint in expectation.
Let $p_{ij}$ denote the probability of assigning
model $m_j$ to query $x_i$.
The expected-budget oracle is formulated as
\begin{equation}
\label{eq:g_evaluation_oracle}
\begin{aligned}
Q_{\mathrm{ACR}}^{\star}(\beta)
=
\max_{\mathbf p}\quad&
\frac{1}{N}
\sum_{i=1}^{N}\sum_{j=1}^{K}
p_{ij}q_{ij}\\
\mathrm{s.t.}\quad&
\frac{1}{N}
\sum_{i=1}^{N}\sum_{j=1}^{K}
p_{ij}c_{ij}
\leq\beta,\\
&
\sum_{j=1}^{K}p_{ij}=1,
\quad\forall i,\\
&
p_{ij}\geq0,
\quad\forall i,j.
\end{aligned}
\end{equation}
This formulation corresponds to the linear
programming (LP) relaxation of deterministic ACR.
Let $V_{\mathrm{LP}}(B)$ denote its optimal value
under total budget $B$.
For any feasible budget, we have
\[
Q_{\mathrm{ACR}}^{\star}(\beta)
=
V_{\mathrm{LP}}(N\beta)
\geq
V_{\mathrm{ACR}}(N\beta).
\]
The expected-budget oracle thus provides a
computationally tractable upper bound on the
optimal quality of deterministic ACR.
The tightness of this bound and its relationship
to marginal cost penalties are characterized in
Sections~\ref{sec:structural_properties}
and~\ref{sec:p_g_relationship}, respectively.

Let $\hat p_{ij}(\beta)$ denote the assignment
weights produced by a routing method using
predicted quality and cost.
The corresponding quality and average inference
cost are evaluated using ground-truth values:
\begin{equation}
\label{eq:g_realized_quality}
\bar Q_{\mathrm{ACR}}(\beta)
=
\frac{1}{N}\sum_{i=1}^{N}\sum_{j=1}^{K}\hat p_{ij}(\beta)q_{ij},
\qquad
\bar C_{\mathrm{ACR}}(\beta)
=
\frac{1}{N}\sum_{i=1}^{N}\sum_{j=1}^{K}\hat p_{ij}(\beta)c_{ij}.
\end{equation}
For deterministic routing, the assignment weights
are one-hot, and these quantities represent the
realized quality and average inference cost.
For randomized routing, they represent the
corresponding expected outcomes.

\paragraph{Aggregate Oracle Gap (AOG).}

For complete routing assignments satisfying
the aggregate budget under ground-truth costs,
we define the \textbf{Aggregate Oracle Gap (AOG)} as
\begin{equation}
\label{eq:gog}
\mathrm{AOG}(\beta)
=
Q_{\mathrm{ACR}}^{\star}(\beta)
-
\bar Q_{\mathrm{ACR}}(\beta),
\qquad
\bar C_{\mathrm{ACR}}(\beta)\leq\beta.
\end{equation}
AOG measures the quality gap between the evaluated
resource allocation and the expected-budget oracle
under the same budget, with smaller
values indicating better allocation quality
relative to this reference.

For randomized routing, AOG directly measures
quality regret relative to the expected-budget
oracle. For deterministic routing, it additionally
includes the integrality gap arising from the
relaxation of discrete model assignments.
Specifically, for a feasible deterministic
assignment,
\[
\mathrm{AOG}(\beta)
=
\underbrace{V_{\mathrm{LP}}(N\beta)-V_{\mathrm{ACR}}(N\beta)}_{\text{Integrality gap}}
+
\underbrace{V_{\mathrm{ACR}}(N\beta)-\bar Q_{\mathrm{ACR}}(\beta)}_{\text{Deterministic quality regret}}.
\]
Under a single aggregate budget constraint
and response quality scores in $[0,1]$,
Corollary~\ref{cor:lp_rounding} establishes
that
\[
0
\leq
V_{\mathrm{LP}}(N\beta)
-
V_{\mathrm{ACR}}(N\beta)
\leq
\frac{1}{N}.
\]
The discrepancy between AOG and deterministic
quality regret therefore vanishes as the number
of queries increases, making the LP oracle a
scalable and asymptotically exact reference
for evaluating aggregate resource allocation.

AOG characterizes allocation quality at
budget-compliant operating points.
As different routing methods may satisfy the
aggregate budget at different operating points,
we evaluate AOG jointly with the budget violation
and utilization metrics introduced below.

\paragraph{Aggregate Budget Violation (ABV).}

We measure excess average inference cost
relative to the prescribed aggregate budget as
\begin{equation}
\label{eq:gbv}
\mathrm{ABV}(\beta)
=
\left(
\bar C_{\mathrm{ACR}}(\beta)-\beta
\right)_+.
\end{equation}
ABV measures budget violations at the workload
level, allowing cost deviations across individual
queries to offset one another and expressing
the magnitude of violations in average cost units.
For randomized policies, ABV measures violations
of the expected budget.
At budget-violating operating points, we report
achieved response quality and ABV, with AOG
defined only at budget-compliant points.

\paragraph{Aggregate Budget Utilization (ABU).}

We additionally measure the proportion of the
aggregate budget utilized by the routing policy:
\begin{equation}
\label{eq:bu}
\mathrm{ABU}(\beta)
=
\frac{
\bar C_{\mathrm{ACR}}(\beta)
}{
\beta
},
\qquad \beta>0.
\end{equation}
ABU characterizes the extent to which the
available resources are utilized, with values
above one indicating budget violations and
values below one indicating unused resources.
Resource utilization depends on the available
opportunities for improving response quality:
unused resources may reflect either efficient
resource consumption or missed opportunities
for quality improvement.
ABU thus serves as a diagnostic measure
of resource allocation, interpreted jointly
with AOG, ABV, and achieved response quality.

\subsection{Frontier-Based Evaluation}
\label{sec:frontier_evaluation}

In addition to formulation-specific evaluation, we examine 
the attainable quality--cost trade-offs of each routing method. 
By varying the cost preference $\alpha$ for MCR, the individual 
budget $b$ for ICR, and the average aggregate budget $\beta$ 
for ACR, we obtain formulation-specific sets of operating 
points evaluated using ground-truth quality and cost. We report 
the resulting quality--cost frontiers and their normalized area 
under the curve (nAUC) using a common frontier construction, 
cost interval, and integration protocol.

Frontier-based evaluation characterizes the outcomes attainable 
by a routing method, while objective-specific evaluation 
characterizes its ability to respond to cost 
preferences or resource constraints. Together with prediction 
accuracy, these complementary dimensions establish a unified 
evaluation framework that preserves comparability across 
routing formulations and captures their distinct economic 
decision objectives.

\section{Experiments}
\label{sec:experiments}

\subsection{Experimental Setup}
\label{sec:experimental_setup}

\paragraph{Dataset and Model Pool.}
We conduct our experiments on LLMRouterBench
\citep{li2026llmrouterbench}, a large-scale benchmark
providing standardized response quality and inference
cost measurements across diverse tasks and heterogeneous
LLMs. These query--model measurements provide a common
basis for evaluating different routing formulations.
For our main experiments, we use a pool of 12 candidate
LLMs and financial cost as the inference resource
measure. The dataset comprises 12,446 queries, partitioned
into 3,982 training queries, 996 validation queries,
and 7,468 held-out test queries. The training set is
used to learn the routing predictors, while the test
set is used to evaluate prediction accuracy and routing
performance across the three formulations.

\paragraph{Routing Methods.}
We evaluate eight routing methods:
CarrotRouter~\citep{arxiv_2502_03261},
MLP,
kNN~\citep{arxiv_2505_12601},
GraphRouter~\citep{arxiv_2410_03834},
SaveRouter~\citep{arxiv_2609_37402},
UniRoute~\citep{arxiv_2502_08773},
EmbedLLM~\citep{arxiv_2410_02223},
and MIRT~\citep{arxiv_2506_01048}.
These methods cover diverse approaches to modeling
query--model compatibility and estimating model performance.
All eight methods are integrated into the unified
prediction and decision framework introduced in
Section~\ref{sec:evaluation_framework}, enabling
systematic comparisons of different predictive
approaches across the three routing formulations. In the main experiments, we use
Qwen3-Embedding-0.6B as the frozen text encoder.
Additional experiments using all-MiniLM-L6-v2
are presented in Appendix~\ref{app:minilm_results}.

\paragraph{Training Protocol.}
Each routing method is evaluated using five random seeds,
$\{42,43,44,45,46\}$, resulting in 40 experimental
instances in total.
For routing method $r$ and seed $s$, we obtain the
predicted quality and cost matrices
\[
\widehat{\mathbf Q}^{(r,s)},
\widehat{\mathbf C}^{(r,s)}
\in\mathbb R^{N\times K},
\]
where $N=7468$ and $K=12$ in the main experiments.
For each experimental instance, the same prediction
matrices are used across MCR, ICR, and ACR, with
formulation-specific decision rules and evaluation
criteria. This design allows us to examine the effects of different cost objectives on routing decisions using identical quality and cost predictions.

\paragraph{Routing Implementation.}
We implement the three routing formulations following
the decision rules introduced in
Section~\ref{sec:routing_types}.

For MCR, each query is independently assigned to
the model maximizing predicted cost-adjusted quality.
The main quality--cost curves are obtained by varying
the original cost preference $\lambda$, while PIR is
computed over the normalized preference domain
$\alpha\in[0,1]$ introduced in
Section~\ref{sec:evaluation_p}.

For ICR, we select the model with the highest predicted
quality among those satisfying the individual budget
under predicted costs. When the predicted feasible
set is empty, the model with the lowest predicted
cost is selected, and its realized quality and cost
are included in the evaluation.

For ACR, we adopt an offline setting in which predictions
for the entire query collection are available before
routing. We compute deterministic integer assignments
under the predicted aggregate budget constraint using
an LP-based optimization procedure. The LP relaxation
provides an upper bound on the optimal predicted quality.
We round and locally improve the LP solution, invoking
mixed-integer optimization when needed to certify
that the resulting allocation satisfies the given
objective-gap tolerance. The ACR oracle frontier is
obtained through exact integer optimization with
ground-truth labels, while AOG and oracle ABU use
the corresponding LP solutions as evaluation references.

\paragraph{Evaluation Protocol.}
Following Section~\ref{sec:evaluation_framework},
we evaluate routing performance at three complementary
levels. At the prediction level, we report MAE and
RMSE for both quality and cost predictions. At the
decision level, we report PIR for MCR; IBVR, IBVM,
FQR, and FSE for ICR; and AOG, ABV, and ABU for ACR.
At the frontier level, we compare the attainable
quality--cost trade-offs and their normalized area
under the curve (nAUC). Cost predictions are clipped
to their model-specific training ranges for the main
routing curves and prediction-error metrics, while
PIR uses the original cost predictions to preserve
their preference-conditioned decision properties.
All routing outcomes are evaluated using ground-truth
quality and cost. Full-information oracle routing
provides a common reference for each formulation by
optimizing the corresponding decision objectives
using ground-truth quantities.

\paragraph{Decision-Layer Runtime.}
We measure the computational overhead of the decision
layer independently of prediction and model execution.
Starting from identical prediction matrices already
loaded into memory, each decision procedure generates
50 assignment matrices of size $7468\times12$ in
double precision (\texttt{float64}). After warm-up,
we conduct six interleaved timing rounds on the same
CPU core. The runtime of each round is divided by 50,
and the mean across the six rounds is reported as the
amortized runtime per operating point. Training,
prediction, file I/O, model execution, and metric
computation are excluded from the timing measurements.
\subsection{Oracle Routing across Formulations}
\label{sec:oracle_experiments}

\begin{figure}[t]
    \centering
    \includegraphics[width=0.65\linewidth]
    {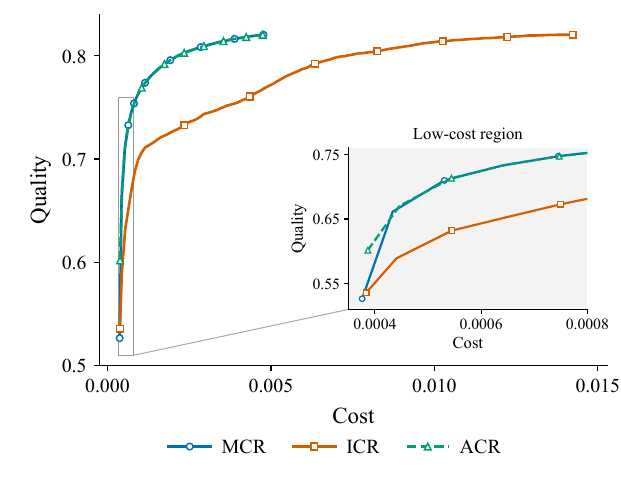}
    \caption{\textbf{Oracle quality--cost frontiers
    across the three routing formulations.}
    MCR, ICR, and ACR are evaluated on LLMRouterBench
    using ground-truth response quality and financial inference costs.
    The ACR frontier is obtained through deterministic
    integer optimization under aggregate budget
    constraints.
    The horizontal axis represents average inference
    cost per query in USD.
    The inset highlights the differences among the
    three formulations in the low-cost region.}
    \label{fig:oracle_frontiers}
\end{figure}

We first compare MCR, ICR, and ACR under full
information to investigate their intrinsic differences
independently of prediction errors.
Using ground-truth response quality and inference cost,
we construct the oracle quality--cost frontiers by
varying the corresponding control parameter of each
formulation.
Figure~\ref{fig:oracle_frontiers} presents the resulting
trade-offs on LLMRouterBench, with an enlarged view
of the low-cost region.

\paragraph{The Benefits of Flexible Resource Allocation.}
Across much of the observed quality range, ICR
requires substantially higher inference cost
than MCR and ACR to achieve comparable response
quality.
For example, achieving an average quality of
approximately $0.80$ requires an average inference
cost of about \$0.0073 under ICR, compared with
approximately \$0.0022 under MCR and ACR,
representing a roughly $3.3$-fold difference
in resource cost.
This difference reflects the benefits of flexible
resource allocation.
While ICR optimizes each query within its 
resource budget, ACR distributes shared resources
across queries according to their potential contributions
to overall response quality.
These observations are consistent with the
aggregate-budget dominance established in
Section~\ref{sec:b_g_relationship}, highlighting
the importance of resource allocation in addition
to the total amount of available resources.

\paragraph{Empirical Proximity between MCR and ACR.}
The oracle frontiers of MCR and ACR nearly overlap
across most of their shared cost range, with more
visible differences in the lowest-cost region.
The normalized areas under the oracle frontiers
are $0.8175$, $0.8082$, and $0.8178$ for MCR, ICR,
and ACR, respectively.
This empirical proximity is consistent with the
Lagrangian relationship established in
Section~\ref{sec:p_g_relationship}: every MCR oracle
assignment is optimal for ACR under an aggregate
budget equal to its cost, while deterministic
ACR can additionally attain unsupported operating
points beyond those recoverable through a common
linear cost penalty.
The observed frontiers demonstrate that marginal
decision-making through a common cost penalty
achieves resource efficiency comparable to joint
aggregate-budget optimization in our experimental
setting.

The oracle results establish the routing formulation
itself as a determinant of attainable quality--cost
trade-offs, independently of prediction accuracy.
They also reveal that distinct economic decision
mechanisms can achieve comparable resource efficiency.
Evaluating learned routing methods therefore requires
characterizing both their attainable quality--cost
frontiers and their effectiveness in fulfilling
formulation-specific decision objectives.
\subsection{Prediction Performance}
\label{sec:prediction_experiments}

We first evaluate the quality and cost prediction
accuracy of the eight routing methods by computing
MAE and RMSE over all test query--model pairs,
using the original quality predictions and clipped
cost predictions.
Since the three routing formulations share the same
underlying predictors, the results reported in
Table~\ref{tab:prediction_performance} provide a
formulation-independent characterization of their
predictive capabilities.

\begin{table}[t]
    \centering
    \small
    \caption{\textbf{Prediction performance of the
    eight routing methods.}
    Quality and cost prediction errors are computed
    over all test query--model pairs.
    Financial cost errors are expressed in USD.
    Results are reported as mean $\pm$ standard
    deviation over five runs with different random
    seeds.
    Bold values indicate the lowest mean error
    for each metric.}
    \label{tab:prediction_performance}
    \setlength{\tabcolsep}{4pt}
    \resizebox{\linewidth}{!}{
    \begin{tabular}{lcccc}
        \toprule
        \textbf{Method} &
        \textbf{Quality MAE $\downarrow$} &
        \textbf{Cost MAE $\downarrow$} &
        \textbf{Quality RMSE $\downarrow$} &
        \textbf{Cost RMSE $\downarrow$} \\
        \midrule

        CarrotRouter
        & $0.3804 \pm 0.0000$
        & $0.011263 \pm 0.000000$
        & $0.4303 \pm 0.0000$
        & $0.029878 \pm 0.000000$ \\

        MLP
        & $0.3760 \pm 0.0026$
        & $0.011276 \pm 0.000267$
        & $0.4409 \pm 0.0019$
        & $0.028862 \pm 0.000388$ \\

        kNN
        & $0.4107 \pm 0.0000$
        & $0.014177 \pm 0.000000$
        & $0.4401 \pm 0.0000$
        & $0.029755 \pm 0.000000$ \\

        GraphRouter
        & $0.3838 \pm 0.0017$
        & $0.019448 \pm 0.005218$
        & $0.4350 \pm 0.0005$
        & $0.042627 \pm 0.000893$ \\

        SaveRouter
        & $0.3508 \pm 0.0015$
        & $\mathbf{0.009634 \pm 0.000117}$
        & $\mathbf{0.4165 \pm 0.0004}$
        & $0.027866 \pm 0.000062$ \\

        UniRoute
        & $0.3724 \pm 0.0075$
        & $0.015119 \pm 0.001342$
        & $0.4250 \pm 0.0005$
        & $0.037589 \pm 0.000487$ \\

        EmbedLLM
        & $0.3583 \pm 0.0004$
        & $0.011205 \pm 0.000180$
        & $0.4237 \pm 0.0001$
        & $\mathbf{0.025696 \pm 0.000074}$ \\

        MIRT
        & $\mathbf{0.3413 \pm 0.0019}$
        & $0.017760 \pm 0.000145$
        & $0.4297 \pm 0.0060$
        & $0.035458 \pm 0.000271$ \\

        \bottomrule
    \end{tabular}
    }
\end{table}

The eight routing methods exhibit distinct strengths
in estimating response quality and inference cost.
MIRT achieves the lowest quality MAE ($0.3413$),
SaveRouter achieves both the lowest quality RMSE
($0.4165$) and cost MAE ($0.009634$), and EmbedLLM
attains the lowest cost RMSE ($0.025696$).
The rankings also differ between quality and cost
prediction: MIRT achieves the lowest quality MAE
while exhibiting relatively large cost prediction
errors. These results highlight the complementary
roles of quality and cost estimation in cost-aware
routing.

The downstream consequences of these prediction
errors depend on the optimization structure of each
routing formulation, as characterized theoretically
in Section~\ref{sec:prediction_errors}.
These prediction results therefore provide a common
reference for examining how predictive capabilities
translate into routing performance under different
economic decision objectives.
\subsection{Routing Performance across Formulations}
\label{sec:routing_experiments}

\begin{figure}[t]
    \centering
    \includegraphics[width=\linewidth]
    {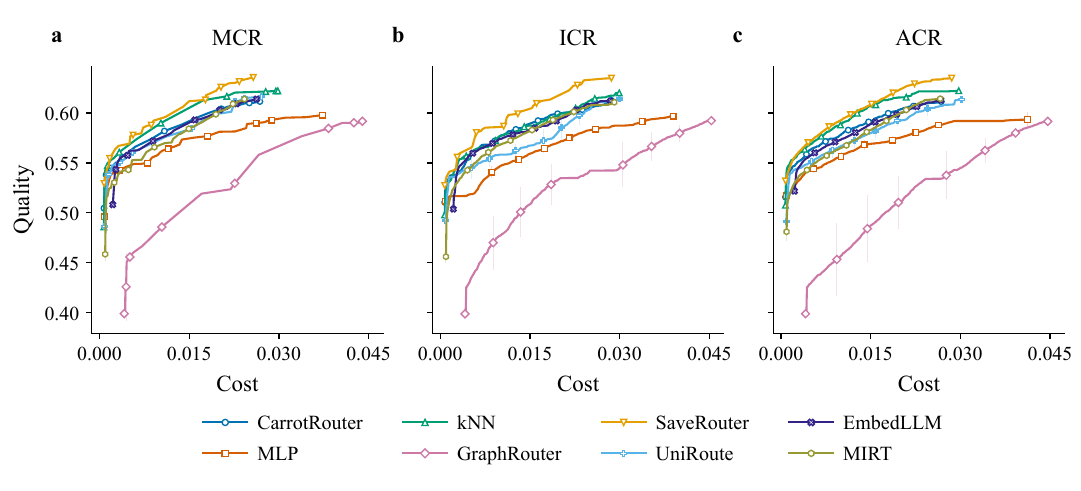}
    \caption{\textbf{Quality--cost trade-offs of eight
    learned routing methods across the three routing
    formulations.}
    \textbf{a}, MCR.
    \textbf{b}, ICR.
    \textbf{c}, ACR.
    Each routing method shares its underlying quality
    and cost predictors across the three formulations,
    while the downstream decision rules differ.
    All operating points are evaluated using ground-truth
    response quality and financial inference costs.
    For visualization, operating points with identical
    realized costs are first consolidated within each
    seed and subsequently grouped into bins of width
    $10^{-4}$ on the normalized cost scale.
    Curves and variability bands are constructed from
    the available observations, with equal weighting
    across the seeds represented in each bin.}
    \label{fig:learned_routing_comparison}
\end{figure}

We next evaluate the eight learned routing methods
under MCR, ICR, and ACR using their shared quality
and cost predictors. Figure~\ref{fig:learned_routing_comparison}
presents the resulting quality--cost trade-offs obtained
by varying the corresponding control parameter of each
formulation. SaveRouter and kNN generally achieve
favorable quality--cost trade-offs across the three
formulations, whereas GraphRouter exhibits comparatively
lower response quality and greater variability. We examine
these results using both frontier-based and formulation-specific
metrics introduced in Section~\ref{sec:evaluation_framework}.
For each seed and formulation, nAUC is computed from the
operating points before visualization binning using the
union-range integration protocol. All quantitative results
are reported as mean and standard deviation across five runs.

\subsubsection{Preference-Conditioned Decision Quality}
\label{sec:results_p}

Table~\ref{tab:p_routing_results} summarizes routing
performance under MCR using PIR and nAUC, which characterize
preference-conditioned utility regret and attainable
quality--cost trade-offs, respectively. PIR is computed
by exact integration over the normalized preference domain
$\alpha\in[0,1]$ using unclipped cost predictions and common
ground-truth normalization bounds, while nAUC is computed
from the 150 original cost-preference configurations
using clipped cost predictions.

\begin{table}[t]
    \centering
    \small
    \caption{\textbf{Routing performance under MCR.}
    PIR measures preference-conditioned utility regret,
    while nAUC summarizes the attainable quality--cost
    frontier.
    Results are reported as mean $\pm$ standard
    deviation across five random seeds.
    Bold values indicate the best mean performance
    among learned routing methods.}
    \label{tab:p_routing_results}
    \renewcommand{\arraystretch}{1.10}
    \setlength{\tabcolsep}{5pt}
    \begin{tabular}{lcc}
        \toprule
        \textbf{Method} &
        \textbf{PIR $\downarrow$} &
        \textbf{nAUC $\uparrow$} \\
        \midrule

        CarrotRouter
        & $0.1122 \pm 0.0000$
        & $0.5894 \pm 0.0000$ \\

        MLP
        & $0.1274 \pm 0.0016$
        & $0.5638 \pm 0.0058$ \\

        kNN
        & $0.1069 \pm 0.0000$
        & $0.5981 \pm 0.0000$ \\

        GraphRouter
        & $0.1328 \pm 0.0013$
        & $0.3403 \pm 0.1236$ \\

        SaveRouter
        & $\mathbf{0.1015 \pm 0.0009}$
        & $\mathbf{0.6037 \pm 0.0011}$ \\

        UniRoute
        & $0.1145 \pm 0.0027$
        & $0.5767 \pm 0.0049$ \\

        EmbedLLM
        & $0.1130 \pm 0.0010$
        & $0.5682 \pm 0.0024$ \\

        MIRT
        & $0.1127 \pm 0.0013$
        & $0.5818 \pm 0.0017$ \\

        \midrule

        Oracle
        & $0.0000 \pm 0.0000$
        & $0.8175 \pm 0.0000$ \\

        \bottomrule
    \end{tabular}
\end{table}

Among the learned routing methods, SaveRouter achieves
both the lowest PIR ($0.1015$) and the highest nAUC
($0.6037$), followed by kNN with a PIR of $0.1069$
and an nAUC of $0.5981$. The full-information oracle
achieves zero PIR and an nAUC of $0.8175$, indicating
considerable room for improving learned routing decisions.

Comparison with Table~\ref{tab:prediction_performance}
reveals differences between prediction accuracy and
preference-conditioned decision quality. MIRT achieves
the lowest quality MAE but ranks fourth in mean PIR,
whereas kNN exhibits the highest quality MAE ($0.4107$)
and the second-lowest PIR. These results reflect the
importance of marginal quality--cost comparisons in MCR,
where routing decisions depend on relative predictions
across candidate models.

The PIR and nAUC rankings also differ: EmbedLLM achieves
a lower PIR than UniRoute ($0.1130$ versus $0.1145$),
while UniRoute achieves a higher nAUC ($0.5767$ versus
$0.5682$). This distinction motivates the evaluation of
preference calibration alongside attainable frontier quality,
as characterized in Section~\ref{sec:frontier_invariance}.
To isolate the distinction between the two metrics from
differences in cost preprocessing and preference coverage,
Section~\ref{sec:preference_calibration_experiments}
conducts a controlled cost-rescaling experiment.

\subsubsection{Individual Budget Violations and Quality}
\label{sec:results_b}

Table~\ref{tab:b_routing_results} presents routing
performance under ICR in terms of individual budget
violations, feasibility prediction, constrained quality
optimality, and attainable frontier quality. At each
budget point, the ICR-specific metrics are evaluated on
queries with at least one truly feasible candidate model,
with FQR further restricted to budget-compliant decisions.
Each metric is averaged over the budget points at which
it is defined.

\begin{table}[t]
    \centering
    \small
    \caption{\textbf{Routing performance under ICR.}
    IBVR and FSE are reported as proportions,
    and IBVM is expressed in USD.
    FQR is evaluated only on budget-compliant
    decisions within the set of queries with
    at least one truly feasible candidate model.
    Results are reported as mean $\pm$ standard
    deviation across five runs.
    Bold values indicate the best mean performance
    among learned routing methods.}
    \label{tab:b_routing_results}
    \renewcommand{\arraystretch}{1.10}
    \setlength{\tabcolsep}{4pt}
    \begin{tabular}{lccccc}
        \toprule
        \textbf{Method} &
        \textbf{IBVR $\downarrow$} &
        \textbf{IBVM $\downarrow$} &
        \textbf{FQR $\downarrow$} &
        \textbf{FSE $\downarrow$} &
        \textbf{nAUC $\uparrow$} \\
        \midrule

        CarrotRouter
        & $0.0808 \pm 0.0023$
        & $\mathbf{0.000624 \pm 0.000020}$
        & $0.1856 \pm 0.0019$
        & $0.1393 \pm 0.0031$
        & $0.5888 \pm 0.0002$ \\

        MLP
        & $0.1432 \pm 0.0311$
        & $0.001337 \pm 0.000197$
        & $0.2015 \pm 0.0033$
        & $0.1658 \pm 0.0085$
        & $0.5612 \pm 0.0039$ \\

        kNN
        & $\mathbf{0.0784 \pm 0.0017}$
        & $0.000686 \pm 0.000024$
        & $0.1958 \pm 0.0011$
        & $0.2191 \pm 0.0055$
        & $0.5925 \pm 0.0003$ \\

        GraphRouter
        & $0.4816 \pm 0.1639$
        & $0.024827 \pm 0.010954$
        & $0.2881 \pm 0.0222$
        & $0.3816 \pm 0.0950$
        & $0.3491 \pm 0.1327$ \\

        SaveRouter
        & $0.0994 \pm 0.0126$
        & $0.001202 \pm 0.000124$
        & $\mathbf{0.1692 \pm 0.0023}$
        & $\mathbf{0.1108 \pm 0.0027}$
        & $\mathbf{0.6024 \pm 0.0008}$ \\

        UniRoute
        & $0.0876 \pm 0.0042$
        & $0.001624 \pm 0.000279$
        & $0.2002 \pm 0.0044$
        & $0.1946 \pm 0.0102$
        & $0.5774 \pm 0.0061$ \\

        EmbedLLM
        & $0.2019 \pm 0.0092$
        & $0.001706 \pm 0.000101$
        & $0.1857 \pm 0.0020$
        & $0.2038 \pm 0.0094$
        & $0.5688 \pm 0.0031$ \\

        MIRT
        & $0.0898 \pm 0.0087$
        & $0.001699 \pm 0.000189$
        & $0.2383 \pm 0.0031$
        & $0.3523 \pm 0.0159$
        & $0.5817 \pm 0.0027$ \\

        \midrule

        Oracle
        & $0.0000 \pm 0.0000$
        & $0.000000 \pm 0.000000$
        & $0.0000 \pm 0.0000$
        & $0.0000 \pm 0.0000$
        & $0.8082 \pm 0.0001$ \\

        \bottomrule
    \end{tabular}
\end{table}

The routing methods exhibit different strengths in quality
optimization and individual budget violations. SaveRouter
achieves the lowest FQR ($0.1692$) and FSE ($0.1108$),
together with the highest nAUC ($0.6024$), while kNN
achieves the lowest IBVR ($0.0784$) and CarrotRouter
achieves the lowest IBVM ($0.000624$). SaveRouter leads to
higher budget violation rates and magnitudes than both
kNN and CarrotRouter; its IBVR is $0.0994$, compared with
$0.0784$ for kNN. These results show that achieving high response quality and staying within individual budgets are distinct aspects of ICR performance.

Feasibility prediction and realized budget violations
also exhibit different patterns. MIRT has a substantially
higher FSE than EmbedLLM ($0.3523$ versus $0.2038$),
yet achieves a lower IBVR ($0.0898$ versus $0.2019$).
This discrepancy reflects the different scopes of the two
metrics: FSE measures feasibility misclassification across
all candidate models for eligible queries, including both
false-feasible and false-infeasible predictions, while IBVR
measures violations associated with the selected models.
Together with FQR, which characterizes quality regret among
budget-compliant decisions, these metrics capture complementary
aspects of routing under individual resource constraints.

\subsubsection{Aggregate Resource Allocation}
\label{sec:results_g}

Table~\ref{tab:g_routing_results} summarizes routing
performance under ACR in terms of allocation quality,
aggregate budget violations, resource utilization, and
attainable frontier quality. AOG is computed at operating
points satisfying the true aggregate budget, using the
expected-budget oracle as the reference. ABV and ABU
are evaluated at all allocatable budget points for which
the corresponding metrics are defined. Each metric is
averaged over its respective evaluation points.

\begin{table}[t]
    \centering
    \small
    \caption{\textbf{Routing performance under ACR.}
    AOG measures the quality gap relative to the
    expected-budget oracle at budget-compliant
    operating points.
    ABV measures excess average inference cost
    in USD, and ABU measures budget utilization,
    with $1$ indicating full utilization at a
    given budget point.
    Results are reported as mean $\pm$ standard
    deviation across five runs.
    Bold values indicate the best mean performance
    among learned routing methods.
    No preferred direction is assigned to ABU.}
    \label{tab:g_routing_results}
    \renewcommand{\arraystretch}{1.10}
    \setlength{\tabcolsep}{4pt}
    \begin{tabular}{lcccc}
        \toprule
        \textbf{Method} &
        \textbf{AOG $\downarrow$} &
        \textbf{ABV $\downarrow$} &
        \textbf{ABU} &
        \textbf{nAUC $\uparrow$} \\
        \midrule

        CarrotRouter
        & $0.2428 \pm 0.0016$
        & $\mathbf{0.000000 \pm 0.000000}$
        & $0.7663 \pm 0.0040$
        & $0.5911 \pm 0.0000$ \\

        MLP
        & $0.2655 \pm 0.0080$
        & $0.000094 \pm 0.000191$
        & $0.7995 \pm 0.0659$
        & $0.5655 \pm 0.0056$ \\

        kNN
        & $0.2396 \pm 0.0021$
        & $\mathbf{0.000000 \pm 0.000000}$
        & $0.6167 \pm 0.0108$
        & $0.6021 \pm 0.0000$ \\

        GraphRouter
        & $0.2367 \pm 0.0106$
        & $0.030479 \pm 0.008510$
        & $3.2941 \pm 1.8393$
        & $0.3467 \pm 0.1266$ \\

        SaveRouter
        & $\mathbf{0.2111 \pm 0.0187}$
        & $0.000612 \pm 0.000321$
        & $1.0079 \pm 0.0396$
        & $\mathbf{0.6080 \pm 0.0014}$ \\

        UniRoute
        & $0.2360 \pm 0.0191$
        & $0.000351 \pm 0.000230$
        & $0.9848 \pm 0.1149$
        & $0.5819 \pm 0.0047$ \\

        EmbedLLM
        & $0.2123 \pm 0.0009$
        & $0.001297 \pm 0.000215$
        & $1.3741 \pm 0.0796$
        & $0.5701 \pm 0.0025$ \\

        MIRT
        & $0.2558 \pm 0.0037$
        & $0.001852 \pm 0.000687$
        & $0.7469 \pm 0.0884$
        & $0.5840 \pm 0.0019$ \\

        \midrule

        Oracle
        & $0.0000 \pm 0.0000$
        & $0.000000 \pm 0.000000$
        & $0.6198 \pm 0.0315$
        & $0.8178 \pm 0.0000$ \\

        \bottomrule
    \end{tabular}
\end{table}

SaveRouter achieves the lowest mean conditional AOG
($0.2111$) and the highest nAUC ($0.6080$) among the
learned routing methods, with non-zero ABV and a mean
ABU of $1.0079$. CarrotRouter and kNN, by comparison,
achieve zero ABV to the reported numerical precision,
with larger conditional quality gaps. These results highlight different strengths among routing methods in allocating shared budgets and staying within them.

The conditional nature of AOG is particularly relevant
when comparing methods with different budget violations
patterns. GraphRouter achieves a lower mean AOG than
CarrotRouter ($0.2367$ versus $0.2428$), accompanied
by an ABV of $0.030479$ and a mean ABU of $3.2941$.
EmbedLLM similarly achieves a relatively small mean AOG
($0.2123$), with non-zero ABV and a mean ABU of $1.3741$.
Because AOG is evaluated over potentially different subsets
of budget-compliant operating points, its interpretation
requires accounting for aggregate budget violations and
feasible-budget coverage.

The expected-budget oracle itself exhibits a mean ABU
of $0.6198$, illustrating that quality-optimal allocation
can leave part of the available resources unused. Budget
utilization thus provides diagnostic information about
resource consumption, complementing allocation quality
and aggregate budget violations.

\subsubsection{Cross-Formulation Analysis}
\label{sec:cross_formulation_experiments}

The eight learned routing methods exhibit identical rankings
in mean nAUC across MCR, ICR, and ACR: SaveRouter, kNN,
CarrotRouter, MIRT, UniRoute, EmbedLLM, MLP, and GraphRouter,
in descending order. This consistency suggests that the
underlying predictors play a substantial role in shaping
attainable quality--cost trade-offs across different decision
structures in the evaluated setting.

Formulation-specific metrics reveal a different pattern.
SaveRouter achieves the lowest PIR under MCR, the lowest
FQR and FSE under ICR, and the lowest mean conditional AOG
under ACR. Meanwhile, kNN achieves the lowest IBVR under
ICR, CarrotRouter achieves the lowest IBVM, and both methods
achieve zero ABV to the reported precision under ACR.
Thus, the methods with the highest nAUC are not necessarily the best at staying within budgets.

Together, these results identify prediction accuracy,
attainable frontier quality, and objective-specific decision
quality as complementary dimensions of cost-aware routing
performance. The shared predictors yield consistent frontier
rankings across formulations, while their effectiveness in
fulfilling specific decision objectives varies. These findings
highlight the importance of aligning routing evaluation with
the economic objectives of the intended application.
\subsection{Computational Efficiency}
\label{sec:efficiency_experiments}

As established in Section~\ref{sec:structural_properties},
MCR and ICR decompose into independent per-query
decisions, whereas ACR involves joint optimization
under an aggregate resource constraint.
We examine the practical computational implications
of these optimization structures by measuring the
execution time of the three decision procedures.
For each routing method, all three procedures start
from identical predicted quality and cost matrices
already loaded into memory.
Each timing round generates 50 assignment matrices
of size $7468\times12$ in double precision,
corresponding to 50 operating points.
After warming up each procedure, we conduct six
interleaved timing rounds on the same CPU core.
The total runtime of each round is divided by 50,
and the mean across the six rounds is reported
as the amortized runtime per operating point.
Training, prediction, file I/O, model execution,
and metric computation are excluded from the
measurements.

\begin{figure}[t]
    \centering
    \includegraphics[width=\linewidth]
    {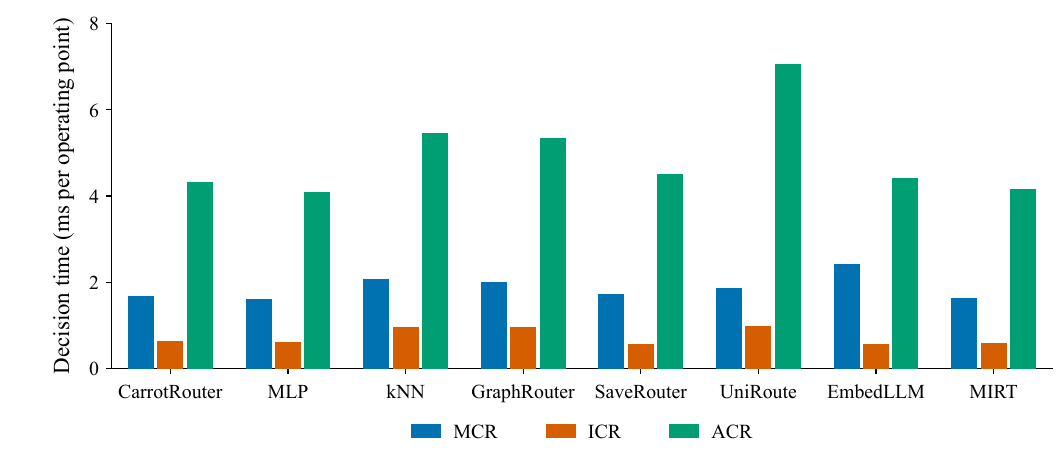}
    \caption{\textbf{Decision-layer computational
    efficiency across the three routing formulations.}
    Decision time is measured in milliseconds per
    operating point, with each operating point
    corresponding to an assignment of 7,468 queries
    across 12 candidate models.
    Each bar represents the mean amortized runtime
    across six interleaved timing rounds, with
    50 operating points generated per round.
    All three decision procedures use identical
    quality and cost predictions for each routing
    method.}
    \label{fig:decision_time}
\end{figure}

Figure~\ref{fig:decision_time} reveals a consistent
ordering of computational overhead across all eight
routing methods.
ICR achieves the lowest decision time, ranging from
$0.566$ to $0.997$ milliseconds per operating point,
followed by MCR ($1.623$--$2.416$ milliseconds)
and ACR ($4.095$--$7.063$ milliseconds).
These differences reflect the underlying optimization
structures and their computational implementations.
ICR selects the highest-quality model from an
individually feasible candidate set, while MCR
evaluates cost-adjusted quality across candidate
models.
Both formulations have linear computational
complexity in the number of query--model pairs,
with their observed runtime differences reflecting
implementation-level computational requirements.

ACR introduces additional computational overhead
through coordinated resource allocation across
queries.
The LP-based decision procedure generates assignments
for the entire workload of 7,468 queries within
a few milliseconds per operating point on an
amortized basis.
Together with the approximation guarantee established
in Corollary~\ref{cor:lp_rounding}, these results
demonstrate the practical computational efficiency
of LP-based aggregate resource allocation at the
evaluated workload scale.
\subsection{Frontier Invariance and Preference Calibration}
\label{sec:preference_calibration_experiments}

PIR and nAUC characterize distinct aspects of
MCR performance. As established in
Section~\ref{sec:frontier_invariance},
bijective reparameterizations of the cost preference
preserve the attainable quality--cost frontier while
potentially altering preference-conditioned regret.
To empirically examine this property, we conduct
a controlled experiment in which predicted inference
costs are systematically rescaled while predicted
response qualities remain unchanged:
\[
    \hat c_{ij}^{(a)}=a\hat c_{ij},
    \qquad
    a\in\{0.25,0.5,1,2,4\}.
\]
We apply this transformation to all eight learned
routing methods and a ground-truth control
(GT control), whose original quality and cost
predictions are identical to their ground-truth values.
The ground-truth evaluation quantities, cost
normalization bounds, and preference scale
remain fixed throughout the experiment.

We use unclipped cost predictions throughout
the experiment to preserve the affine transformation.
For each multiplier, we enumerate all decision
breakpoints over the complete preference domain
$\lambda\in[0,\infty)$, extending the finite
preference sweep used in the main routing experiments
to the complete attainable operating-point set.
PIR is computed by exact integration over the
normalized preference domain $\alpha\in[0,1]$
with a fixed preference scale.
We report changes in frontier-based nAUC and PIR
relative to the original cost predictions ($a=1$):
\[
\begin{aligned}
    \Delta\mathrm{nAUC}(a)
    &=
    \mathrm{nAUC}(a)-\mathrm{nAUC}(1),\\
    \Delta\mathrm{PIR}(a)
    &=
    \mathrm{PIR}(a)-\mathrm{PIR}(1).
\end{aligned}
\]

\begin{figure}[t]
    \centering
    \includegraphics[width=\linewidth]
    {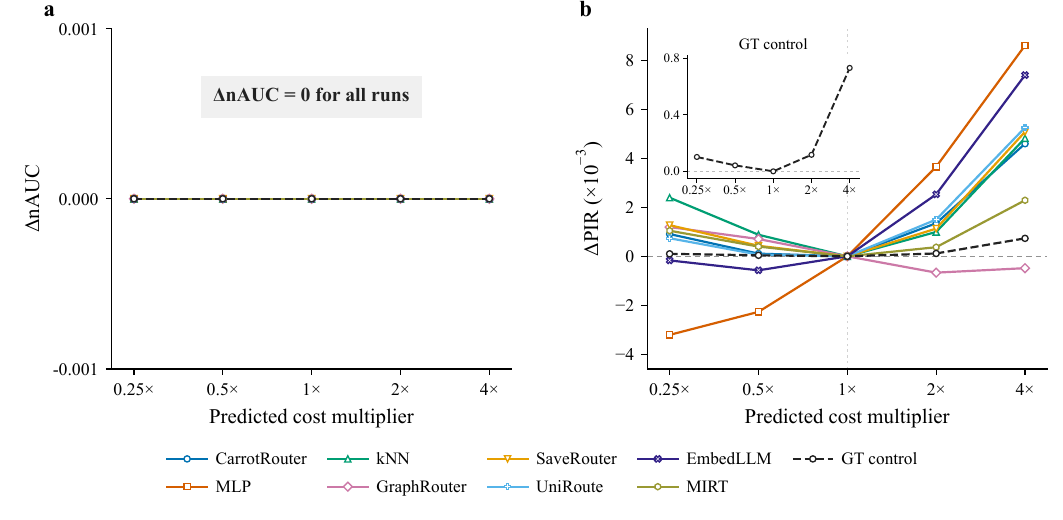}
    \caption{\textbf{Frontier invariance and preference
    sensitivity under predicted cost rescaling.}
    \textbf{a}, Changes in frontier-based nAUC relative
    to the original cost predictions.
    All routing methods retain identical attainable
    quality--cost operating-point sets across the
    evaluated positive cost multipliers.
    \textbf{b}, Corresponding changes in PIR, with
    an inset showing the ground-truth control.
    Positive values indicate increased preference-conditioned
    regret, whereas negative values indicate improved
    preference-conditioned decision quality.
    Predicted response qualities, ground-truth evaluation
    quantities, and the preference scale
    remain unchanged throughout the experiment.}
    \label{fig:cost_rescaling}
\end{figure}

\paragraph{Invariance of the Quality--Cost Frontier.}
As shown in Figure~\ref{fig:cost_rescaling}a,
frontier-based nAUC remains unchanged across all
evaluated routing methods, cost multipliers, and
random seeds, with identical attainable quality--cost
operating-point sets across the five cost multipliers.
These observations empirically corroborate
Proposition~\ref{prop:affine_cost_reparam}:
positive rescaling of predicted costs changes the
effective cost preference from $\lambda$ to
$a\lambda$ while preserving the set of routing
assignments attainable over the complete preference
domain. The attainable quality--cost frontier is therefore invariant to positive rescaling of predicted costs, even when routing decisions under given cost preferences change.

\paragraph{Sensitivity of Preference-Conditioned Regret.}
While the attainable quality--cost frontiers remain
unchanged, PIR varies across cost multipliers
(Figure~\ref{fig:cost_rescaling}b).
The ground-truth control achieves zero PIR at $a=1$,
corresponding to oracle-optimal routing decisions.
All other evaluated cost multipliers introduce positive
regret while preserving the optimal attainable frontier.
At $a=4$, for example, PIR increases from zero to $7.34\times10^{-4}$. This result shows that even with perfect quality predictions and an optimal quality--cost frontier, rescaling predicted costs can lead to utility loss under given cost preferences.

The learned routing methods exhibit more heterogeneous
responses to cost rescaling.
Increasing the predicted cost scale to $a=4$
increases PIR for seven of the eight methods.
For MLP, PIR increases from approximately $0.1274$
to $0.1360$, while for EmbedLLM it increases from
$0.1130$ to $0.1204$.
Reducing the cost scale improves preference-conditioned
decision quality for some methods: MLP achieves
a lower PIR of $0.1242$ at $a=0.25$, and EmbedLLM
achieves a lower PIR of $0.1124$ at $a=0.5$.
GraphRouter also exhibits a modest reduction in PIR
when its predicted cost scale is increased.
These heterogeneous responses reveal opportunities
for improving preference calibration in learned
routing methods. Systematic cost rescaling can
either amplify or partially compensate for existing
prediction-induced decision errors while preserving
the attainable quality--cost frontier.

These results identify preference calibration as
a distinct dimension of MCR performance.
Frontier-based nAUC characterizes the quality--cost trade-offs attainable by a routing policy, while PIR measures the utility loss under given cost preferences.
Their joint evaluation therefore characterizes both
attainable resource efficiency and the effectiveness
with which routing decisions respond to economic
or operational cost preferences.
\subsection{Generalization beyond Financial Costs}
\label{sec:energy_experiments}

Beyond financial cost, LLM inference consumes
physical resources and contributes to associated
carbon emissions.
To examine the applicability of our economic framework
to different resource costs, we conduct an additional
experiment using estimated inference energy consumption
as the cost measure.

\paragraph{Experimental Setting.}
We retain LLMRouterBench as the evaluation benchmark
and construct a pool of 16 open-weight LLMs using
publicly available measurement coefficients from
the ML.ENERGY Benchmark~\citep{chung2025mlenergy}.
For seven models, we use energy coefficients obtained
from the corresponding models, while for the remaining
nine models, we adopt proxy coefficients from related
models of comparable scale.
The output-generation energy consumption of model
$m_j$ for query $x_i$ is estimated as
\[
    E_{ij}
    =
    T_{ij}^{\mathrm{out}} e_j,
\]
where $T_{ij}^{\mathrm{out}}$ denotes the number of
generated tokens recorded in LLMRouterBench, and
$e_j$ denotes the model-specific energy consumption
coefficient in joules per output token.
These measurement-based coefficients provide a
consistent approximation of output-generation energy
across candidate models, excluding prompt processing
and request-specific variations in hardware and
serving conditions.

Energy costs are represented on a common normalized
scale as
\[
    c_{ij}^{\mathrm{energy}}
    =
    \frac{E_{ij}}{E_{\max}},
\]
where $E_{\max}>0$ is a common energy reference
shared across routing methods.
Energy consumption and budget violations are reported
in joules, while PIR follows the ground-truth min--max
normalization protocol introduced in
Section~\ref{sec:evaluation_p}.
Under a fixed electricity carbon intensity, operational
carbon emissions constitute a positive linear
transformation of energy consumption, yielding
equivalent routing decisions under consistently
rescaled cost preferences and budgets.

The dataset comprises 937 training queries,
235 validation queries, and 1,759 test queries.
We retain the eight routing methods, the three
decision formulations, and the shared-prediction
evaluation framework used in the financial-cost
experiments.
Results are reported across five random seeds
(42--46).

\begin{figure}[!htbp]
    \centering
    \includegraphics[
        width=0.9\linewidth,
        height=0.85\textheight,
        keepaspectratio
    ]{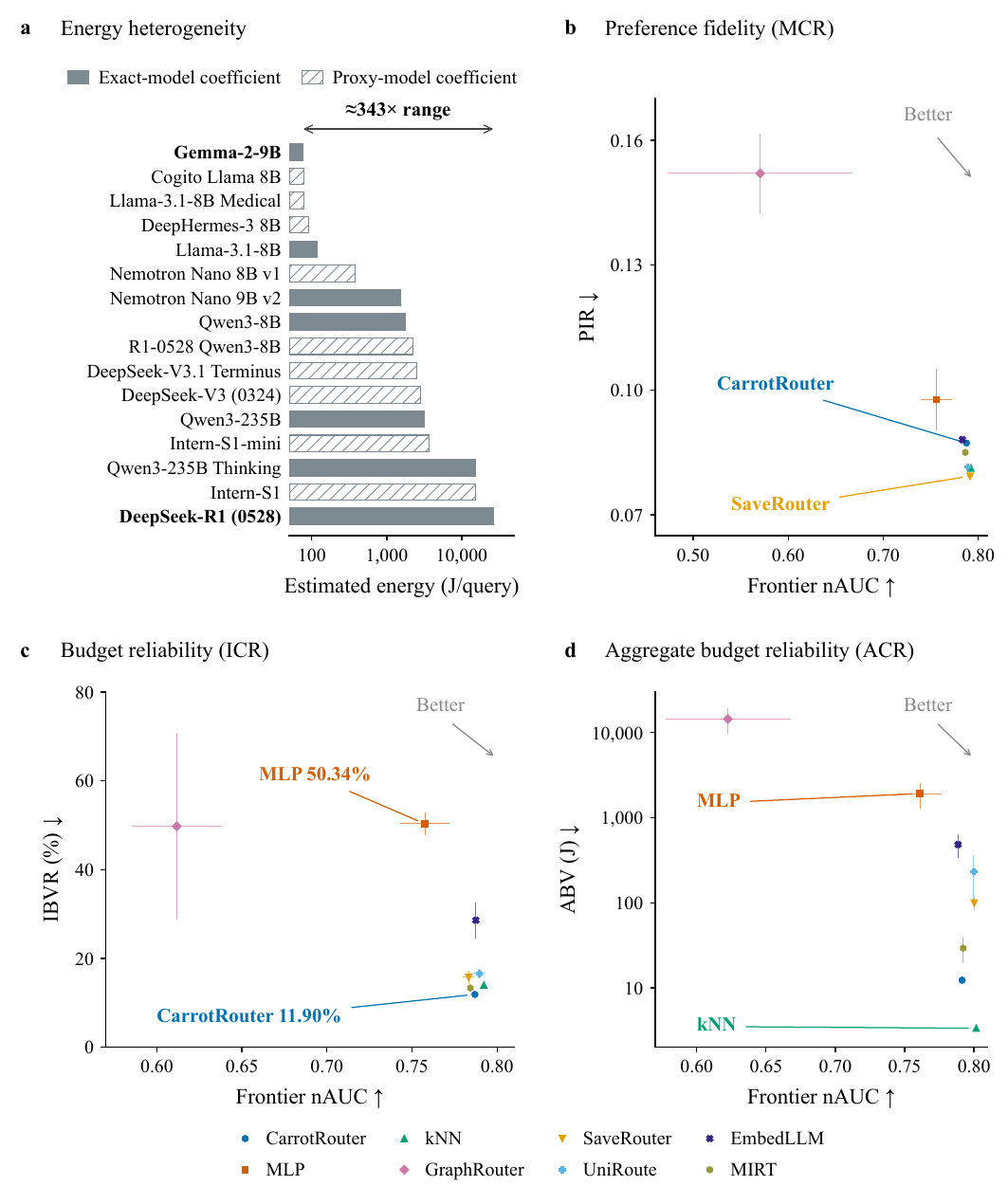}
    \caption{\textbf{Cost-aware LLM routing beyond
    financial costs.}
    \textbf{a}, Average estimated inference energy
    consumption of the 16 candidate LLMs.
    Solid and hatched bars distinguish coefficients
    obtained from the corresponding models and
    those adopted from proxy models, respectively.
    \textbf{b}, Frontier nAUC versus PIR under MCR.
    \textbf{c}, Frontier nAUC versus individual
    budget violation rate (IBVR) under ICR.
    \textbf{d}, Frontier nAUC versus aggregate
    budget violation (ABV) under ACR.
    Each point in \textbf{b--d} represents a routing
    method, with error bars indicating standard
    deviations across five random seeds where shown.
    Energy consumption in \textbf{a} and aggregate
    budget violation in \textbf{d} are displayed
    on logarithmic scales.
    Routing methods with similar quality--energy
    frontiers exhibit distinct preference-conditioned
    decision quality and resource constraint violations.}
    \label{fig:energy_routing}
\end{figure}

\paragraph{Heterogeneity of Inference Energy Consumption.}
As shown in Fig.~\ref{fig:energy_routing}a, estimated
inference energy consumption varies substantially
across the candidate models, ranging from approximately
$77.07$ J per query for Gemma-2-9B to
$26{,}407.39$ J per query for DeepSeek-R1-0528,
representing an approximately $343$-fold difference.
The estimated energy consumption of Qwen3-235B in thinking mode is approximately $4.75$ times that in non-thinking mode.
These observations highlight two sources of inference
energy heterogeneity: the energy efficiency of model
execution and model-specific generation behavior,
including the number of generated tokens.
Such heterogeneity creates opportunities for improving
energy efficiency through model selection.

\paragraph{Formulation-Specific Routing Performance.}
Under MCR (Fig.~\ref{fig:energy_routing}b),
kNN achieves the highest mean frontier nAUC
among the learned routing methods ($0.7921$),
closely followed by SaveRouter ($0.7913$).
SaveRouter achieves the lowest mean PIR ($0.0793$),
compared with $0.0812$ for kNN and $0.0872$ for
CarrotRouter.
These differences reveal that methods with comparable
quality--energy frontiers can exhibit distinct
preference-conditioned decision quality, extending
our observations on preference calibration to
physical resource costs.

Under ICR (Fig.~\ref{fig:energy_routing}c),
the differences in individual budget violations
are particularly pronounced.
MLP achieves a frontier nAUC of $0.7576$,
compared with $0.7870$ for CarrotRouter, while
their mean individual budget violation rates
are $50.34\%$ and $11.90\%$, respectively.
Thus, a difference of only $0.03$ in nAUC corresponds to a more than fourfold difference in individual energy budget violation rates.

Under ACR (Fig.~\ref{fig:energy_routing}d),
kNN and SaveRouter achieve nearly identical
mean frontier nAUC values ($0.8016$ and
$0.8002$, respectively), while their aggregate
budget violations are $3.34$ J and $99.39$ J
per query, respectively.
MLP achieves a frontier nAUC of $0.7610$
with an aggregate budget violation of
$1{,}923.82$ J per query, approximately $576$
times that of kNN.
These substantial differences in budget violations
among methods with comparable frontier quality
highlight the importance of evaluating aggregate
resource allocation against given energy
budgets.

The distinction between attainable frontier quality
and objective-specific decision quality persists
across different query collections, candidate model
pools, and resource cost measures.
Together with the financial-cost experiments, these
results support the separation between what
constitutes a cost and how cost enters the
decision-making process.
By characterizing how inference resources are
valued, constrained, and allocated, our economic
framework provides a common foundation for managing
both financial cost and energy resource
consumption, contributing to the development of
more resource-efficient artificial intelligence
systems.

\section{Theoretical Analysis}
\label{sec:theoretical_analysis}

\begin{table}[ht]
\centering
\small
\caption{\textbf{Overview of theoretical results.}
The table summarizes the main research questions
and findings concerning the optimization structure,
mathematical relationships, prediction sensitivity,
and evaluation properties of MCR, ICR, and ACR.
Each topic links to the corresponding theoretical
analysis.}
\label{tab:theory_overview}

\setlength{\tabcolsep}{5pt}
\renewcommand{\arraystretch}{1.35}

\begin{tabularx}{\linewidth}{
    @{}
    >{\raggedright\arraybackslash}p{0.23\linewidth}
    >{\raggedright\arraybackslash}p{0.27\linewidth}
    >{\raggedright\arraybackslash}X
    @{}
}

\toprule

\textbf{Topic}
&
\textbf{Research Question}
&
\textbf{Main Finding}
\\

\midrule

\multicolumn{3}{@{}l}{
    \textit{I. Optimization Structure and Relationships}
}
\\
\addlinespace[3pt]

\theoryref{sec:structural_properties}{Structural Properties}
&
How difficult are the three routing problems?
&
MCR and ICR are separable across queries.
ACR is NP-hard but admits an LP-rounding
approximation with an absolute average-quality
gap of at most $1/N$.
\\

\addlinespace[4pt]

\theoryref{sec:b_g_relationship}{ICR vs.\ ACR}
&
What is the benefit of sharing resources across
individual queries?
&
ACR weakly dominates ICR under matched total
budgets and is equivalent to optimally allocating
individual budgets across queries.
\\

\addlinespace[4pt]

\theoryref{sec:p_g_relationship}{MCR vs.\ ACR}
&
When can marginal cost penalties recover
aggregate-budget-optimal decisions?
&
Exact recovery in deterministic routing is
limited to supported outcomes.
Randomization enables an exact penalty-based
characterization under expected aggregate
budget constraints.
\\

\addlinespace[4pt]

\theoryref{sec:b_p_relationship}{ICR vs.\ MCR}
&
When can individual budgets be replaced by
a common cost penalty?
&
Exact recovery requires a common penalty
coefficient supporting all individual
query-level decisions.
\\

\midrule

\multicolumn{3}{@{}l}{
    \textit{II. Special Cases and Prediction Sensitivity}
}
\\
\addlinespace[3pt]

\theoryref{sec:binary_quality}{Binary Quality}
&
Under what conditions do the three routing
formulations coincide?
&
Binary quality enables exact greedy optimization
for ACR and frontier equivalence among the three
formulations under additional cost-structure
conditions.
\\

\addlinespace[4pt]

\theoryref{sec:prediction_errors}{Prediction Errors}
&
How do prediction errors affect different
routing decisions?
&
Prediction errors propagate through distinct
mechanisms: perturbation of cost-adjusted quality
in MCR, individual budget feasibility in ICR,
and cross-query resource allocation in ACR.
\\

\bottomrule

\end{tabularx}
\end{table}
Having established MCR, ICR, and ACR as three formulations of cost-aware LLM routing,
we now investigate their mathematical properties,
interrelationships, and implications for routing
evaluation.
Our analysis is organized along three complementary
directions: (i) the optimization structure and
mathematical relationships among the three
formulations; (ii) their equivalence under special
conditions and sensitivity to prediction errors;
and (iii) the implications of these properties
for routing evaluation.
Table~\ref{tab:theory_overview} summarizes the main
research questions and theoretical findings.
Detailed proofs are provided in
Appendix~\ref{app:proofs}.

\subsection{Structural Properties and Decomposability}
\label{sec:structural_properties}

MCR, ICR, and ACR operate on the same quality--cost
landscape but impose different structures on routing
decisions. We examine their decomposability,
computational complexity, approximation properties,
and monotonicity with respect to cost penalties
or budgets.
Let $V_{\mathrm{ICR}}(\mathbf b)$ and
$V_{\mathrm{ACR}}(B)$ denote the optimal average
response quality attained by ICR and ACR under
their respective budget constraints.
Detailed proofs are provided in
Appendix~\ref{app:proofs_structural}.

\paragraph{Decomposability and Complexity.}

\begin{proposition}[Decomposability and Complexity]
\label{prop:decomposability}
Under the additive quality and cost structure defined
in Section~\ref{sec:preliminaries}, and assuming
that all model assignments are admissible before
imposing the specified cost constraints, the following
hold:

\begin{enumerate}
    \item \textbf{MCR and ICR} decompose into independent
    per-query optimization problems and can be solved
    in $O(NK)$ time given the quality and cost values.

    \item \textbf{ACR} is equivalent to a multiple-choice
    knapsack problem and is NP-hard in general, even
    with only two candidate models.
\end{enumerate}
\end{proposition}

The difference in computational complexity arises
from the scope of resource allocation.
MCR and ICR admit independent model selection
for each query, whereas the shared budget in ACR
couples model assignments across queries, giving
rise to the multiple-choice knapsack
structure~\citep{szkaliczki2025mckp}.

\paragraph{LP Relaxation and Approximation.}
Let $z_{ij}\in\{0,1\}$ indicate whether model
$m_j$ is selected for query $x_i$.
Relaxing the binary assignment variables to
continuous variables yields the following
linear programming (LP) problem:
\[
\begin{aligned}
    V_{\mathrm{LP}}(B)
    = \max_{\mathbf z}\quad
    & \frac{1}{N}
      \sum_{i=1}^{N}\sum_{j=1}^{K}q_{ij}z_{ij}\\
    \mathrm{s.t.}\quad
    & \sum_{i=1}^{N}\sum_{j=1}^{K}c_{ij}z_{ij}
      \leq B,\\
    & \sum_{j=1}^{K}z_{ij}=1,
      \quad \forall i,\\
    & z_{ij}\geq 0,
      \quad \forall i,j.
\end{aligned}
\]
The relaxed feasible set contains all feasible
deterministic assignments, so $V_{\mathrm{LP}}(B)$
provides an upper bound on $V_{\mathrm{ACR}}(B)$.
With a single aggregate budget constraint, an
optimal basic feasible solution has at most one
fractional query~\citep{szkaliczki2025mckp},
enabling deterministic resource allocation
through LP rounding.

\begin{corollary}[Near-Optimal LP Rounding]
\label{cor:lp_rounding}
Consider a feasible ACR instance with
$q_{ij}\in[0,1]$ and a single aggregate budget
constraint.
Let $\mathbf z^{\mathrm{LP}}$ be an optimal basic
feasible solution of its LP relaxation, with
optimal average quality $V_{\mathrm{LP}}(B)$.
There exists a feasible deterministic assignment
$\pi_{\mathrm{round}}$, obtained by rounding at most
one fractional query to the lowest-cost model among
those assigned positive LP weights, such that
\begin{equation}
\label{eq:lp_rounding_gap}
\begin{aligned}
    0
    &\leq V_{\mathrm{ACR}}(B)
    -Q(\pi_{\mathrm{round}})\\
    &\leq V_{\mathrm{LP}}(B)
    -Q(\pi_{\mathrm{round}})\\
    &\leq \frac{1}{N}.
\end{aligned}
\end{equation}
\end{corollary}

LP optimization and rounding thus provide a
polynomial-time approximation whose absolute
average-quality gap decreases with the number
of queries.
This property makes LP-based optimization
particularly attractive for large-scale aggregate
resource allocation.

\paragraph{Monotonicity.}

\begin{proposition}[Monotonicity]
\label{prop:monotonicity}
The oracle routing outcomes satisfy the following
properties whenever the corresponding optimization
problems are feasible:

\begin{enumerate}
    \item \textbf{MCR.}
    For any $0\leq\lambda_1<\lambda_2$ and
    corresponding oracle assignments
    $\pi_1=\pi_{\mathrm{MCR}}^{\star}(\lambda_1)$
    and
    $\pi_2=\pi_{\mathrm{MCR}}^{\star}(\lambda_2)$,
    \begin{equation}
    \label{eq:p_monotonicity}
    \begin{aligned}
        C(\pi_1)&\geq C(\pi_2),\\
        Q(\pi_1)&\geq Q(\pi_2).
    \end{aligned}
    \end{equation}

    \item \textbf{ICR.}
    For any two individual budget vectors
    $\mathbf b'\succeq\mathbf b$, where the
    inequality holds componentwise,
    \[
        V_{\mathrm{ICR}}(\mathbf b')
        \geq V_{\mathrm{ICR}}(\mathbf b).
    \]

    \item \textbf{ACR.}
    For any two aggregate budgets $B'\geq B$,
    \[
        V_{\mathrm{ACR}}(B')
        \geq V_{\mathrm{ACR}}(B).
    \]
\end{enumerate}
\end{proposition}

These monotonicity properties reflect two distinct
mechanisms of resource control.
MCR regulates resource consumption through its
valuation of cost: increasing the cost penalty
reduces or preserves both oracle cost and quality.
ICR and ACR regulate resource consumption through
explicit constraints: increasing the available
budget expands the feasible set and preserves
or improves optimal response quality.
\subsection{Relationships among Routing Formulations}
\label{sec:routing_relationships}

\subsubsection{Relationship between ICR and ACR}
\label{sec:b_g_relationship}

ICR and ACR both maximize quality under resource
constraints, differing in how resources are allocated
across queries.
ICR prescribes an individual budget for each query,
whereas ACR allows resources to be shared across queries.
To characterize the benefits of resource sharing,
we compare their feasible sets and optimal values
under matched total budgets.
Let $\mathcal{F}_{\mathrm{ICR}}(\mathbf b)$ and
$\mathcal{F}_{\mathrm{ACR}}(B)$ denote the respective
feasible assignment sets:
\[
\begin{aligned}
\mathcal{F}_{\mathrm{ICR}}(\mathbf b)
&=\{\pi\in\Pi:c_{i,\pi_i}\leq b_i,\ \forall i\},\\
\mathcal{F}_{\mathrm{ACR}}(B)
&=\{\pi\in\Pi:C(\pi)\leq B\}.
\end{aligned}
\]

\paragraph{Aggregate-Budget Dominance.}

\begin{proposition}[Aggregate-Budget Dominance]
\label{prop:bg_dominance}
For any feasible individual budget vector
$\mathbf b=(b_1,\ldots,b_N)$, let
$B=\sum_{i=1}^{N}b_i$. Then
\begin{equation}
\label{eq:bg_dominance}
\mathcal{F}_{\mathrm{ICR}}(\mathbf b)
\subseteq
\mathcal{F}_{\mathrm{ACR}}(B),
\qquad
V_{\mathrm{ACR}}(B)
\geq V_{\mathrm{ICR}}(\mathbf b).
\end{equation}
Equality in optimal average quality holds if and
only if there exists an ACR oracle assignment
under budget $B$ that also satisfies all individual
budget constraints $c_{i,\pi_i}\leq b_i$.
\end{proposition}

Resource sharing expands the feasible assignment
space, allowing ACR to redistribute resources
toward queries with greater opportunities for
quality improvement.
The following example illustrates how such
redistribution can strictly improve response
quality at the same total inference cost.

\begin{examplebox}
\begin{example}[Strict Aggregate-Budget Dominance]
\label{ex:bg_dominance}
Consider two queries and two candidate models,
with quality and cost matrices
\[
\mathbf Q=
\begin{bmatrix}
0.3 & 1.0\\
0.4 & 0.6
\end{bmatrix},
\qquad
\mathbf C=
\begin{bmatrix}
2 & 3\\
1 & 2
\end{bmatrix}.
\]
Under the individual budget vector
$\mathbf b=(2,2)$, the ICR oracle selects
$\pi_{\mathrm{ICR}}^{\star}=(1,2)$, achieving
\[
Q(\pi_{\mathrm{ICR}}^{\star})=0.45,
\qquad
C(\pi_{\mathrm{ICR}}^{\star})=4.
\]
With the same aggregate budget $B=4$,
the ACR oracle instead selects
$\pi_{\mathrm{ACR}}^{\star}=(2,1)$, achieving
\[
Q(\pi_{\mathrm{ACR}}^{\star})=0.70,
\qquad
C(\pi_{\mathrm{ACR}}^{\star})=4.
\]
By reallocating one unit of resource from the
second query to the first, ACR increases average
response quality from $0.45$ to $0.70$ at the
same total inference cost.
\end{example}
\end{examplebox}

\paragraph{Optimal Budget Allocation.}

The aggregate-budget advantage arises from the
flexibility to allocate resources across queries.
When individual budgets themselves become decision
variables, optimizing their allocation recovers
the ACR oracle value.

\begin{proposition}[Optimal Budget Allocation]
\label{prop:bg_allocation}
Under the full-information oracle setting,
for any aggregate budget $B$ for which ACR
is feasible,
\begin{equation}
\label{eq:bg_allocation}
V_{\mathrm{ACR}}(B)
=
\max_{\substack{
\mathbf b\geq\mathbf 0\\
\sum_{i=1}^{N}b_i\leq B\\
\mathcal F_{\mathrm{ICR}}(\mathbf b)\neq\varnothing
}}
V_{\mathrm{ICR}}(\mathbf b).
\end{equation}
Furthermore, an optimal individual budget allocation
can be constructed from any ACR oracle assignment
$\pi_{\mathrm{ACR}}^{\star}(B)$ by setting
\begin{equation}
\label{eq:bg_optimal_budget}
b_i^\star
=
c_{i,\pi_{\mathrm{ACR},i}^{\star}(B)},
\qquad i=1,\ldots,N.
\end{equation}
\end{proposition}

ACR can thus be characterized as a two-level
optimization problem: a joint allocation of
individual budgets across queries, followed by
independent ICR decisions within the allocated
budgets. This characterization identifies the
optimization of individual resource budget
as the fundamental distinction between ICR and ACR.
\subsubsection{Relationship between MCR and ACR}
\label{sec:p_g_relationship}

We examine whether aggregate resource allocation
can be achieved through a common cost penalty.
The Lagrangian connection establishes optimality
under induced budgets, while recovery at given
budgets depends on the geometry of attainable
quality--cost outcomes and the assignment space.

\paragraph{Lagrangian Connection.}
Let
\[
V_{\mathrm{MCR}}(\lambda)
=
\max_{\pi\in\Pi}
\left[Q(\pi)-\lambda\bar C(\pi)\right]
\]
denote the optimal cost-adjusted quality of MCR.
The Lagrangian of ACR is
\begin{equation}
\label{eq:pg_lagrangian}
\mathcal L_{\mathrm{ACR}}(\pi,\mu;B)
=
Q(\pi)-\mu\big(C(\pi)-B\big),
\end{equation}
where $\mu\geq0$ is the Lagrange multiplier
associated with the aggregate budget constraint.
For fixed $\mu$, maximizing this Lagrangian over
$\pi\in\Pi$ is equivalent to solving MCR with
$\lambda=N\mu$, since
$\bar C(\pi)=C(\pi)/N$.
The corresponding Lagrangian dual value is
\begin{equation}
\label{eq:pg_dual}
D_{\mathrm{ACR}}(B)
=
\inf_{\mu\geq0}
\left\{
\mu B+V_{\mathrm{MCR}}(N\mu)
\right\}.
\end{equation}
By weak duality,
\[
V_{\mathrm{ACR}}(B)
\leq D_{\mathrm{ACR}}(B).
\]
The Lagrange multiplier acts as a common price
for resource consumption, transforming the coupled
allocation problem into independent query-level
decisions within the Lagrangian relaxation.
The discrete assignment space may give rise to
a positive duality gap.

\paragraph{Penalty-to-Budget Optimality.}

\begin{proposition}[Penalty-to-Budget Optimality]
\label{prop:pg_optimality}
For any $\lambda\geq0$, let
$\pi_{\mathrm{MCR}}^{\star}(\lambda)$ be an
oracle MCR assignment and define its induced
aggregate budget as
\[
B_\lambda
=
C(\pi_{\mathrm{MCR}}^{\star}(\lambda)).
\]
Then
\begin{equation}
\label{eq:pg_optimality}
V_{\mathrm{ACR}}(B_\lambda)
=
Q(\pi_{\mathrm{MCR}}^{\star}(\lambda)).
\end{equation}
\end{proposition}

Independent routing decisions under a common cost penalty can therefore achieve the ACR optimum when the aggregate budget equals their total inference cost.

\paragraph{Exact Recoverability.}
The converse relationship depends on the
geometry of attainable quality--cost outcomes.
We call an ACR oracle assignment
\emph{MCR-recoverable} if it is also optimal
for MCR under some non-negative penalty
coefficient.

\begin{proposition}[Exact Recoverability]
\label{prop:pg_recoverability}
Let $\pi^\star$ be an ACR oracle assignment
under aggregate budget $B$, with
$q^\star=Q(\pi^\star)$ and
$c^\star=\bar C(\pi^\star)$.
Then $\pi^\star$ is MCR-recoverable if and
only if there exists $\lambda\geq0$ such that
\begin{equation}
\label{eq:pg_support_condition}
Q(\pi)-q^\star
\leq
\lambda\big(\bar C(\pi)-c^\star\big),
\qquad \forall\pi\in\Pi.
\end{equation}
Equivalently, its quality--cost operating point
admits a supporting line with non-negative slope
over the set of attainable operating points.
\end{proposition}

Geometrically, MCR recoverability is determined
by the existence of a supporting line over
the attainable quality--cost landscape.
Unsupported ACR outcomes lying strictly below
the upper concave envelope cannot be recovered
through a common linear cost penalty.
An equivalent characterization in terms of
the admissible interval of penalty coefficients
is provided in Appendix~\ref{app:proofs_pg}.

The relationship between recoverability and
duality can be characterized through an additional
complementary slackness condition. Suppose a
feasible ACR assignment $\pi^\star$ and a
multiplier $\mu^\star\geq0$ satisfy
\begin{equation}
\label{eq:pg_saddle}
\begin{aligned}
\pi^\star
&\in\arg\max_{\pi\in\Pi}
\left[Q(\pi)-\mu^\star C(\pi)\right],\\
\mu^\star\big(B-C(\pi^\star)\big)&=0.
\end{aligned}
\end{equation}
These conditions establish simultaneous ACR
optimality under budget $B$, MCR optimality
at $\lambda=N\mu^\star$, and zero Lagrangian
duality gap.
Conversely, if strong duality holds and the
dual optimum is attained, every ACR oracle
satisfies these conditions at an optimal
multiplier.
MCR-recoverability requires only a supporting
penalty, whereas zero duality gap at a budget additionally requires complementary
slackness at an appropriate multiplier.
The two properties therefore characterize
distinct relationships between marginal cost
penalties and aggregate resource constraints.

\paragraph{Randomized Routing under Expected Budgets.}
Allowing randomized assignments under an expected
budget gives exactly the LP relaxation introduced
in Section~\ref{sec:structural_properties}.
Writing $z_{ij}$ for the probability of assigning
model $m_j$ to query $x_i$, its value is
\begin{equation}
\label{eq:pg_randomized}
V_{\mathrm{LP}}(B)
=
\max_{\substack{
\mathbf z\geq\mathbf 0,\ \sum_j z_{ij}=1\ \forall i\\
\sum_{i,j}c_{ij}z_{ij}\leq B
}}
\frac{1}{N}\sum_{i,j}q_{ij}z_{ij}.
\end{equation}
Whenever feasible, this LP satisfies strong
duality, giving
\[
V_{\mathrm{LP}}(B)
=
D_{\mathrm{ACR}}(B)
\geq V_{\mathrm{ACR}}(B).
\]
Consequently, there exists an optimal penalty
coefficient $\lambda^\star\geq0$ and an
optimal randomized assignment $\mathbf z^\star$
such that
\begin{equation}
\label{eq:pg_randomized_support}
z_{ij}^\star>0
\ \Longrightarrow\
j\in\arg\max_{k\in\{1,\ldots,K\}}
(q_{ik}-\lambda^\star c_{ik}).
\end{equation}
The corresponding complementary slackness
condition is
\[
\lambda^\star
\left(
B-\sum_{i=1}^{N}\sum_{j=1}^{K}
c_{ij}z_{ij}^\star
\right)
=0.
\]

When $\lambda^\star>0$, the expected budget is
exhausted, and a suitable mixture of the minimum-
and maximum-cost MCR-optimal assignments at
$\lambda^\star$ attains the expected-budget
optimum, consistent with \citet{dekoninck2025unified}.
When $\lambda^\star=0$, a minimum-cost
quality-maximizing assignment attains the
optimum. Randomization thus enables optimal
aggregate resource allocation through a common
cost penalty under a budget constraint imposed
in expectation.

\begin{examplebox}
\begin{example}[Deterministic Non-Recoverability]
\label{ex:pg_nonrecoverability}

Consider two queries and two candidate models,
with quality and cost matrices
\[
\mathbf Q=
\begin{bmatrix}
0 & 0.4\\
0 & 1
\end{bmatrix},
\qquad
\mathbf C=
\begin{bmatrix}
1 & 2\\
1 & 3
\end{bmatrix}.
\]
Under the aggregate budget $B=3$, the
deterministic ACR oracle selects
$\pi_{\mathrm{ACR}}^{\star}=(2,1)$,
achieving
\[
C(\pi_{\mathrm{ACR}}^{\star})=3,
\qquad
Q(\pi_{\mathrm{ACR}}^{\star})=0.2.
\]
For MCR to recover this assignment, the
first query requires $\lambda\leq0.4$,
whereas the second query requires
$\lambda\geq0.5$.
These incompatible requirements make the
deterministic ACR oracle assignment
unrecoverable through a common cost penalty.

Under an expected-cost constraint, a randomized
assignment can select $(1,1)$ and $(1,2)$
with equal probability, achieving
\[
\mathbb E[C]=3,
\qquad
\mathbb E[Q]=0.25.
\]
This assignment attains the expected-budget
optimum through the common penalty
$\lambda^\star=0.5$, with randomization
between the tied MCR-optimal models for the
second query.
The resulting Lagrangian duality gap for
deterministic ACR is
\[
D_{\mathrm{ACR}}(3)
-
V_{\mathrm{ACR}}(3)
=
0.25-0.20
=
0.05.
\]
The randomized assignment achieves higher
expected quality by allowing individual
realizations to exceed the aggregate budget:
the assignment $(1,2)$ incurs a total cost
of $4$, while the expected total cost remains
equal to $3$.
\end{example}
\end{examplebox}

A common cost penalty recovers supported
deterministic ACR outcomes, while randomization
convexifies the attainable quality--cost landscape,
enabling exact penalty-based optimization under
expected aggregate budget constraints.
\subsubsection{Relationship between ICR and MCR}
\label{sec:b_p_relationship}

ICR and MCR both make independent per-query decisions.
Their relationship depends on whether model choices
induced by individual budgets can be supported by
a common valuation of resource consumption across
queries.

\paragraph{Lagrangian Connection.}
ICR imposes $N$ individual budget constraints,
each associated with a non-negative Lagrange
multiplier $\nu_i$.
Its Lagrangian is
\begin{equation}
\label{eq:b_lagrangian}
\mathcal L_{\mathrm{ICR}}
(\pi,\boldsymbol{\nu};\mathbf b)
=
Q(\pi)
-\sum_{i=1}^{N}
\nu_i(c_{i,\pi_i}-b_i).
\end{equation}
Using the definition of average response quality,
maximizing the Lagrangian over $\pi\in\Pi$ is
equivalent to solving independent per-query
optimization problems of the form
\[
    \max_{j\in\{1,\ldots,K\}}
    \left(q_{ij}-N\nu_i c_{ij}\right).
\]
When all multipliers are set to
$\nu_i=\lambda/N$, maximizing the Lagrangian
is equivalent to solving MCR with penalty
coefficient $\lambda$, up to an additive constant.
The Lagrangian connection thus reveals two
different mechanisms of resource valuation:
the ICR relaxation permits query-specific cost
penalties, while MCR applies a common cost
penalty across all queries.

\paragraph{Penalty-to-Budget Optimality.}

\begin{proposition}[Penalty-to-Individual-Budget Optimality]
\label{prop:pb_optimality}
For any $\lambda\geq0$, let
$\pi_{\mathrm{MCR}}^{\star}(\lambda)$
be an oracle MCR assignment.
Define the individual budget vector
$\mathbf b^\lambda$ by
\[
b_i^\lambda
=
c_{i,\pi_{\mathrm{MCR},i}^{\star}(\lambda)},
\qquad i=1,\ldots,N.
\]
Then
\begin{equation}
\label{eq:pb_optimality}
V_{\mathrm{ICR}}(\mathbf b^\lambda)
=
Q(\pi_{\mathrm{MCR}}^{\star}(\lambda)).
\end{equation}
\end{proposition}

An MCR-optimal model cannot be strictly improved
in quality by an alternative of equal or lower
cost. Each MCR decision is therefore individually
quality-optimal within the resource budget induced
by its selected model.

\paragraph{Exact Recoverability under Fixed Budgets.}
For a given budget vector, recovering an ICR
oracle assignment through MCR requires a common
penalty that supports all selected models
simultaneously.

\begin{proposition}[Common-Penalty Recoverability]
\label{prop:bp_recoverability}
Let $\pi_{\mathrm{ICR}}^{\star}$ be an
ICR oracle assignment under a feasible
individual budget vector $\mathbf b$.

Then $\pi_{\mathrm{ICR}}^{\star}$ is
MCR-recoverable if and only if there exists
a common $\lambda\geq0$ satisfying
\begin{equation}
\label{eq:bp_recoverability}
q_{i,\pi_{\mathrm{ICR},i}^{\star}}-q_{ij}
\geq
\lambda\left(c_{i,\pi_{\mathrm{ICR},i}^{\star}}-c_{ij}\right),
\qquad \forall i,j.
\end{equation}
Equivalently, let $\Lambda_i$ denote the set
of non-negative penalty coefficients under
which the selected model
$m_{\pi_{\mathrm{ICR},i}^{\star}}$
is MCR-optimal for query $x_i$.
The assignment is MCR-recoverable if and only if
\[
    \bigcap_{i=1}^{N}\Lambda_i
    \neq\varnothing.
\]
\end{proposition}

More expensive alternatives impose lower bounds
on $\lambda$, whereas cheaper alternatives impose
upper bounds, defining an admissible penalty
interval for each query.
Common-penalty recovery requires these intervals
to share at least one penalty coefficient.
The explicit interval characterization is provided
in Appendix~\ref{app:proofs_bp}.

\begin{examplebox}
\begin{example}[Failure of Common-Penalty Recovery]
\label{ex:bp_nonrecoverability}

In the instance of Example~\ref{ex:bg_dominance},
the individual budgets $\mathbf b=(2,2)$ give
the ICR oracle assignment
$\pi_{\mathrm{ICR}}^\star=(1,2)$.
For model $m_1$ to be MCR-optimal for the
first query, the penalty coefficient must
satisfy
\[
0.3-2\lambda\geq1.0-3\lambda
\quad\Longrightarrow\quad
\lambda\geq0.7.
\]
For model $m_2$ to be MCR-optimal for the
second query, the penalty coefficient must satisfy
\[
0.6-2\lambda\geq0.4-\lambda
\quad\Longrightarrow\quad
\lambda\leq0.2.
\]
The corresponding admissible penalty intervals
are therefore
\[
\Lambda_1=[0.7,\infty),
\qquad
\Lambda_2=[0,0.2].
\]
Both individual decisions admit supporting
penalties, but their admissible intervals are
disjoint. Consequently, the ICR oracle assignment
cannot be recovered through a common cost penalty.
\end{example}
\end{examplebox}

These results identify two sources of
non-recoverability: unsupported model choices
within individual queries and incompatible
penalty intervals across queries.
Example~\ref{ex:bp_nonrecoverability} illustrates
the latter, where individually recoverable
decisions require different valuations of
resource consumption.
The former arises when an ICR-optimal model is
unsupported by any linear scalarization.
For instance, consider one query with three models
whose $(\text{cost},\text{quality})$ pairs are
$(1,0)$, $(2,0.4)$, and $(3,1)$.
At budget $2$, ICR selects the second model,
whose supporting penalty would have to satisfy
both $\lambda\leq0.4$ and $\lambda\geq0.6$,
yielding an empty admissible interval.

MCR thus recovers ICR optimality under its
induced individual budgets, while recovering
decisions under given budgets requires
both individual geometric support and
cross-query compatibility of cost penalties.
\subsection{Special Case: Binary Response Quality}
\label{sec:binary_quality}

When $q_{ij}\in\{0,1\}$, routing reduces to choosing
which queries receive correct responses. This structure
makes exact ACR tractable and, under additional
cost-structure conditions, gives rise to identical
oracle frontiers across the three formulations.

\paragraph{Reduction to Binary Choices.}
Suppose each query has at least one correct and
one incorrect candidate model.
Define the minimum costs of obtaining a correct
and an incorrect response as
\begin{equation}
\label{eq:binary_costs}
c_i^{+}=\min_{j:q_{ij}=1}c_{ij},
\qquad
c_i^{-}=\min_{j:q_{ij}=0}c_{ij}.
\end{equation}
We focus on the non-trivial case in which
$c_i^{+}>c_i^{-}$ for every query, so that
obtaining a correct response requires a positive
incremental cost
\begin{equation}
\label{eq:binary_incremental_cost}
\Delta_i=c_i^{+}-c_i^{-}>0.
\end{equation}
Under cost-minimal tie-breaking, each query has
two relevant choices: an incorrect response at
cost $c_i^{-}$ or a correct response at cost
$c_i^{+}$. The latter provides one unit of quality
gain at incremental cost $\Delta_i$.

MCR selects a correct model if and only if
\begin{equation}
\label{eq:binary_p_threshold}
\lambda\Delta_i<1.
\end{equation}
At $\lambda\Delta_i=1$, both choices are
penalty-optimal, and cost-minimal tie-breaking
selects the incorrect response.
For ICR, assuming $b_i\geq c_i^{-}$,
a correct model is selected if and only if
\[
c_i^{+}\leq b_i.
\]
Thus, MCR determines model selection through
incremental costs, while ICR determines model
eligibility through absolute correct-response costs.

For ACR, let $z_i\in\{0,1\}$ indicate whether
query $x_i$ receives a correct response.
Its oracle problem reduces to
\begin{equation}
\label{eq:binary_g_knapsack}
\begin{aligned}
\max_{\mathbf z}\quad&
\sum_{i=1}^{N}z_i\\
\mathrm{s.t.}\quad&
\sum_{i=1}^{N}\Delta_i z_i
\leq B-\sum_{i=1}^{N}c_i^{-},\\
&z_i\in\{0,1\},\quad\forall i.
\end{aligned}
\end{equation}
Since every upgrade provides the same unit quality
gain, optimal aggregate resource allocation reduces
to selecting upgrades in increasing order of
incremental cost.

\paragraph{Tractability of Binary ACR.}

\begin{proposition}[Tractability of Binary ACR]
\label{prop:binary_g_greedy}
Suppose $q_{ij}\in\{0,1\}$ and
$\Delta_i>0$ for all queries.
Let
$\Delta_{(1)}\leq\cdots\leq\Delta_{(N)}$
denote the sorted incremental costs, and
define the total baseline cost as
$C_0=\sum_{i=1}^{N}c_i^{-}$.
For any feasible aggregate budget $B\geq C_0$,
define
\begin{equation}
\label{eq:binary_g_optimal_k}
k^\star(B)
=
\max\left\{
k\in\{0,\ldots,N\}:
\sum_{r=1}^{k}\Delta_{(r)}
\leq B-C_0
\right\},
\end{equation}
where the empty sum is zero.
A cost-minimal ACR oracle assigns correct
models to the $k^\star(B)$ queries with
the smallest incremental costs and incorrect
models to the remaining queries.
Consequently,
\[
V_{\mathrm{ACR}}(B)
=
\frac{k^\star(B)}{N}.
\]
The oracle can be computed in
$O(NK+N\log N)$ time.
\end{proposition}

Binary response quality thus transforms the
general NP-hard ACR problem into a tractable
greedy allocation problem.
Queries without a correct candidate are assigned
their cheapest model, while queries with a correct
model among their cheapest candidates are assigned
that correct model.
The remaining queries require positive-cost
upgrades and follow the same greedy allocation rule.

\paragraph{Equivalence under a Common Baseline.}
MCR and ACR both prioritize upgrades according
to their incremental costs $\Delta_i$.
With positive, pairwise distinct increments,
varying $\lambda$ or $B$ traverses the same
prefixes of this ordering.
ICR with a uniform individual budget instead
orders upgrades by their absolute correct-response
costs $c_i^{+}$.
A common baseline cost aligns these orderings,
leading to frontier equivalence across the
three formulations.

\begin{proposition}[Binary-Quality Frontier Equivalence]
\label{prop:binary_equivalence}
Suppose that:
\begin{enumerate}
    \item Response quality is binary, and every
    query has at least one correct and one
    incorrect candidate model.

    \item The minimum incorrect-response cost
    is identical across queries:
    $c_i^{-}=c_0\geq0$.

    \item The incremental costs
    $\Delta_i=c_i^{+}-c_0$ are strictly
    positive and pairwise distinct.

    \item ICR uses a uniform individual
    budget $b_i=b$, and the control parameters
    of all three formulations vary over their
    feasible ranges.
\end{enumerate}

Under cost-minimal tie-breaking, MCR, ICR,
and ACR generate the same set of oracle
quality--cost operating points:
\begin{equation}
\label{eq:binary_frontier}
\left\{
\left(
c_0+\frac{1}{N}\sum_{r=1}^{k}
\Delta_{(r)},
\frac{k}{N}
\right)
:k=0,\ldots,N
\right\},
\end{equation}
where the first coordinate denotes average
inference cost and the empty sum is zero.
Consequently, their induced oracle
quality--cost frontiers coincide.
\end{proposition}

Since $c_i^{+}=c_0+\Delta_i$, all three formulations
generate the same sequence of upgrades as their
respective control parameters vary over the full
feasible ranges.
Pairwise distinctness ensures that each intermediate
operating point is attainable.
When incremental costs are tied, MCR with cost-minimal
tie-breaking switches the corresponding queries
simultaneously, whereas ACR can select a subset
of these upgrades.

\paragraph{Failure of Equivalence.}
Frontier equivalence depends on the alignment
between absolute and incremental cost rankings.
A common baseline provides a sufficient condition
for this alignment, while heterogeneous baselines
can induce different upgrade orderings and,
consequently, distinct oracle frontiers.

\begin{examplebox}
\begin{example}[Non-Equivalence under Heterogeneous Baselines]
\label{ex:binary_non_equivalence}

Consider two queries and two candidate models,
with quality and cost matrices
\[
\mathbf Q=
\begin{bmatrix}
0&1\\
0&1
\end{bmatrix},
\qquad
\mathbf C=
\begin{bmatrix}
0&2\\
1&2.5
\end{bmatrix}.
\]
With a uniform individual budget $b=2.1$,
the ICR oracle selects
$\pi_{\mathrm{ICR}}^{\star}=(2,1)$,
achieving
\[
Q(\pi_{\mathrm{ICR}}^{\star})=0.5,
\qquad
C(\pi_{\mathrm{ICR}}^{\star})=3.
\]
The incremental costs are $\Delta_1=2$
and $\Delta_2=1.5$.
For the ICR assignment to be MCR-optimal,
the first query requires
\[
1-2\lambda\geq0
\quad\Longrightarrow\quad
\lambda\leq\frac{1}{2},
\]
whereas the second query requires
\[
-\lambda\geq1-2.5\lambda
\quad\Longrightarrow\quad
\lambda\geq\frac{2}{3}.
\]
The incompatible penalty intervals make the
ICR oracle assignment unrecoverable through
a common cost penalty.

Under the aggregate budget $B=3$,
the cost-minimal ACR oracle instead selects
$\pi_{\mathrm{ACR}}^{\star}=(1,2)$,
achieving
\[
Q(\pi_{\mathrm{ACR}}^{\star})=0.5,
\qquad
C(\pi_{\mathrm{ACR}}^{\star})=2.5.
\]
MCR also selects $(1,2)$ at $\lambda=0.6$.
Both MCR and ACR prioritize the second query
because of its lower incremental cost, whereas
ICR prioritizes the first because of its lower
absolute correct-response cost.
The resulting oracle frontiers differ at
quality $0.5$, where MCR and ACR achieve a
lower average inference cost than ICR.
\end{example}
\end{examplebox}
\subsection{Sensitivity to Prediction Errors}
\label{sec:prediction_errors}

\begin{figure}[htbp]
    \centering
    \includegraphics[width=\linewidth]
    {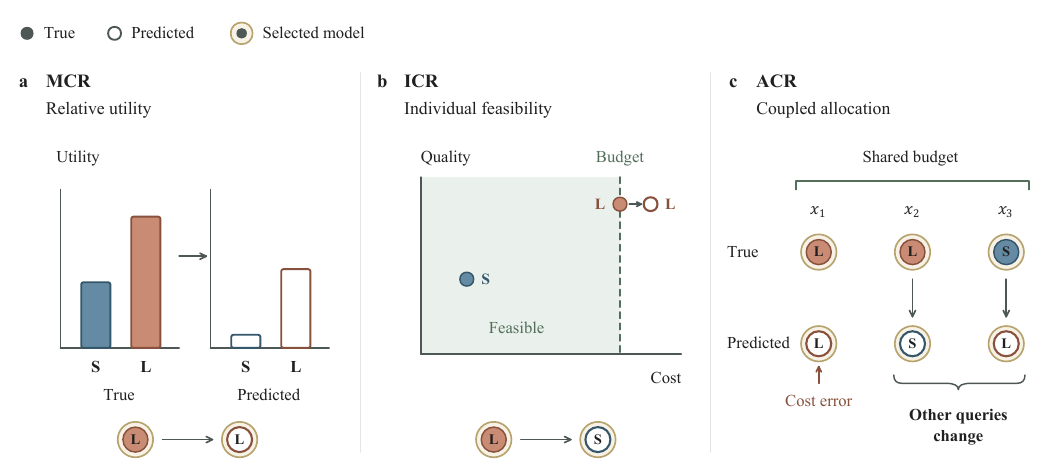}
    \caption{
    Distinct mechanisms of prediction error propagation
    across the three routing formulations.
    \textbf{(a)} In MCR, prediction errors perturb
    cost-adjusted quality but preserve model selection
    if the relative utility ordering is unchanged.
    \textbf{(b)} In ICR, cost prediction errors can move
    a candidate model across the individual budget
    boundary, altering its feasibility and the resulting
    model selection.
    \textbf{(c)} In ACR, a prediction error for one query
    can change model assignments for other queries
    through the shared budget constraint.
    S and L denote small and large models, respectively.
    }
    \label{fig:prediction_error_mechanisms}
\end{figure}

Practical routers rely on estimates of response quality
and inference cost.
As illustrated in Fig.~\ref{fig:prediction_error_mechanisms},
the three routing formulations exhibit distinct mechanisms
of prediction error propagation: perturbation of cost-adjusted
quality in MCR, changes in individual budget feasibility in
ICR, and changes in aggregate feasibility and cross-query
resource allocation in ACR.

\paragraph{Prediction Error Model.}
Let $\hat q_{ij}$ and $\hat c_{ij}$ denote the
predicted quality and cost of model $m_j$ for
query $x_i$, respectively.
We assume uniformly bounded prediction errors:
\begin{equation}
\label{eq:prediction_error}
|\hat q_{ij}-q_{ij}|\leq\epsilon_q,
\qquad
|\hat c_{ij}-c_{ij}|\leq\epsilon_c,
\end{equation}
for all query--model pairs, where
$\epsilon_q,\epsilon_c\geq0$.
For any assignment $\pi$, its predicted average
quality and total inference cost are defined as
\[
\hat Q(\pi)
=
\frac{1}{N}\sum_{i=1}^{N}\hat q_{i,\pi_i},
\qquad
\hat C(\pi)
=
\sum_{i=1}^{N}\hat c_{i,\pi_i}.
\]
The predicted average inference cost is
$\hat{\bar C}(\pi)=\hat C(\pi)/N$.

Let $\hat\pi_{\mathrm{MCR}}$,
$\hat\pi_{\mathrm{ICR}}$, and
$\hat\pi_{\mathrm{ACR}}$ denote the assignments
obtained by optimizing the respective formulations
using predicted quantities under their
control parameters.
To isolate the effects of prediction errors, we
assume feasibility of the predicted budget-constrained
problems and exact optimization of all three
formulations.
All resulting assignments are evaluated using
ground-truth quality and cost.

\paragraph{Error Propagation Across Formulations.}
Prediction errors perturb the optimization objective
in MCR, while cost prediction errors in ICR and ACR
additionally affect the feasible assignment space.

\begin{proposition}[Prediction Error Propagation]
\label{prop:error_propagation}
Under the uniform prediction error bounds in
Eq.~\eqref{eq:prediction_error}, the following
properties hold:

\begin{enumerate}
    \item \textbf{MCR.}
    Let
    $U_\lambda(\pi)=Q(\pi)-\lambda\bar C(\pi)$
    denote the true cost-adjusted quality.
    For any $\lambda\geq0$,
    \begin{equation}
    \label{eq:p_error_bound}
    0\leq
    V_{\mathrm{MCR}}(\lambda)
    -U_\lambda(\hat\pi_{\mathrm{MCR}})
    \leq
    2(\epsilon_q+\lambda\epsilon_c).
    \end{equation}

    \item \textbf{ICR.}
    Any assignment that is feasible under the
    predicted individual costs satisfies
    \begin{equation}
    \label{eq:b_error_bound}
    c_{i,\hat\pi_{\mathrm{ICR},i}}
    \leq b_i+\epsilon_c,
    \qquad\forall i.
    \end{equation}

    \item \textbf{ACR.}
    Any assignment that is feasible under the
    predicted aggregate cost satisfies
    \begin{equation}
    \label{eq:g_error_bound}
    C(\hat\pi_{\mathrm{ACR}})
    \leq B+N\epsilon_c.
    \end{equation}
\end{enumerate}
\end{proposition}

The MCR bound characterizes regret in cost-adjusted
quality, with the contribution of cost prediction
errors governed by $\lambda$.
The ICR and ACR bounds instead characterize potential
budget violations, with quality regret depending on
changes in the feasible assignment space.
The factor $N$ in the ACR bound reflects the
accumulation of cost errors across queries.
Expressed in average-cost units, the ACR bound becomes
\[
\bar C(\hat\pi_{\mathrm{ACR}})
\leq
\frac{B}{N}+\epsilon_c.
\]
Both formulations therefore have a cost-violation bound of $\epsilon_c$ at the individual-query level for ICR and at the average-cost level for ACR.

\paragraph{Instability at Budget Boundaries.}
As illustrated in Fig.~\ref{fig:prediction_error_mechanisms}(b),
arbitrarily small cost prediction errors near budget
boundaries can change feasibility and induce
non-vanishing quality regret.

\begin{examplebox}
\begin{example}[Instability at a Budget Boundary]
\label{ex:budget_boundary}

Consider a single query with two candidate
models having quality--cost pairs
\[
(q_{11},c_{11})=(0,0),
\qquad
(q_{12},c_{12})=(1,b),
\]
where $b>0$ is the given individual budget.
The true ICR oracle selects the second model,
which exactly satisfies the budget and achieves
response quality $1$.
Suppose its inference cost is slightly overestimated as
\[
\hat c_{12}=b+\delta,
\qquad \delta>0,
\]
while all other predictions are exact.
The predicted feasible set excludes the second model,
so the predicted ICR assignment selects the first
model, achieving true response quality $0$.
An arbitrarily small cost estimation error therefore
induces a quality loss of $1$ while preserving
realized budget feasibility.
The same construction applies to ACR with
a single query and aggregate budget $B=b$.

\end{example}
\end{examplebox}

Hard budget constraints introduce discontinuities
in the feasible assignment space.
Cost overestimation can exclude truly feasible
models, while underestimation can admit infeasible
ones. Consequently, even vanishing cost prediction
errors can induce substantial quality losses at
budget boundaries.

\paragraph{Stability under Budget Margins.}
When the distance to the budget boundary exceeds
the maximum cost perturbation, the feasible assignment
space remains unchanged, and quality regret is governed
solely by quality prediction errors.

\begin{proposition}[Budget-Margin Stability]
\label{prop:budget_margin}

Suppose the prediction errors satisfy
Eq.~\eqref{eq:prediction_error}.
For ICR, if
\begin{equation}
\label{eq:b_margin}
\min_{i,j}|c_{ij}-b_i|>\epsilon_c,
\end{equation}
then the true and predicted feasible assignment
sets coincide.
For ACR, if
\begin{equation}
\label{eq:g_margin}
\min_{\pi\in\Pi}|C(\pi)-B|>N\epsilon_c,
\end{equation}
then the true and predicted feasible assignment
sets also coincide.
Under the corresponding margin condition,
assuming that the problem is feasible,
\begin{equation}
\label{eq:budget_quality_regret}
0\leq
V_{\mathrm R}-Q(\hat\pi_{\mathrm R})
\leq2\epsilon_q,
\qquad
\mathrm R\in\{\mathrm{ICR},\mathrm{ACR}\},
\end{equation}
where
$V_{\mathrm{ICR}}=V_{\mathrm{ICR}}(\mathbf b)$
and
$V_{\mathrm{ACR}}=V_{\mathrm{ACR}}(B)$
denote the corresponding oracle values at the
given budgets.

\end{proposition}

These margin conditions establish sufficient
conditions for routing stability.
The relevant margin is determined by the distance
between individual model costs and query budgets
in ICR, and between total assignment costs and
the aggregate budget in ACR.
Routing stability therefore depends jointly on
prediction accuracy and the proximity of candidate
decisions to the feasibility boundary.

\paragraph{Cross-Query Error Propagation.}
Under fixed control parameters, the separability
of MCR and ICR confines prediction errors to the
affected queries: the sets of optimal choices for
other queries remain unchanged, as do their selected
models under independent tie-breaking.
In contrast, the shared resource constraint in ACR
allows prediction errors to propagate across queries
through changes in resource allocation, as illustrated
in Fig.~\ref{fig:prediction_error_mechanisms}(c).

\begin{examplebox}
\begin{example}[Cross-Query Error Propagation]
\label{ex:g_cross_query}

Consider two queries and two candidate models,
with quality and cost matrices
\[
\mathbf Q=
\begin{bmatrix}
0&1\\
0&0.5
\end{bmatrix},
\qquad
\mathbf C=
\begin{bmatrix}
0&1\\
0&1
\end{bmatrix},
\]
and aggregate budget $B=1$.
The true ACR oracle selects
$\pi_{\mathrm{ACR}}^{\star}=(2,1)$,
achieving
\[
Q(\pi_{\mathrm{ACR}}^{\star})=0.5,
\qquad
C(\pi_{\mathrm{ACR}}^{\star})=1.
\]
Suppose all predictions are exact except
that the cost of model $m_2$ for the first
query is overestimated:
\[
\hat c_{1,2}=1+\delta,
\qquad\delta>0.
\]
Under the same aggregate budget, the predicted
optimizer selects
$\hat\pi_{\mathrm{ACR}}=(1,2)$,
achieving
\[
Q(\hat\pi_{\mathrm{ACR}})=0.25,
\qquad
C(\hat\pi_{\mathrm{ACR}})=1.
\]
An arbitrarily small cost estimation error for
the first query thus redirects resources toward
the second query, changing both model assignments
and reducing average response quality by $0.25$
at the same total inference cost.

\end{example}
\end{examplebox}

These results establish distinct mechanisms through
which prediction errors affect routing decisions:
utility perturbation in MCR, individual feasibility
changes in ICR, and coupled resource allocation in
ACR.
They provide a theoretical basis for complementing
prediction accuracy with formulation-specific measures
of utility regret, budget violations, and allocation
quality.

\section{Discussion}
\label{sec:discussion}

\subsection{Rethinking Cost-Aware LLM Routing}
\label{sec:discussion_rethinking}
\label{sec:discussion_formulation_selection}

Cost-aware LLM routing is commonly viewed as a way to improve the trade-off between response quality and inference cost. Our study shows that this general goal involves different decision problems. The choice of a model depends not only on its quality and cost, but also on how cost is considered in routing decisions. Even when the true quality and cost are known, different routing objectives can lead to different optimal model choices.

The choice among MCR, ICR, and ACR depends on the economic needs of the application. MCR is suitable when spending is flexible, ICR when each query has its own cost limit, and ACR when a shared budget needs to be allocated across queries. For example, choosing between ICR and ACR depends on whether the application places greater importance on cost control for each request or overall efficiency. The choice of routing formulation should therefore precede the choice of routing algorithm.

\subsection{Implications for Routing Evaluation and Learning}
\label{sec:discussion_evaluation_learning}

Our results show that routing methods with the highest nAUC may perform worse under specific cost objectives. Routing evaluation should therefore consider both the quality--cost trade-offs that a method can achieve and how well its decisions meet the given cost preferences or budgets.

Different routing objectives also suggest different directions for learning. For MCR, learning could focus on quality and cost differences between candidate models. For ICR, accurate cost predictions are particularly important near individual budget limits. For ACR, learning could account for how prediction errors affect budget allocation across queries. An important direction for future research is to design learning objectives that directly reflect the needs of each routing type.

\subsection{Limitations and Future Directions}
\label{sec:discussion_limitations}
\label{sec:discussion_generalisation}

Our framework applies to different cost measures, as illustrated by our experiments with financial costs and estimated energy consumption. Similar decision problems may arise in multimodal model selection and model selection across edge and cloud systems. Our current analysis assumes single-stage routing, additive quality and cost, and a single cost measure. Future work could extend this framework to model cascading, sequential reasoning, multiple cost constraints, and online routing, where future queries are unknown.

Another direction is to improve the estimation and control of inference costs. Our energy experiments use estimates based on measurement coefficients. Direct measurements under different hardware and serving conditions would allow a more complete evaluation. Routing costs should also include data collection, router training, prediction, and system maintenance~\citep{arxiv_2609_37402}. Accounting for prediction uncertainty could further improve routing decisions under budget constraints.

Practical applications may also combine the three ways of considering cost. For example, a router may weigh quality gains against additional costs while satisfying both individual and aggregate budgets:
\[
\begin{aligned}
\max_{\pi\in\Pi}\quad
& Q(\pi)-\lambda\bar C(\pi)\\
\mathrm{s.t.}\quad
& c_{i,\pi_i}\leq b_i,
\qquad \forall i,\\
& C(\pi)\leq B.
\end{aligned}
\]
Studying how these cost preferences and constraints interact, particularly under uncertain predictions and changing budgets, is another direction for future research.

\section{Conclusion}
\label{sec:conclusion}

We rethink cost-aware LLM routing from an economic perspective and identify three fundamental types: marginal-cost routing (MCR), individual-cost routing (ICR), and aggregate-cost routing (ACR). We establish a unified evaluation framework and study their mathematical properties and relationships. Our experiments using financial costs and estimated energy consumption show that different routing scenarios favor different algorithms, even when their quality--cost frontiers are similar. These findings highlight the importance of defining routing problems and designing and evaluating routing methods according to practical cost objectives, toward achieving comparable or better AI performance with fewer resources.

\bibliography{main}
\bibliographystyle{tmlr}

\clearpage
\appendix
\section*{Appendix}

\setcounter{section}{0}
\renewcommand{\thesection}{\Alph{section}}
\renewcommand{\theHsection}{chapterx.\Alph{section}}

\setcounter{figure}{0}
\renewcommand{\thefigure}{A.\arabic{figure}}

\setcounter{table}{0}
\renewcommand{\thetable}{A.\arabic{table}}
\startcontents[appendices]

\section*{Contents of the Appendices}
\printcontents[appendices]{}{1}{%
  \setcounter{tocdepth}{2}%
}

\clearpage
\section{Detailed Proofs}
\label{app:proofs}

\subsection{Structural Properties and Decomposability}
\label{app:proofs_structural}

\subsubsection{Proof of Proposition~\ref{prop:decomposability}}

\begin{proof}
The model assignment space is $\Pi=\{1,\ldots,K\}^N$. For MCR,
additivity and the absence of cross-query constraints give
\[
\max_{\pi\in\Pi}\bigl[Q(\pi)-\lambda\bar C(\pi)\bigr]
=\frac{1}{N}\sum_{i=1}^N\max_j(q_{ij}-\lambda c_{ij}).
\]
A model assignment attains this value if and only if each selected model
maximizes its query's penalized utility. For ICR, let
$\mathcal J_i(\mathbf b)=\{j:c_{ij}\leq b_i\}$.
Its feasible set is $\prod_i\mathcal J_i(\mathbf b)$, so, provided every
$\mathcal J_i(\mathbf b)$ is nonempty,
\[
V_{\mathrm{ICR}}(\mathbf b)
=\frac{1}{N}\sum_{i=1}^N\max_{j\in\mathcal J_i(\mathbf b)}q_{ij}.
\]
If some $\mathcal J_i(\mathbf b)$ is empty, ICR is infeasible.
Both formulations require a scan of at most $K$ models per query,
hence $O(NK)$ time.

For ACR, introduce $z_{ij}\in\{0,1\}$ to indicate the selected model.
Its formulation is
\[
\begin{aligned}
\max_{\mathbf z}\quad&\frac{1}{N}\sum_{i,j}q_{ij}z_{ij}\\
\mathrm{s.t.}\quad&\sum_{i,j}c_{ij}z_{ij}\leq B,\\
&\sum_j z_{ij}=1\quad(1\leq i\leq N),\qquad z_{ij}\in\{0,1\}.
\end{aligned}
\]
This is a multiple-choice knapsack problem. To prove NP-hardness even
for $K=2$, take a 0--1 knapsack instance with positive integer values
$v_i$, weights $w_i$, and capacity $W$. Set $v_{\max}=\max_i v_i$ and
construct one query per item with
\[
(q_{i1},c_{i1})=(0,0),\qquad
(q_{i2},c_{i2})=(v_i/v_{\max},w_i),\qquad B=W.
\]
Selecting model $2$ corresponds to including item $i$. The feasible
model assignments are exactly the feasible knapsack selections, and their
average response quality is the knapsack value divided by $Nv_{\max}$.
The construction has polynomial encoding length and satisfies
$q_{ij}\in[0,1]$ and $c_{ij}\geq0$. Thus an exact ACR optimizer would
solve 0--1 knapsack.
\end{proof}

\subsubsection{Proof of Corollary~\ref{cor:lp_rounding}}

\begin{proof}
The LP relaxation replaces $z_{ij}\in\{0,1\}$ by $z_{ij}\geq0$.
Since the instance is feasible and the feasible polytope is bounded,
an optimal extreme point $\mathbf z^{\mathrm{LP}}$ exists. Let
$S=\{(i,j):z_{ij}^{\mathrm{LP}}>0\}$. If $|S|>N+1$, there is a
nonzero vector $\mathbf d$ supported on $S$ satisfying
\[
\sum_j d_{ij}=0\quad(1\leq i\leq N),\qquad
\sum_{i,j}c_{ij}d_{ij}=0.
\]
Indeed, these are at most $N+1$ homogeneous equations in $|S|$ unknowns.
For sufficiently small $\delta>0$, both
$\mathbf z^{\mathrm{LP}}\pm\delta\mathbf d$ remain nonnegative and
preserve all model assignment constraints and the total cost. They are distinct
feasible points with midpoint $\mathbf z^{\mathrm{LP}}$, contradicting
extremality. Hence $|S|\leq N+1$.

Each of the $N$ queries needs at least one positive variable. Therefore,
all queries are integral except possibly one, and that query has exactly
two positive variables. If there is no fractional query, no rounding is
needed. Otherwise, write its weights as $\alpha$ and $1-\alpha$, where
$0<\alpha<1$, on models $j_1,j_2$, ordered so that
$c_{i^\star j_1}\leq c_{i^\star j_2}$.
Assigning $j_1$ to this query and keeping the other choices unchanged gives
\[
C(\pi_{\mathrm{round}})
\leq\sum_{i,j}c_{ij}z_{ij}^{\mathrm{LP}}\leq B.
\]
Only one query's response quality changes. Since $q_{ij}\in[0,1]$,
\[
\begin{aligned}
0&\leq V_{\mathrm{ACR}}(B)-Q(\pi_{\mathrm{round}})\\
 &\leq V_{\mathrm{LP}}(B)-Q(\pi_{\mathrm{round}})\\
 &=\frac{1-\alpha}{N}(q_{i^\star j_2}-q_{i^\star j_1})
 \leq\frac{1}{N}.
\end{aligned}
\]
The first two inequalities use feasibility of the rounded model assignment
and the LP upper bound, respectively.
\end{proof}

\subsubsection{Proof of Proposition~\ref{prop:monotonicity}}

\begin{proof}
For MCR, let $0\leq\lambda_1<\lambda_2$ and let $\pi_1,\pi_2$ be any
corresponding oracle model assignments. Write $Q_r=Q(\pi_r)$ and
$\bar C_r=\bar C(\pi_r)$. Their optimality gives
\begin{equation}
Q_1-\lambda_1\bar C_1\geq Q_2-\lambda_1\bar C_2,
\label{eq:app_p_opt_1}
\end{equation}
\begin{equation}
Q_2-\lambda_2\bar C_2\geq Q_1-\lambda_2\bar C_1.
\label{eq:app_p_opt_2}
\end{equation}
Equivalently,
\begin{align}
Q_1-Q_2&\geq\lambda_1(\bar C_1-\bar C_2),
\label{eq:app_p_ineq_1}\\
Q_1-Q_2&\leq\lambda_2(\bar C_1-\bar C_2).
\label{eq:app_p_ineq_2}
\end{align}
Thus $(\lambda_2-\lambda_1)(\bar C_1-\bar C_2)\geq0$, so
$C(\pi_1)\geq C(\pi_2)$. Since $\lambda_1\geq0$,
Eq.~\eqref{eq:app_p_ineq_1} also gives $Q_1\geq Q_2$.
This argument does not require unique optimizers.

For ICR and ACR, increasing a budget preserves feasibility of every
previously feasible model assignment:
\[
\mathbf b'\succeq\mathbf b
\ \Longrightarrow\
\mathcal F_{\mathrm{ICR}}(\mathbf b)
\subseteq\mathcal F_{\mathrm{ICR}}(\mathbf b'),\qquad
B'\geq B
\ \Longrightarrow\
\mathcal F_{\mathrm{ACR}}(B)\subseteq\mathcal F_{\mathrm{ACR}}(B').
\]
Maximizing $Q$ over these nested feasible sets proves both budget
monotonicity claims.
\end{proof}

\subsection{Relationship between ICR and ACR}
\label{app:proofs_bg}

\subsubsection{Proof of Proposition~\ref{prop:bg_dominance}}

\begin{proof}
Let $B=\sum_i b_i$. Every $\pi\in\mathcal F_{\mathrm{ICR}}(\mathbf b)$
satisfies $C(\pi)=\sum_i c_{i,\pi_i}\leq\sum_i b_i=B$. Hence
\[
\mathcal F_{\mathrm{ICR}}(\mathbf b)\subseteq\mathcal F_{\mathrm{ACR}}(B),
\qquad V_{\mathrm{ICR}}(\mathbf b)\leq V_{\mathrm{ACR}}(B).
\]
If an ACR oracle model assignment is also ICR-feasible, it attains
$V_{\mathrm{ACR}}(B)$ in the ICR feasible set, giving equality.
Conversely, if the optimal values are equal, any ICR oracle model assignment
is ACR-feasible and attains $V_{\mathrm{ACR}}(B)$. It is therefore an
ACR oracle satisfying all per-query budget constraints.
\end{proof}

\subsubsection{Proof of Proposition~\ref{prop:bg_allocation}}

\begin{proof}
Let
\[
\mathcal B(B)=\left\{\mathbf b\in\mathbb R_{\geq0}^N:
\sum_i b_i\leq B,\ \mathcal F_{\mathrm{ICR}}(\mathbf b)\neq\varnothing\right\}.
\]
For every $\mathbf b\in\mathcal B(B)$, an ICR-feasible model assignment has
$C(\pi)\leq\sum_i b_i\leq B$. Consequently,
\begin{equation}
V_{\mathrm{ICR}}(\mathbf b)\leq V_{\mathrm{ACR}}(B)
\quad\text{for all }\mathbf b\in\mathcal B(B).
\label{eq:app_bg_allocation_upper}
\end{equation}
Now take an ACR oracle $\pi^\star$ and set
$b_i^\star=c_{i,\pi_i^\star}$. Nonnegative costs and ACR feasibility give
$\mathbf b^\star\in\mathcal B(B)$, while $\pi^\star$ is ICR-feasible
under these budgets. Thus
\begin{equation}
V_{\mathrm{ICR}}(\mathbf b^\star)
\geq Q(\pi^\star)=V_{\mathrm{ACR}}(B).
\label{eq:app_bg_allocation_lower}
\end{equation}
The two bounds show that $\mathbf b^\star$ attains the maximum and that
$\max_{\mathbf b\in\mathcal B(B)}V_{\mathrm{ICR}}(\mathbf b)
=V_{\mathrm{ACR}}(B)$.
\end{proof}

\subsection{Relationship between MCR and ACR}
\label{app:proofs_pg}

\subsubsection{Lagrangian Connection and Weak Duality}

For $\mu\geq0$, the ACR Lagrangian satisfies
\[
\begin{aligned}
\mathcal L_{\mathrm{ACR}}(\pi,\mu;B)
&=Q(\pi)-\mu\bigl(C(\pi)-B\bigr),\\
\max_{\pi\in\Pi}\mathcal L_{\mathrm{ACR}}(\pi,\mu;B)
&=\mu B+V_{\mathrm{MCR}}(N\mu).
\end{aligned}
\]
The factor $N$ follows from $C=N\bar C$: the corresponding MCR cost-penalty coefficient
is $\lambda=N\mu$. For any ACR-feasible $\pi$,
$Q(\pi)\leq\mathcal L_{\mathrm{ACR}}(\pi,\mu;B)$. Maximizing over
feasible model assignments and then taking the infimum over $\mu$ gives
\[
V_{\mathrm{ACR}}(B)\leq D_{\mathrm{ACR}}(B)
:=\inf_{\mu\geq0}\{\mu B+V_{\mathrm{MCR}}(N\mu)\}.
\]

\subsubsection{Proof of Proposition~\ref{prop:pg_optimality}}

\begin{proof}
Let $\pi_\lambda$ be an MCR oracle at $\lambda\geq0$ and set
$B_\lambda=C(\pi_\lambda)$. MCR optimality implies, for every $\pi\in\Pi$,
\begin{equation}
Q(\pi)\leq Q(\pi_\lambda)
+\frac{\lambda}{N}\bigl[C(\pi)-C(\pi_\lambda)\bigr].
\label{eq:app_pg_optimality_ineq}
\end{equation}
If $C(\pi)\leq B_\lambda$, the last term is nonpositive. Since
$\pi_\lambda$ itself is feasible at $B_\lambda$, it attains the ACR
optimum: $V_{\mathrm{ACR}}(B_\lambda)=Q(\pi_\lambda)$.
\end{proof}

\subsubsection{Proof of Proposition~\ref{prop:pg_recoverability}}

\begin{proof}
Write $q^\star=Q(\pi^\star)$ and $c^\star=\bar C(\pi^\star)$.
For any $\lambda\geq0$,
\[
\begin{aligned}
\pi^\star\in\arg\max_{\pi\in\Pi}
\bigl[Q(\pi)-\lambda\bar C(\pi)\bigr]
\quad\Longleftrightarrow\quad
Q(\pi)-q^\star\leq\lambda\bigl[\bar C(\pi)-c^\star\bigr]
\quad\text{for all }\pi\in\Pi.
\end{aligned}
\]
This is Eq.~\eqref{eq:pg_support_condition}. Geometrically, it says that
the line $q=q^\star+\lambda(c-c^\star)$ supports the attainable set from
above at $(c^\star,q^\star)$.

Model assignments with $\bar C(\pi)>c^\star$ impose lower bounds on $\lambda$;
those with $\bar C(\pi)<c^\star$ impose upper bounds. Define
\begin{equation}
\lambda_{\min}=\max\left\{0,\,
\max_{\pi:\bar C(\pi)>c^\star}
\frac{Q(\pi)-q^\star}{\bar C(\pi)-c^\star}\right\},
\label{eq:app_pg_lambda_min}
\end{equation}
\begin{equation}
\lambda_{\max}=\min_{\pi:\bar C(\pi)<c^\star}
\frac{q^\star-Q(\pi)}{c^\star-\bar C(\pi)}.
\label{eq:app_pg_lambda_max}
\end{equation}
We use $\max\varnothing=-\infty$ and $\min\varnothing=+\infty$.
A model assignment with $\bar C(\pi)=c^\star$ is feasible under the original
shared budget $B$, so ACR optimality already gives $Q(\pi)\leq q^\star$.
It imposes no additional restriction. Thus a finite nonnegative
supporting cost-penalty coefficient exists exactly when
\begin{equation}
\lambda_{\min}\leq\lambda_{\max}.
\label{eq:pg_interval}
\end{equation}
All finite $\lambda\in[\lambda_{\min},\lambda_{\max}]$ then make
$\pi^\star$ MCR-optimal. Recoverability here means membership in the
argmax; a prescribed tie-breaking rule need not select this particular
model assignment at an endpoint of the interval.
\end{proof}

\subsubsection{Strong Duality and Budget Matching}

Suppose $\pi^\star$ is ACR-feasible and satisfies
Eq.~\eqref{eq:pg_saddle} for some $\mu^\star\geq0$: it maximizes
$Q(\pi)-\mu^\star C(\pi)$ and
$\mu^\star[B-C(\pi^\star)]=0$. Then
\[
Q(\pi^\star)\leq V_{\mathrm{ACR}}(B)
\leq D_{\mathrm{ACR}}(B)
\leq\max_{\pi\in\Pi}\mathcal L_{\mathrm{ACR}}(\pi,\mu^\star;B)
=Q(\pi^\star).
\]
All terms are equal. Hence $\pi^\star$ is ACR-optimal, the duality gap
is zero, and $\pi^\star$ is MCR-optimal at $\lambda=N\mu^\star$.

Conversely, suppose $D_{\mathrm{ACR}}(B)=V_{\mathrm{ACR}}(B)$ and the
dual optimum is attained at $\mu^\star$. For any ACR oracle $\pi^\star$,
\[
V_{\mathrm{ACR}}(B)=Q(\pi^\star)
\leq\mathcal L_{\mathrm{ACR}}(\pi^\star,\mu^\star;B)
\leq\max_{\pi\in\Pi}\mathcal L_{\mathrm{ACR}}(\pi,\mu^\star;B)
=D_{\mathrm{ACR}}(B).
\]
Equality in the first inequality gives complementary slackness;
equality in the second gives Lagrangian optimality. These are precisely
the two conditions in Eq.~\eqref{eq:pg_saddle}.

\subsubsection{Randomized Routing and Expected-Budget Optimality}

Let $\mathcal Z=\{\mathbf z\geq0:\sum_j z_{ij}=1\ \forall i\}$ and set
$Q(\mathbf z)=N^{-1}\sum_{i,j}q_{ij}z_{ij}$ and
$C(\mathbf z)=\sum_{i,j}c_{ij}z_{ij}$.
The expected-budget problem in Eq.~\eqref{eq:pg_randomized} is the LP
relaxation of ACR. For any $\mu\geq0$,
\[
\begin{aligned}
\max_{\mathbf z\in\mathcal Z}
\bigl[Q(\mathbf z)-\mu(C(\mathbf z)-B)\bigr]
&=\mu B+\frac{1}{N}\sum_i\max_j(q_{ij}-N\mu c_{ij})\\
&=\mu B+V_{\mathrm{MCR}}(N\mu).
\end{aligned}
\]
If the LP is feasible, it is bounded, so LP strong duality and dual
attainment give $V_{\mathrm{LP}}(B)=D_{\mathrm{ACR}}(B)$ and an optimal
multiplier $\mu^\star$. For any optimal $\mathbf z^\star$, with
$\lambda^\star=N\mu^\star$,
\[
z_{ij}^\star>0\ \Longrightarrow\
j\in\arg\max_k(q_{ik}-\lambda^\star c_{ik}),\qquad
\mu^\star\bigl[B-C(\mathbf z^\star)\bigr]=0.
\]
Thus randomization is needed only among models tied for maximum
penalized utility.

To see why two deterministic model assignments suffice, let $\pi^-$ and
$\pi^+$ be the minimum- and maximum-cost MCR-optimal model assignments at
$\lambda^\star$, with costs $C^-\leq C^+$. If $\mu^\star>0$, then
$C(\mathbf z^\star)=B$ and $C^-\leq B\leq C^+$. When $C^-<C^+$,
choose $\pi^+$ with probability
\[
t=\frac{B-C^-}{C^+-C^-}
\]
and $\pi^-$ otherwise. Both maximize the same Lagrangian, and the
mixture has expected cost $B$, so it attains $D_{\mathrm{ACR}}(B)$.
If $C^-=C^+$, either model assignment already has cost $B$. If $\mu^\star=0$,
$\pi^-$ is feasible because $C^-\leq C(\mathbf z^\star)\leq B$, and it
maximizes response quality without requiring randomization.
These guarantees concern expected cost; individual realizations need
not satisfy the hard shared budget.

\subsubsection{Verification of Example~\ref{ex:pg_nonrecoverability}}

The four model assignments in the example have outcomes
\[
\begin{array}{c|rrrr}
\pi&(1,1)&(2,1)&(1,2)&(2,2)\\ \hline
C(\pi)&2&3&4&5\\
Q(\pi)&0&0.2&0.5&0.7
\end{array}
\]
At $B=3$, the deterministic ACR oracle is $(2,1)$ with response quality $0.2$.
MCR optimality of this model assignment would require both
$0.4-2\lambda\geq-\lambda$ and $-\lambda\geq1-3\lambda$, or
$\lambda\leq0.4$ and $\lambda\geq0.5$, which is impossible.

Mixing $(1,1)$ and $(1,2)$ with equal probability gives expected cost
$3$ and response quality $0.25$. At $\lambda^\star=0.5$, query 1 uniquely prefers
model 1, while query 2 is indifferent; hence
$V_{\mathrm{MCR}}(0.5)=-0.5$. With $\mu^\star=\lambda^\star/N=0.25$,
the dual upper bound is
\[
\mu^\star B+V_{\mathrm{MCR}}(N\mu^\star)
=0.25\times3-0.5=0.25.
\]
The mixture attains this bound, proving expected-budget optimality and
a deterministic duality gap of $0.25-0.20=0.05$. Its realization $(1,2)$
costs $4>B$, illustrating why this improvement requires a shared
budget enforced in expectation.

\subsection{Relationship between ICR and MCR}
\label{app:proofs_bp}

\subsubsection{Lagrangian Connection}

Assign a multiplier $\nu_i\geq0$ to each per-query budget constraint.
Then
\[
\mathcal L_{\mathrm{ICR}}(\pi,\boldsymbol\nu;\mathbf b)
=\frac{1}{N}\sum_i(q_{i,\pi_i}-N\nu_i c_{i,\pi_i})
+\sum_i\nu_i b_i.
\]
Maximization over $\Pi$ separates across queries, with query-specific
cost-penalty coefficients $N\nu_i$. Setting every $\nu_i=\lambda/N$ recovers the MCR
objective up to the constant $(\lambda/N)\sum_i b_i$.
This identity alone does not imply feasibility or optimality for the
original per-query budgets.

\subsubsection{Proof of Proposition~\ref{prop:pb_optimality}}

\begin{proof}
Let $\pi_\lambda$ be an MCR oracle and set
$b_i^\lambda=c_{i,\pi_{\lambda,i}}$. This model assignment is ICR-feasible
under $\mathbf b^\lambda$. Every other ICR-feasible $\pi$ satisfies
$C(\pi)\leq\sum_i b_i^\lambda=C(\pi_\lambda)$, so
Eq.~\eqref{eq:app_pg_optimality_ineq} gives $Q(\pi)\leq Q(\pi_\lambda)$.
Therefore $V_{\mathrm{ICR}}(\mathbf b^\lambda)=Q(\pi_\lambda)$.
\end{proof}

\subsubsection{Proof of Proposition~\ref{prop:bp_recoverability}}

\begin{proof}
Let $a_i^\star=\pi_{\mathrm{ICR},i}^\star$. By MCR decomposability, the
prescribed model assignment is MCR-optimal at $\lambda\geq0$ if and only if
every $a_i^\star$ maximizes $q_{ij}-\lambda c_{ij}$. Equivalently,
\begin{equation}
q_{i,a_i^\star}-q_{ij}
\geq\lambda(c_{i,a_i^\star}-c_{ij})\quad\text{for all }i,j.
\label{eq:app_bp_support}
\end{equation}
Necessity also follows by changing any single suboptimal query choice;
sufficiency follows by summing the per-query inequalities.

More expensive alternatives impose lower bounds on $\lambda$, and
cheaper alternatives impose upper bounds. Combining them across all
queries gives
\begin{equation}
\lambda_{\min}=\max\left\{0,\,
\max_{\substack{i,j:\\c_{ij}>c_{i,a_i^\star}}}
\frac{q_{ij}-q_{i,a_i^\star}}{c_{ij}-c_{i,a_i^\star}}\right\},
\label{eq:app_bp_lambda_min}
\end{equation}
\begin{equation}
\lambda_{\max}=\min_{\substack{i,j:\\c_{ij}<c_{i,a_i^\star}}}
\frac{q_{i,a_i^\star}-q_{ij}}{c_{i,a_i^\star}-c_{ij}}.
\label{eq:app_bp_lambda_max}
\end{equation}
As before, $\max\varnothing=-\infty$ and $\min\varnothing=+\infty$.
Equal-cost alternatives are feasible whenever $a_i^\star$ is feasible,
so ICR optimality ensures $q_{ij}\leq q_{i,a_i^\star}$. Thus they impose
no additional condition, and recoverability with a common cost-penalty coefficient is equivalent to
\begin{equation}
\lambda_{\min}\leq\lambda_{\max}.
\label{eq:app_bp_interval}
\end{equation}
For each query, its admissible set $\Lambda_i$ is obtained by imposing
only that query's inequalities. Their intersection is exactly the set
of finite nonnegative cost-penalty coefficients in
$[\lambda_{\min},\lambda_{\max}]$, and may be empty even when every
$\Lambda_i$ is nonempty. As in Proposition~\ref{prop:pg_recoverability},
this characterizes optimality, not model selection under every tie-breaking rule.
\end{proof}

\subsubsection{An Unsupported Single-Query Example}

For the three choices $(c,q)=(1,0),(2,0.4),(3,1)$, ICR at per-query budget $2$
selects the middle model. Supporting this choice requires
\[
0.4-2\lambda\geq-\lambda\quad\Longleftrightarrow\quad\lambda\leq0.4,
\qquad
0.4-2\lambda\geq1-3\lambda\quad\Longleftrightarrow\quad\lambda\geq0.6.
\]
Its admissible interval is empty. Failure of recovery can therefore
occur within a single query, as well as through incompatible nonempty
intervals across queries.

\subsection{Binary Response Quality}
\label{app:proofs_binary}

\subsubsection{Reduction to Binary Choices}

Assume each query has both a correct and an incorrect candidate, and set
\[
c_i^+=\min_{j:q_{ij}=1}c_{ij},\qquad
c_i^-=\min_{j:q_{ij}=0}c_{ij},\qquad
\Delta_i=c_i^+-c_i^->0.
\]
Replacing a model by a cheapest model of the same response quality preserves
response quality and cannot increase cost. It preserves ICR and ACR feasibility
and cannot decrease MCR utility for $\lambda\geq0$. Under cost-minimal
tie-breaking, only these two quality--cost choices need be considered.

Let $z_i\in\{0,1\}$ indicate a correct response and let
$C_0=\sum_i c_i^-$. Then
\[
Q(\mathbf z)=\frac{1}{N}\sum_i z_i,\qquad
C(\mathbf z)=C_0+\sum_i\Delta_i z_i.
\]
For ICR with $b_i\geq c_i^-$, query $i$ is correct exactly when
$c_i^+\leq b_i$. For MCR, the utility gain from a correct response is
$1-\lambda\Delta_i$, so correctness is chosen exactly when
$\lambda\Delta_i<1$; at equality, cost-minimal tie-breaking selects the
incorrect response. Substitution into ACR gives
Eq.~\eqref{eq:binary_g_knapsack}.

\subsubsection{Proof of Proposition~\ref{prop:binary_g_greedy}}

\begin{proof}
Sort the increments as $0<\Delta_{(1)}\leq\cdots\leq\Delta_{(N)}$,
using any fixed order for ties, and set $S_k=\sum_{r=1}^k\Delta_{(r)}$,
with $S_0=0$. For any set of $k$ upgraded queries, write their positions
in this ordering as $r_1<\cdots<r_k$. Since $r_\ell\geq\ell$,
\[
\sum_{\ell=1}^k\Delta_{(r_\ell)}
\geq\sum_{\ell=1}^k\Delta_{(\ell)}=S_k.
\]
This inequality remains valid when increments tie. Therefore $S_k$ is
the minimum additional cost of obtaining $k$ correct responses.

For $B\geq C_0$, define
\[
k^\star(B)=\max\{k\in\{0,\ldots,N\}:S_k\leq B-C_0\}.
\]
The first $k^\star(B)$ upgrades are feasible. Any model assignment with
$k>k^\star(B)$ correct responses costs at least $C_0+S_k>B$, so none
is feasible. This proves $V_{\mathrm{ACR}}(B)=k^\star(B)/N$.
The prefix also has minimum cost among all model assignments attaining this
response quality. Finding $c_i^\pm$ takes $O(NK)$ time, sorting takes
$O(N\log N)$, and scanning the prefix sums takes $O(N)$, giving the
claimed total complexity.
\end{proof}

\subsubsection{Proof of Proposition~\ref{prop:binary_equivalence}}

\begin{proof}
Under the assumptions, $c_i^-=c_0$ and $c_i^+=c_0+\Delta_i$, with
$0<\Delta_{(1)}<\cdots<\Delta_{(N)}$. Upgrading the first $k$ queries
in this ordering gives the operating point
\[
p_k=\left(c_0+\frac{S_k}{N},\frac{k}{N}\right),
\qquad S_k=\sum_{r=1}^k\Delta_{(r)},\quad k=0,\ldots,N.
\]
We show that each formulation attains exactly these points.

For ICR, a uniform feasible per-query budget $b$ upgrades precisely the queries
with $\Delta_i\leq b-c_0$, which form a prefix. Choose $b=c_0$ to
attain $p_0$, or $b=c_0+\Delta_{(k)}$ to attain $p_k$ for $k\geq1$.

For MCR, cost-minimal tie-breaking upgrades precisely the queries with
$\lambda\Delta_i<1$, again a prefix. The point $p_0$ is attained at
$\lambda\geq1/\Delta_{(1)}$, and $p_N$ at $\lambda=0$. For $1\leq k<N$,
any
\[
\frac{1}{\Delta_{(k+1)}}\leq\lambda<\frac{1}{\Delta_{(k)}}
\]
attains $p_k$. Distinct increments make each interval nonempty.

For ACR, Proposition~\ref{prop:binary_g_greedy} shows that every
cost-minimal oracle attains some $p_k$. Conversely, $B=Nc_0+S_k$
attains $p_k$: the first $k$ upgrades fit, while any $k+1$ upgrades
cost more.

Thus all three sets of operating points equal $\{p_0,\ldots,p_N\}$.
Each $p_k$ has the least cost for its response quality, and these minimum costs
strictly increase with $k$, so the induced Pareto quality--cost frontiers coincide.
Model identities can still differ when several models share the same
response quality and minimum cost; the proposition asserts equality of
quality--cost points.
\end{proof}

\subsubsection{Verification of Example~\ref{ex:binary_non_equivalence}}

Here $(c_1^-,c_2^-)=(0,1)$, $(c_1^+,c_2^+)=(2,2.5)$, and
$(\Delta_1,\Delta_2)=(2,1.5)$. The model assignments have outcomes
\[
\begin{array}{c|rrrr}
\pi&(1,1)&(2,1)&(1,2)&(2,2)\\ \hline
C(\pi)&1&3&2.5&4.5\\
Q(\pi)&0&0.5&0.5&1
\end{array}
\]
A uniform ICR per-query budget $b=2.1$ yields $(2,1)$. MCR optimality of this
model assignment would require $\lambda\leq1/2$ for query 1 and
$\lambda\geq2/3$ for query 2, which are incompatible. At $B=3$, the
cost-minimal ACR oracle is $(1,2)$; MCR also selects it at $\lambda=0.6$.

In fact, varying the feasible uniform ICR per-query budget yields exactly the
(average inference cost, response quality) points
\[
\{(0.5,0),(1.5,0.5),(2.25,1)\},
\]
whereas MCR and cost-minimal ACR yield
\[
\{(0.5,0),(1.25,0.5),(2.25,1)\}.
\]
The sets have different minimum costs at response quality $0.5$, so their
Pareto quality--cost frontiers differ.

\subsection{Sensitivity to Prediction Errors}
\label{app:proofs_prediction}

\subsubsection{Proof of Proposition~\ref{prop:error_propagation}}

\begin{proof}
The uniform prediction error bounds and the triangle inequality give,
for every model assignment $\pi$,
\[
|\hat Q(\pi)-Q(\pi)|\leq\epsilon_q,\qquad
|\hat C(\pi)-C(\pi)|\leq N\epsilon_c,\qquad
|\hat{\bar C}(\pi)-\bar C(\pi)|\leq\epsilon_c.
\]
Consequently, with
$U_\lambda=Q-\lambda\bar C$ and
$\hat U_\lambda=\hat Q-\lambda\hat{\bar C}$,
\[
|U_\lambda(\pi)-\hat U_\lambda(\pi)|
\leq\epsilon_q+\lambda\epsilon_c=:\epsilon_U.
\]
Let $\pi^\star$ maximize $U_\lambda$ and let $\hat\pi$ maximize
$\hat U_\lambda$. Then
\[
U_\lambda(\pi^\star)
\leq\hat U_\lambda(\pi^\star)+\epsilon_U
\leq\hat U_\lambda(\hat\pi)+\epsilon_U
\leq U_\lambda(\hat\pi)+2\epsilon_U.
\]
True oracle optimality gives the lower bound, so the MCR regret lies
in $[0,2(\epsilon_q+\lambda\epsilon_c)]$.

For ICR, predicted budget feasibility gives, for every query,
\[
c_{i,\hat\pi_{\mathrm{ICR},i}}
\leq\hat c_{i,\hat\pi_{\mathrm{ICR},i}}+\epsilon_c
\leq b_i+\epsilon_c.
\]
For ACR, predicted budget feasibility and the error bound on total
inference cost give
\[
C(\hat\pi_{\mathrm{ACR}})
\leq\hat C(\hat\pi_{\mathrm{ACR}})+N\epsilon_c
\leq B+N\epsilon_c.
\]
These establish the two budget-violation bounds.
\end{proof}

\subsubsection{Proof of Proposition~\ref{prop:budget_margin}}

\begin{proof}
If $\min_{i,j}|c_{ij}-b_i|>\epsilon_c$, then the perturbation
$|\hat c_{ij}-c_{ij}|\leq\epsilon_c$ cannot change the sign of
$c_{ij}-b_i$. Hence
\[
c_{ij}\leq b_i\quad\Longleftrightarrow\quad\hat c_{ij}\leq b_i
\]
for every pair $(i,j)$, so the ICR feasible sets coincide. Likewise,
$|\hat C(\pi)-C(\pi)|\leq N\epsilon_c$ and
$\min_{\pi\in\Pi}|C(\pi)-B|>N\epsilon_c$ imply
\[
C(\pi)\leq B\quad\Longleftrightarrow\quad\hat C(\pi)\leq B
\]
for every $\pi$, proving equality of the ACR feasible sets.

For either formulation, let $\mathcal F$ be this common nonempty set,
and let $\pi^\star$ and $\hat\pi$ maximize $Q$ and $\hat Q$ over
$\mathcal F$, respectively. Then
\[
Q(\pi^\star)\leq\hat Q(\pi^\star)+\epsilon_q
\leq\hat Q(\hat\pi)+\epsilon_q
\leq Q(\hat\pi)+2\epsilon_q.
\]
Since $\hat\pi\in\mathcal F$, its true response quality cannot exceed the true
oracle value. Thus $0\leq V_{\mathrm R}-Q(\hat\pi_{\mathrm R})
\leq2\epsilon_q$ for $\mathrm R\in\{\mathrm{ICR},\mathrm{ACR}\}$ under
the corresponding margin condition.
\end{proof}

\subsubsection{Verification of Example~\ref{ex:budget_boundary}}

For $(q_{11},c_{11})=(0,0)$ and $(q_{12},c_{12})=(1,b)$ with $b>0$,
the true oracle at per-query budget $b$ selects model 2. Replacing only its
predicted inference cost by $\hat c_{12}=b+\delta$, for any $\delta>0$, excludes
that model and leaves model 1 feasible. The response quality loss is $1$ even
as $\delta\downarrow0$. The same example applies to ACR with $N=1$
and $B=b$, ruling out a uniformly vanishing response quality regret bound based
only on inference cost prediction error.

\subsubsection{Verification of Example~\ref{ex:g_cross_query}}

With $B=1$, the true outcomes and perturbed costs are
\[
\begin{array}{c|rrrr}
\pi&(1,1)&(2,1)&(1,2)&(2,2)\\ \hline
C(\pi)&0&1&1&2\\
Q(\pi)&0&0.5&0.25&0.75\\
\hat C(\pi)&0&1+\delta&1&2+\delta
\end{array}
\]
where only $\hat c_{12}=1+\delta$ differs from the truth, with
$\delta>0$. The true optimum is $(2,1)$, but under predicted inference costs
only $(1,1)$ and $(1,2)$ remain feasible, and $(1,2)$ is optimal.
The model assignments for both queries change, although the prediction error affects
only query 1. The realized response quality falls from $0.5$ to $0.25$, while
the realized total cost remains $1$.

\subsection{Quality--Cost Frontier Invariance under Cost Preference Reparameterization}
\label{app:proofs_frontier}

\subsubsection{Proof of Proposition~\ref{prop:frontier_invariance}}

\begin{proof}
Since $\widetilde\pi_\lambda(x_i)=\pi_{h(\lambda)}(x_i)$ for every
query, the two model assignments have identical true response quality and cost.
Surjectivity of $h:\Lambda\to\Lambda$ therefore gives
\[
\begin{aligned}
\mathcal S_{\widetilde\pi}(\Lambda)
&=\{(\bar C(\pi_{h(\lambda)}),Q(\pi_{h(\lambda)})):
\lambda\in\Lambda\}\\
&=\{(\bar C(\pi_\eta),Q(\pi_\eta)):\eta\in\Lambda\}
=\mathcal S_\pi(\Lambda).
\end{aligned}
\]
Any nAUC functional based on the quality--cost frontier of this set,
with the same construction, normalization, and integration protocol,
consequently has the same value. The equality concerns the complete attainable
sets; it need not hold on an unchanged finite parameter grid, nor
does it imply equality of routing decisions at the same parameter.
\end{proof}

\subsubsection{Proof of Proposition~\ref{prop:affine_cost_reparam}}

\begin{proof}
For each query, substituting
$\widetilde c_{ij}=a\hat c_{ij}+d_i$ gives
\[
\arg\max_j\bigl(\hat q_{ij}-\lambda\widetilde c_{ij}\bigr)
=\arg\max_j\bigl(\hat q_{ij}-a\lambda\hat c_{ij}-\lambda d_i\bigr)
=\arg\max_j\bigl(\hat q_{ij}-a\lambda\hat c_{ij}\bigr),
\]
because $d_i$ does not depend on $j$. Applying the same fixed
model selection rule to the identical argmax sets yields
$\widetilde\pi_\lambda(x_i)=\pi_{a\lambda}(x_i)$, including ties.
Since $a>0$, the map $h(\lambda)=a\lambda$ has inverse $h^{-1}(\eta)=\eta/a$
on $[0,\infty)$. Proposition~\ref{prop:frontier_invariance} then gives
equality of the attainable sets and nAUC values computed from their
quality--cost frontiers.
\end{proof}

\subsubsection{Verification of Example~\ref{ex:frontier_regret}}

For $(q_1,c_1)=(0.5,1)$ and $(q_2,c_2)=(1,2)$, the true utility
difference is $u_2(\lambda)-u_1(\lambda)=0.5-\lambda$.
The router with exact predictions therefore switches at $\lambda=0.5$.
Doubling predicted inference costs changes this difference to $0.5-2\lambda$,
so the second router switches at $\lambda=0.25$.
Both select each model somewhere on $[0,\infty)$ and thus attain the
same true operating-point set $\{(1,0.5),(2,1)\}$.

At $\lambda=0.4$, the true utilities are $u_1=0.1$ and $u_2=0.2$.
The first router selects model 2 and has zero regret. The second
router's predicted utilities are $-0.3$ and $-0.6$, so it selects
model 1 and incurs true regret $0.2-0.1=0.1$. Hence identical
nAUC computed from the quality--cost frontier does not determine regret
at a fixed cost preference.

\subsection{Equivalence and Boundedness of Preference-Integrated Regret}
\label{app:pir_normalization}

Let $s_C=c_{\max}-c_{\min}>0$, with $c_{\min}\leq c_{ij}\leq c_{\max}$,
and normalize true and predicted inference costs using these same bounds:
\[
\widetilde c_{ij}=\frac{c_{ij}-c_{\min}}{s_C},\qquad
\widehat{\widetilde c}_{ij}=\frac{\hat c_{ij}-c_{\min}}{s_C}.
\]
The map and its inverse are
\[
\alpha=\frac{\lambda s_C}{1+\lambda s_C},\qquad
\lambda=\frac{\alpha}{(1-\alpha)s_C}.
\]
They give a bijection between $\lambda\in[0,\infty)$ and
$\alpha\in[0,1)$. At corresponding parameters,
\begin{equation}
\begin{aligned}
U_{ij}^{\mathrm{norm}}(\alpha)
&=(1-\alpha)q_{ij}-\alpha\widetilde c_{ij}\\
&=\frac{q_{ij}-\lambda c_{ij}+\lambda c_{\min}}{1+\lambda s_C}
=\frac{U_{ij}(\lambda)+\lambda c_{\min}}{1+\lambda s_C}.
\end{aligned}
\label{eq:p_utility_equivalence}
\end{equation}
The identical identity holds for predicted utilities. Its denominator
is positive and its additive term is independent of the model, so it
preserves both true and predicted argmax sets. Under a common fixed
tie-breaking rule, routing decisions therefore coincide. This does
not require predicted normalized costs to lie in $[0,1]$; clipping
them could change the argmax sets.

For the common learned choice $j_i$, the additive terms cancel from
regret:
\[
\max_j U_{ij}^{\mathrm{norm}}(\alpha)-U_{i,j_i}^{\mathrm{norm}}(\alpha)
=\frac{\max_j U_{ij}(\lambda)-U_{i,j_i}(\lambda)}{1+\lambda s_C}.
\]
Averaging over queries gives
\[
R_{\mathrm{MCR}}^{\mathrm{norm}}(\alpha)
=\frac{R_{\mathrm{MCR}}(\lambda)}{1+\lambda s_C},\qquad 0\leq\alpha<1.
\]
Since true response qualities and normalized true costs lie in $[0,1]$,
\[
-\alpha\leq U_{ij}^{\mathrm{norm}}(\alpha)\leq1-\alpha,
\qquad 0\leq\alpha\leq1.
\]
The utility range has width $1$, so any selected model has regret in
$[0,1]$. Therefore
\[
0\leq R_{\mathrm{MCR}}^{\mathrm{norm}}(\alpha)\leq1,
\qquad
0\leq\mathrm{PIR}=\int_0^1R_{\mathrm{MCR}}^{\mathrm{norm}}(\alpha)
\,\mathrm d\alpha\leq1.
\]
At $\alpha=1$, the utility is pure negative normalized cost. This
endpoint has no finite $\lambda$ counterpart; its tie-breaking need
not agree with the limit as $\lambda\to\infty$, and its value does
not affect the integral.

Finally, $\mathrm d\alpha=s_C(1+\lambda s_C)^{-2}\,\mathrm d\lambda$
yields the equivalent expression
\[
\mathrm{PIR}
=\int_0^\infty
\frac{s_C R_{\mathrm{MCR}}(\lambda)}{(1+\lambda s_C)^3}
\,\mathrm d\lambda.
\]
Uniform weighting in $\alpha$ thus specifies a particular weighting
of regret in the original cost preference domain.

\clearpage
\section{Experimental Details}
\label{app:experimental_details}

\subsection{Data, Model Pool, and Inference Cost Labels}
\label{app:data_cost_labels}

We use a fixed local release of \texttt{NPULH/LLMRouterBench}, identified by
the archive and source-file checksums supplied with the experimental materials.
For each task--model pair, we use the latest timestamped file within this
archive. Response quality is the published \texttt{score}; responses are neither
regenerated nor regraded. The retained scores are in $\{0,0.5,1\}$, with
half-credit scores occurring only in ArenaHard. Reported mean response quality weights
queries equally, rather than weighting tasks equally.

The financial-cost experiments use the fixed pool in
Table~\ref{tab:appendix_usd_models}, with complete coverage of the ten tasks
in Table~\ref{tab:appendix_usd_split}. Model identifiers retain the versions
recorded in the release. Records are aligned by task, source split, and record
index, with normalized line endings and a whitespace-insensitive prompt
consistency check. Empty prompts, inconsistent coverage, invalid scores,
negative or nonfinite costs, and incomplete matrices are rejected.

The resulting dataset contains 12,446 unique prompts.
\begin{table}[htbp]
\centering
\small
\caption{Candidate models for financial-cost experiments, in the column order
used to resolve otherwise unresolved ties.}
\label{tab:appendix_usd_models}
\begin{tabular}{rlrl}
\toprule
Index & Release identifier & Index & Release identifier \\
\midrule
1 & \texttt{claude-sonnet-4} & 7 & \texttt{gpt-5} \\
2 & \texttt{deepseek-v3-0324} & 8 & \texttt{qwen3-235b-a22b-2507} \\
3 & \texttt{deepseek-v3.1-terminus} & 9 & \texttt{qwen3-235b-a22b-thinking-2507} \\
4 & \texttt{deepseek-r1-0528} & 10 & \texttt{glm-4.6} \\
5 & \texttt{gemini-2.5-flash} & 11 & \texttt{kimi-k2-0905} \\
6 & \texttt{gemini-2.5-pro} & 12 & \texttt{intern-s1} \\
\bottomrule
\end{tabular}
\end{table}

\begin{table}[htbp]
\centering
\small
\caption{Financial-cost dataset and shared data split. Source split names refer
to LLMRouterBench; the last three columns are our experimental partitions.}
\label{tab:appendix_usd_split}
\begin{tabular}{llrrr}
\toprule
Task & Source split & Train & Validation & Test \\
\midrule
AIME & hybrid & 20 & 11 & 29 \\
ArenaHard & test & 242 & 58 & 450 \\
GPQA & test & 56 & 10 & 132 \\
HLE & test & 710 & 181 & 1,267 \\
LiveCodeBench & test & 332 & 83 & 640 \\
LiveMathBench & test & 36 & 7 & 78 \\
MMLU-Pro & test\_3000 & 958 & 249 & 1,793 \\
SimpleQA & test & 1,376 & 338 & 2,612 \\
SWE-bench & verified & 162 & 34 & 304 \\
TAU2 & test & 90 & 25 & 163 \\
\midrule
Total & & 3,982 & 996 & 7,468 \\
\bottomrule
\end{tabular}
\end{table}

We shuffle the retained queries with seed 42 and allocate the first 40\%
(4,978 queries) to a development pool. A prompt-grouped 80:20 split of that
pool, with seed 2026, yields 3,982 training and 996 validation queries; the
remaining 7,468 queries form the test set. The split is not task-stratified,
and the three prompt sets are disjoint. All five training seeds
$\{42,43,44,45,46\}$ and both encoders share these partitions. The validation
set is reserved but is not used for hyperparameter selection or early stopping
in the reported runs.

\paragraph{Financial costs.}
We use the published per-query USD costs, retaining every positive label.
Of 2,224 initially zero labels, 649 are repaired: 537 from token counts and
112 from positive-cost medians. For token-based repair, input and output
prices are fitted by least squares without an intercept, using at least
20 positive-cost records for the same model and task, or the same model
across tasks if the first fit is unavailable or invalid. Only finite,
nonnegative coefficients with positive sum are accepted. If token-based
repair fails for a record with response or token evidence, we use the
positive-cost median for its model--task pair, then its model, then the
whole dataset. Zero-cost records without useful responses or token evidence
remain zero.
Both repair statistics and the common scale are computed before splitting
the dataset. Normalized costs are $c=C/S_{\mathrm{USD}}$, where
$S_{\mathrm{USD}}=1.37602$ USD is the maximum retained cost across all models
and queries. These fitted repair rates are empirical label corrections.
Financial costs, budgets, and inference cost prediction errors are recovered by multiplying by
$S_{\mathrm{USD}}$.

\paragraph{Energy consumption and carbon emissions.}
The supplementary resource experiments use a separate 16-model pool and
2,931 queries from AIME, ArenaHard, GPQA, LiveCodeBench, LiveMathBench, and
MMLU-Pro. We retain only queries with valid scores and positive integer
completion-token counts for all 16 models. The same splitting procedure gives
937 training, 235 validation, and 1,759 test queries. Energy consumption labels equal
completion tokens times a model-specific joule-per-output-token coefficient;
the supplied model-pool configuration records the coefficients, measurement
sources, and proxy mappings. Thus these labels estimate output-generation
energy consumption and exclude prefill. The common scale is
$S_E=126316.32493232614$ J. Carbon labels use $E/9000$ grams of
$\mathrm{CO}_2$ equivalent, corresponding to 400 g/kWh, and share the
normalized predictions and model assignments with energy consumption.

\subsection{Router Implementations}
\label{app:router_implementations}

Each method produces query--model response quality predictions $\widehat q_{ij}$ and
raw inference cost predictions $\widehat c^{\mathrm{raw}}_{ij}$. For the main routing
curves, budget grids, and prediction error metrics, we clip each cost column
to that model's training-label minimum and maximum. PIR and the cost-rescaling
experiment use the saved raw inference cost predictions. There is no common clipping
step for response quality. The implementations below adapt the named methods to this
two-output interface; each method supplies its own inference cost estimator.
Here $d$ is the query-embedding dimension and $K$ is the number of models.

\paragraph{CarrotRouter.}
We use the CARROT nearest-neighbor plug-in with 40 cosine neighbors and
uniform weights. Response quality and inference cost are predicted by separate neighborhood
averages; cost labels are standardized per model and transformed back after
prediction. The text encoder and cost targets are replaced by those used
throughout our experiments.

\paragraph{MLP.}
Response quality and inference cost use independent networks. Each applies a linear
$d\!\to\!d/4\!\to\!d$ reconstruction followed by
$d\!\to\!256\!\to\!128\!\to\!K$, with ReLU hidden activations and linear
outputs. Both branches minimize mean squared error (MSE).

\paragraph{kNN.}
We average the labels of 300 Euclidean neighbors using weights proportional
to $1/(d_{\mathrm{NN}}+10^{-8})$. If any neighbor has distance at most
$10^{-12}$, only these zero-distance neighbors receive weight, equally.
Response quality and inference cost share the same neighbors and weights.

\paragraph{GraphRouter.}
Each query forms an independent star graph with one query node and $K$
model-description nodes, with directed query-to-model edges. Two 256-unit
GCN layers with ReLU produce node features. A
$512\!\to\!256\!\to\!2$ edge head predicts response quality and inference cost from the
concatenated endpoints, trained with equally weighted MSE. This adaptation
uses separate query graphs rather than a single heterogeneous graph over
the dataset.

\paragraph{SaveRouter.}
We use \texttt{FixedKSparseRouter}, acquiring four model outcomes per training
query from the offline labels. Response quality combines ridge priors, shrunk
group means, and TF--IDF residuals; cost uses group--model means of acquired
feedback, falling back to the model mean when a group is unobserved.
An entirely unobserved model receives 1.05 times the largest known model
mean cost. Routing then uses the common decision layer. The estimator uses
sparse feedback, but the common cost-clipping bounds still use the complete
training cost matrix. SaveRouter also uses full prompt text for TF--IDF.

\paragraph{UniRoute.}
We use LearnedMap with ten $k$-means clusters of training query embeddings.
Each model is represented by its mean error and cost in each cluster.
A query-to-cluster network with two 128-unit hidden layers, batch
normalization, ReLU, and a softmax output predicts cluster probabilities.
Response quality is one minus the probability-weighted cluster error; cost is the
same weighted average of cluster costs. Training minimizes binary
cross-entropy (BCE) on predicted error, without a separate cost loss.
The candidate pool remains fixed.

\paragraph{EmbedLLM.}
The implementation uses 256-dimensional query projections and learned model
vectors. Their inner product plus a model bias gives the response quality logit.
An independent factorization gives a linear inference cost prediction. The joint loss
is response quality BCE, evaluated on logits, plus cost MSE with unit weight.

\paragraph{MIRT.}
Response quality is $\sigma(a_i^\top\theta_j-b_i)$ in 25 latent dimensions.
Model-description embeddings are linearly mapped to $\theta_j$; query
embeddings determine $b_i$ and, through a softplus, $a_i$.
A separate network with the same parameterization predicts normalized cost.
The response quality and inference cost branches use BCE and MSE, respectively; both outputs
are sigmoidal.

\subsection{Text Representations and Training}
\label{app:training_details}

The main encoder, \texttt{Qwen/Qwen3-Embedding-0.6B}, produces
1,024-dimensional embeddings using last-nonpadding-token pooling and
$\ell_2$ normalization, without a retrieval instruction.
For the 71 prompts in the financial-cost dataset exceeding 32,768 tokens, we encode
nonoverlapping chunks of at most 32,768 tokens, average their normalized
vectors weighted by token count, and normalize again. Energy-dataset inputs
fit within one chunk.

We use \texttt{sentence-transformers/all-MiniLM-L6-v2} as the alternative
encoder in the supplementary experiments in Appendix~D.2.
It produces 384-dimensional embeddings using attention-mask mean pooling
and $\ell_2$ normalization, with inputs truncated to 256 tokens.

Both encoders are frozen; query and model-description embeddings use the
same encoder. Consequently, the encoder comparison also changes the amount
of prompt text retained.

\begin{table}[htbp]
\centering
\small
\caption{Neural-router training settings. All methods use Adam. Batch sizes
count queries (graphs for GraphRouter); separate branches each receive the
stated number of epochs.}
\label{tab:appendix_training}
\begin{tabular}{lrrrl}
\toprule
Method & Learning rate & Batch size & Epochs & Objective \\
\midrule
MLP & $10^{-3}$ & 2,048 & 20 & MSE per branch \\
GraphRouter & $10^{-3}$ & 1,024 & 10 & Joint MSE \\
UniRoute & $5\times10^{-3}$ & 64 & 5 & Error BCE \\
EmbedLLM & $10^{-3}$ & 2,048 & 30 & Quality BCE + cost MSE \\
MIRT & $10^{-3}$ & 512 & 10 & Quality BCE; cost MSE \\
\bottomrule
\end{tabular}
\end{table}

Adam uses $(\beta_1,\beta_2)=(0.9,0.999)$, $\epsilon=10^{-8}$, and zero
weight decay. Training uses float32 on CPU with four intra-operation threads,
without a learning-rate schedule, gradient clipping, or early stopping.
The final epoch is used. MIRT performs a separate optimizer step for each
model column within a query batch. CarrotRouter and kNN require no gradient
training. Hyperparameters are shared across encoders and resource types.

SaveRouter uses shrinkage 40, ridge penalties 10 for the prior and 200 for
the residual, residual multiplier 2, and acquisition parameter $\beta=0.35$.
Its automatic grouping first fits a task-label classifier on training
embeddings; if training accuracy is below 0.8, it uses MiniBatchKMeans with
$\min(32,\max(4,\operatorname{round}(\sqrt{n}/2)))$ groups, where $n$ is
the training size. Test groups are predicted without test task labels.
Residual features concatenate word 1--2-grams and character-within-word
3--5-grams, each capped at 30,000 TF--IDF features, with minimum document
frequencies 2 and 3, respectively. The complete fixed configurations accompany
the implementation.

\clearpage
\section{Routing and Evaluation Implementation}
\label{app:routing_evaluation}

\subsection{Decision Procedures}
\label{app:decision_procedures}

Let $N$ be the test-batch size and $K$ the number of candidate models.
Inference costs and budgets below use the common normalized units defined in
Appendix~\ref{app:data_cost_labels}. Unless specified otherwise,
$\widehat c$ denotes the clipped inference cost prediction. Each reported learned
route assigns one model to every query whenever a complete model assignment is
returned. Routing decisions use predictions; true labels are used for evaluation
and for the explicitly identified oracles.

\paragraph{MCR and ICR.}
MCR selects $\arg\max_j(\widehat q_{ij}-\lambda\widehat c_{ij})$.
Exact utility ties favor lower predicted cost, then the lower model index.
At per-query budget $b$, ICR selects the highest predicted response quality among
models satisfying $\widehat c_{ij}\le b$, breaking response quality ties by model
index. If this set is empty, ICR selects the model with minimum predicted
cost, again breaking ties by index. This fallback still incurs the selected
model's true cost and response quality; the reported protocol has no abstention.

\paragraph{ACR.}
For an average budget per query $\beta$ (shared budget $N\beta$),
the reported model assignment
solves the predicted integer problem to a certified objective tolerance:
\begin{equation}
\max_{w\in\{0,1\}^{N\times K}}
\frac{1}{N}\sum_{i,j}\widehat q_{ij}w_{ij}
\quad\text{subject to}\quad
\sum_jw_{ij}=1\ (i=1,\ldots,N),\qquad
\sum_{i,j}\widehat c_{ij}w_{ij}\le N\beta.
\label{eq:appendix_integer_acr}
\end{equation}
For each query, we sort candidates by increasing cost, decreasing response quality,
and model index, retain the best candidate at each cost, and remove dominated
and collinear interior points to form the upper concave hull.
The LP relaxation starts at each query's cheapest hull vertex and takes
upgrades in decreasing order of $\Delta\widehat q/\Delta\widehat c$,
the marginal quality gain per unit of additional cost.
A stable sort resolves equal slopes. At most one boundary upgrade is
fractional, giving the LP optimum and an upper bound on the response quality of integer model assignments.

The initial integer model assignment keeps the complete upgrades and discards
the fractional boundary upgrade. Local repair tests affordable upgrades up to
96 positions beyond the prefix, and removing one of the last 96 completed
upgrades to fund a longer prefix, respecting upgrade precedence.
We also compare feasible ICR model assignments and the cheapest model assignment as
integer witnesses. Let $L$ be the best feasible predicted mean response quality and
$U$ the available upper bound. If $U-L$ exceeds the tolerance in
Table~\ref{tab:appendix_sweep_settings}, we call
\texttt{scipy.optimize.milp} with $NK$ binary variables, a 0.5-second time
limit, and zero relative MIP gap. A better feasible incumbent updates $L$;
the solver's dual bound can tighten $U$. Solver outputs are converted to
one-hot model assignments and rechecked for budget feasibility. Only results
satisfying the specified gap are accepted; a timeout alone does not certify
a model assignment. Below the minimum predicted batch cost, ACR returns no
complete model assignment. The gap certificate concerns predicted response quality.

Thus the main ACR results and timings use integer model assignments. The LP is
used as a bound and as the true-label reference for AOG and oracle ABU.
The plotted ACR oracle instead uses an exact integer dynamic program:
since $2q_{ij}$ is integral, it maintains the minimum total cost for each
attainable total score. AOG therefore includes the integrality gap between
its fractional reference and a deterministic model assignment.

\subsection{Parameter Sweeps}
\label{app:parameter_sweeps}

The main MCR curves use 150 logarithmically spaced positive values of the
cost-penalty coefficient $\lambda$. Within each study, all methods and seeds share
the range in Table~\ref{tab:appendix_sweep_settings}. Its endpoints are
obtained from positive ratios of response quality to inference cost and hull slopes across the
saved predictions and true-label oracle, extending the smallest and largest
values by factors of $1/10$ and 10. This is an evaluation-grid construction
using the test oracle. Neither $0$ nor $\infty$ is explicitly added.

\begin{table}[htbp]
\centering
\small
\caption{MCR cost-penalty coefficient ranges in normalized cost units and certified ACR tolerances for the gap in mean response quality. Range endpoints are rounded here; the exact grids accompany
the experiments. Timing experiments use tolerance $1/N$ for every study.}
\label{tab:appendix_sweep_settings}
\begin{tabular}{llrrl}
\toprule
Encoder & Resource & $\lambda_{\min}$ & $\lambda_{\max}$ & ACR tolerance \\
\midrule
MiniLM & USD & $4.21954\times10^{-6}$ & $6.87195\times10^8$ & $1/7468$ \\
Qwen & USD & $1.05893\times10^{-7}$ & $6.87195\times10^8$ & $8\times10^{-5}$ \\
MiniLM & Energy & $2.00273\times10^{-7}$ & $1.15766\times10^7$ & $1/1759$ \\
Qwen & Energy & $3.54937\times10^{-7}$ & $1.25218\times10^7$ & $1/1759$ \\
\bottomrule
\end{tabular}
\end{table}

For each seed, let $U_I$ be the union, over all eight methods, of unique
clipped predicted costs. Let $U_A$ be the corresponding union of predicted
batch mean costs attained by ICR at each method's own cost thresholds.
From the sorted union $U_I\cup U_A$, we select
$\min(|U_I|,|U_A|)$ evenly spaced ranks, rounded to the nearest integer and
including both endpoints. ICR and ACR share this grid within a seed.
The grid is neither uniformly spaced in budget value nor restricted to
budgets feasible for every method; it can differ across seeds and encoders.

PIR uses exact cost preference intervals on $\alpha\in[0,1]$, and the
cost-rescaling experiment enumerates the complete switching intervals on
$\lambda\in[0,\infty)$ using raw predictions. Neither uses the 150-point
grid as an approximation to the full sweep. The separate timing grids have
50 points: logarithmically spaced for MCR, and rank-sampled for ICR/ACR
after restricting the shared budget pool to the interval from the largest
method-specific minimum batch cost to the largest method-specific cost of
a cheapest model assignment that maximizes response quality. All methods are batch-feasible
in this timing interval, although some can already be saturated.

\subsection{Metrics and Aggregation}
\label{app:metric_implementation}

\paragraph{PIR.}
Let $c_{\min}=\min_{i,j}c_{ij}$ and
$R=\max_{i,j}c_{ij}-c_{\min}>0$ on the true test matrix. Set
$c'=(c-c_{\min})/R$ and
$\widehat c'=(\widehat c^{\mathrm{raw}}-c_{\min})/R$, without clipping
the transformed predictions. Define
$u_{ij}(\alpha)=(1-\alpha)q_{ij}-\alpha c'_{ij}$ and let
$\widehat a_i(\alpha)$ maximize the corresponding predicted utility. Then
\begin{equation}
\mathrm{PIR}=\frac{1}{N}\sum_i\int_0^1
\left[\max_j u_{ij}(\alpha)-u_{i,\widehat a_i(\alpha)}(\alpha)\right]
\,\mathrm d\alpha.
\label{eq:appendix_pir}
\end{equation}
We integrate the true oracle and predicted model selection on their exact winning
intervals. Utility is affine on each such interval, so interval width times
midpoint utility gives its exact integral. Identical predicted lines are
resolved by model index; isolated ties have zero measure.
For $\alpha<1$, the equivalent cost-penalty coefficient for raw inference costs is
$\lambda=\alpha/[(1-\alpha)R]$. PIR therefore uses a uniform distribution
over $\alpha$, independently of the log-spaced main-curve grid and its
cost clipping.

\paragraph{nAUC.}
For each seed and routing formulation, an observed point is its true
batch mean cost and response quality, $(x,y)$. We retain all complete model assignments,
including those that violate the true budget. At identical costs, the main
evaluation first averages response quality. After sorting these pooled points, its
quality--cost frontier is the right-continuous step function
$F(x)=\max_{x_k\le x}y_k$, with value zero below the first observed cost and
constant continuation beyond the last. With $[a,b]$ the smallest interval
containing all finite observed costs from the eight methods and the oracle,
\begin{equation}
\mathrm{nAUC}=\frac{1}{b-a}\int_a^b F(x)\,\mathrm dx.
\label{eq:appendix_nauc}
\end{equation}
Integration sums rectangle areas; there is no linear interpolation or
convexification, and no normalization by oracle area. The cumulative maximum
removes the effect of dominated pooled points. Averaging duplicate costs
can differ from the strict attainable quality--cost frontier; the complete raw-cost
rescaling experiment instead takes the maximum response quality at duplicate costs.
These two conventions are kept distinct. Displayed curves use cost bins of
width $10^{-4}$ in normalized units, averaging within each seed before
averaging available seeds; these bins do not enter nAUC computation.

\paragraph{ICR metrics.}
At per-query budget $b$, define the truly feasible-query set
$E_b=\{i:\min_jc_{ij}\le b\}$ and the successfully routed subset
$F_b=\{i\in E_b:c_{i,a_i}\le b\}$, where $a_i$ is the selected model,
including a cheapest-model fallback. The implemented metrics are
\begin{equation}
\mathrm{IBVR}(b)=\frac{|E_b\setminus F_b|}{|E_b|},
\qquad
\mathrm{IBVM}(b)=\frac{1}{|E_b|}\sum_{i\in E_b}(c_{i,a_i}-b)_+.
\label{eq:appendix_icr_violations}
\end{equation}
\begin{equation}
\begin{aligned}
\mathrm{FQR}(b)&=\frac{1}{|F_b|}\sum_{i\in F_b}
\left(\max_{j:c_{ij}\le b}q_{ij}-q_{i,a_i}\right),\\
\mathrm{FSE}(b)&=\frac{1}{|E_b|K}\sum_{i\in E_b}\sum_j
\left|\mathbf{1}\{\widehat c_{ij}\le b\}
-\mathbf{1}\{c_{ij}\le b\}\right|.
\end{aligned}
\label{eq:appendix_icr_quality}
\end{equation}
Here $(z)_+=\max(z,0)$. A metric with an empty denominator is undefined.
Queries with no truly feasible model are excluded from these four
diagnostics; quality--cost curves still average over all $N$ queries.
Fallback model selections are evaluated by the same formulas, with no zero-cost
or zero-quality abstention placeholder.

\paragraph{ACR metrics.}
For a complete model assignment, let $\bar c$ and $\bar q$ denote its true mean
cost and response quality, and let $Q^*_{\mathrm{LP}}(\beta)$ be the true-label LP
optimum under an average budget per query $\beta$. We compute
\begin{equation}
\mathrm{AOG}(\beta)=Q^*_{\mathrm{LP}}(\beta)-\bar q,
\qquad
\mathrm{ABV}(\beta)=(\bar c-\beta)_+,
\qquad
\mathrm{ABU}(\beta)=\bar c/\beta.
\label{eq:appendix_acr_metrics}
\end{equation}
AOG is defined only when the true oracle is feasible and $\bar c\le\beta$;
ABU requires $\beta>0$. True-budget violations make AOG undefined but
remain in ABV and ABU. Without a complete model assignment all three are
undefined. ABV is a per-query mean excess; total batch excess is
$N\,\mathrm{ABV}$.

\paragraph{Aggregation and numerical comparisons.}
Within a seed, budget-dependent diagnostics are arithmetic means over their
defined grid points. They are not integrals in budget, and different
methods can have different valid sets, especially for AOG and FQR.
These conditional means must be read together with feasibility violations
and coverage. PIR and nAUC are first computed separately for each seed.
All reported seed summaries use the mean and sample standard deviation
over five seeds. Prediction MAE and RMSE pool all query--model pairs before
seed aggregation; inference cost prediction errors use clipped predictions.

Routing decisions and metrics use float64. Tie comparisons use exact equality,
and metric feasibility uses $c\le b$ or $\bar c\le\beta$ without an added
tolerance. Floating-point guards inside model assignment construction do not
relax these evaluation thresholds. MILP uses the default primal and integer
feasibility tolerances of SciPy 1.15.3's HiGHS 1.8.0; the explicitly set
objective-gap tolerances are given above. Exact PIR interval coverage is
checked to absolute tolerance $10^{-12}$.

\subsection{Computational Environment and Timing}
\label{app:environment_timing}

The experimental host has two Intel Xeon Gold 6530 processors (64 physical
cores in total), approximately 252 GiB RAM, and NVIDIA A800 80 GiB GPUs.
Router training and decision evaluation use CPU. MiniLM encoding uses CPU;
Qwen encoding uses CUDA bfloat16 and stores float32 features. Core versions
are Python 3.10.12, NumPy 2.2.6, SciPy 1.15.3, pandas 2.3.3,
PyTorch 2.8.0, scikit-learn 1.6.1, PyTorch Geometric 2.7.0,
Transformers 4.57.6, sentence-transformers 5.7.0, and SaveRouter 0.1.0.
Dependency locks accompany the experiments.

Timing is serial on logical CPU 0, with numerical-library thread pools
restricted to one thread. For each method and seed, every routing formulation
receives one full-sweep warm-up. Six timed rounds use the six permutations
of the three modes; method order is randomized by seed. We measure wall
time with \texttt{perf\_counter\_ns}, divide each 50-point sweep time by 50,
average the six rounds within a seed, then report the mean and sample
standard deviation across seeds.

Each timed sweep starts from predictions already in memory and includes
fresh decision preprocessing: utility evaluation, ICR event construction,
or ACR hull/witness construction and integer solving, including any MILP
calls. It also includes materializing a full float64 $N\times K$ one-hot
model assignment matrix at every operating point. Encoding, predictor inference, grid
construction, file I/O, metric computation, and correctness checks are
outside the timer. The batch sizes are $7468\times12$ for financial cost
and $1759\times16$ for energy consumption. Reported runtime is amortized decision time
per operating point for the whole batch.

\clearpage
\section{Additional Experimental Results}
\label{app:additional_experiments}

\subsection{Detailed Results of Energy-Based Routing}
\label{app:energy_results}

This subsection supplements the energy-based routing experiment
in Section~\ref{sec:energy_experiments} with complete routing
curves and numerical results. The evaluation uses 16 candidate
open-weight LLMs, 937 training queries, 235 validation queries,
and 1,759 test queries. The eight learned routing methods are
evaluated across five random seeds (42--46), with the same
underlying response quality and energy consumption predictors shared across
MCR, ICR, and ACR. These experiments use
\texttt{Qwen/Qwen3-Embedding-0.6B} as the frozen encoder.

Energy consumption is estimated using the model-specific or proxy
measurement coefficients described in
Section~\ref{sec:energy_experiments}. The corresponding operational
carbon emissions are calculated assuming a fixed electricity
carbon intensity of $400\,\mathrm{gCO_2e/kWh}$. Under this
assumption, an energy consumption of $E$ joules corresponds to
$E/9000$ grams of carbon dioxide equivalent. Carbon-emission
quantities are therefore reported alongside their energy consumption
counterparts, rather than treated as independent routing results.
All tabulated results are reported as mean $\pm$ standard
deviation across the five seeds.

\paragraph{Response Quality and Energy Consumption.}

\begin{figure}[!htbp]
    \centering
    \includegraphics[width=\linewidth]
        {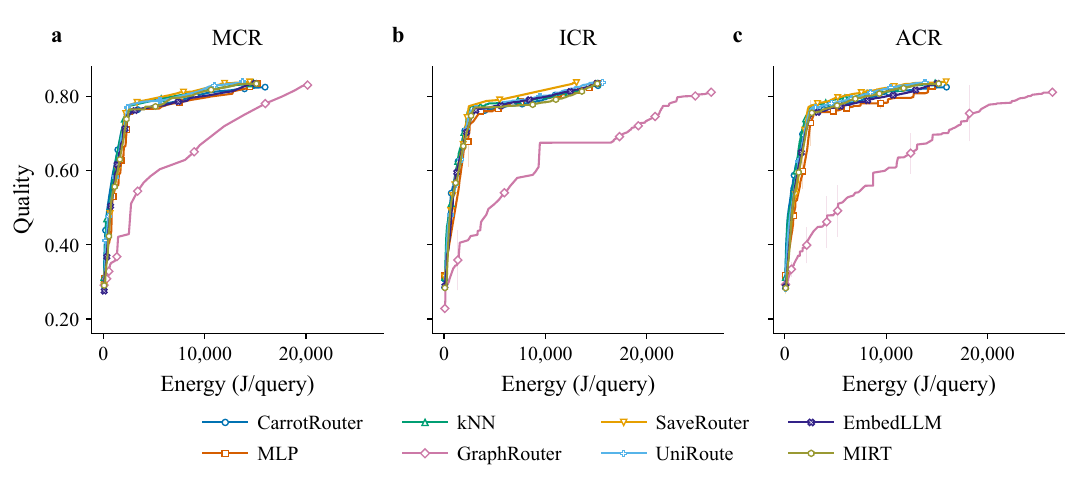}
    \caption{\textbf{Trade-offs between response quality and energy consumption of learned
    routing methods.}
    \textbf{a}, MCR.
    \textbf{b}, ICR.
    \textbf{c}, ACR.
    The horizontal axis shows average estimated energy
    consumption in joules per query, and the vertical axis shows
    average response quality.
    For each seed, operating points with identical realized
    costs are consolidated and then grouped into bins of
    width $10^{-4}$ on the normalized cost scale.
    The displayed curves and variability bands are based on
    observed data, with equal weighting across the available
    seeds in each bin.
    AUC values are computed from the unbinned per-seed
    curves using the union-range integration protocol, and
    need not equal the area under the displayed mean curves.}
    \label{fig:appendix_energy_router_frontier}
\end{figure}

Figure~\ref{fig:appendix_energy_router_frontier} presents the
complete curves of response quality against energy consumption of the eight learned routing
methods under the three formulations. Most methods achieve
relatively similar response quality levels over the observed energy consumption
range, whereas GraphRouter generally requires substantially
more estimated energy consumption to attain comparable response quality.
As in the financial-cost experiments, these curves describe
attainable operating points rather than compliance with
prescribed cost preferences or budgets.

\paragraph{Prediction Performance.}

Table~\ref{tab:appendix_energy_prediction} reports the response quality,
energy consumption and carbon-emission prediction errors over all test
query--model pairs. Prediction errors use the original response quality
predictions and clipped inference cost predictions, as in the financial-cost
experiments. The prediction results are shared across the three
routing formulations; no separate prediction error table is
required for each formulation.

\begin{table}[!htbp]
    \centering
    \small
    \caption{\textbf{Prediction performance in energy-based routing.}
    MAE and RMSE are computed over all test query--model pairs.
    Energy consumption and carbon-emission prediction errors are expressed in joules
    and grams of carbon dioxide equivalent, respectively.
    Bold values indicate the lowest mean error for each metric.}
    \label{tab:appendix_energy_prediction}
    \renewcommand{\arraystretch}{1.10}
    \setlength{\tabcolsep}{4pt}
    \resizebox{\linewidth}{!}{%
    \begin{tabular}{lcccccc}
        \toprule
        \textbf{Method} &
        \shortstack{\textbf{Quality MAE}$\downarrow$} &
        \shortstack{\textbf{Energy MAE}(J) $\downarrow$} &
        \shortstack{\textbf{Carbon MAE}($\mathrm{gCO_2e}$) $\downarrow$} &
        \shortstack{\textbf{Quality RMSE}$\downarrow$} &
        \shortstack{\textbf{Energy RMSE}(J) $\downarrow$} &
        \shortstack{\textbf{Carbon RMSE}($\mathrm{gCO_2e}$) $\downarrow$} \\
        \midrule
        CarrotRouter & $0.3534 \pm 0.0000$ & $\mathbf{2899.11 \pm 0.00}$ & $\mathbf{0.322123 \pm 0.000000}$ & $\mathbf{0.4157 \pm 0.0000}$ & $7280.79 \pm 0.00$ & $0.808977 \pm 0.000000$ \\
        MLP & $0.3597 \pm 0.0019$ & $2976.38 \pm 88.58$ & $0.330709 \pm 0.009842$ & $0.4536 \pm 0.0049$ & $7356.15 \pm 104.54$ & $0.817350 \pm 0.011615$ \\
        kNN & $0.3772 \pm 0.0000$ & $3151.49 \pm 0.00$ & $0.350166 \pm 0.000000$ & $0.4264 \pm 0.0000$ & $7695.87 \pm 0.00$ & $0.855097 \pm 0.000000$ \\
        GraphRouter & $0.4805 \pm 0.0019$ & $4656.50 \pm 536.65$ & $0.517389 \pm 0.059628$ & $0.4897 \pm 0.0022$ & $11804.60 \pm 452.87$ & $1.311622 \pm 0.050319$ \\
        SaveRouter & $0.3602 \pm 0.0035$ & $3129.55 \pm 26.57$ & $0.347727 \pm 0.002952$ & $0.4297 \pm 0.0029$ & $7824.73 \pm 20.21$ & $0.869415 \pm 0.002245$ \\
        UniRoute & $0.3532 \pm 0.0027$ & $3089.92 \pm 95.78$ & $0.343324 \pm 0.010642$ & $0.4197 \pm 0.0024$ & $7880.86 \pm 256.41$ & $0.875651 \pm 0.028490$ \\
        EmbedLLM & $0.3757 \pm 0.0007$ & $2926.12 \pm 17.22$ & $0.325125 \pm 0.001913$ & $0.4352 \pm 0.0004$ & $\mathbf{7077.39 \pm 20.56}$ & $\mathbf{0.786376 \pm 0.002285}$ \\
        MIRT & $\mathbf{0.3498 \pm 0.0011}$ & $3961.21 \pm 56.21$ & $0.440135 \pm 0.006246$ & $0.4172 \pm 0.0011$ & $8119.37 \pm 48.12$ & $0.902152 \pm 0.005346$ \\
        \bottomrule
    \end{tabular}
    }
\end{table}

\paragraph{MCR Performance.}

Table~\ref{tab:appendix_energy_mcr} reports PIR and nAUC.
PIR is computed by exact integration over the complete normalized
cost preference domain using unclipped inference cost predictions and common
ground-truth min--max bounds. The main nAUC results use the original
cost preference sweep with clipped inference cost predictions. These evaluation
protocols follow those of the financial-cost experiments.

\begin{table}[!htbp]
    \centering
    \small
    \caption{\textbf{Detailed MCR results using energy costs.}
    Results are reported as mean $\pm$ standard deviation
    across five random seeds.
    Bold values indicate the best mean performance among
    learned routing methods. The oracle is included as a reference.}
    \label{tab:appendix_energy_mcr}
    \renewcommand{\arraystretch}{1.10}
    \setlength{\tabcolsep}{4pt}
    \begin{tabular}{lcc}
        \toprule
        \textbf{Method} &
        \textbf{PIR $\downarrow$} &
        \textbf{nAUC $\uparrow$} \\
        \midrule
        CarrotRouter
        & $0.0872 \pm 0.0000$
        & $0.7876 \pm 0.0006$ \\

        MLP
        & $0.0977 \pm 0.0074$
        & $0.7560 \pm 0.0164$ \\

        kNN
        & $0.0812 \pm 0.0000$
        & $\mathbf{0.7921 \pm 0.0007}$ \\

        GraphRouter
        & $0.1520 \pm 0.0095$
        & $0.5704 \pm 0.0971$ \\

        SaveRouter
        & $\mathbf{0.0793 \pm 0.0008}$
        & $0.7913 \pm 0.0029$ \\

        UniRoute
        & $0.0815 \pm 0.0009$
        & $0.7888 \pm 0.0020$ \\

        EmbedLLM
        & $0.0881 \pm 0.0010$
        & $0.7832 \pm 0.0018$ \\

        MIRT
        & $0.0850 \pm 0.0005$
        & $0.7863 \pm 0.0015$ \\

        \midrule
        Oracle
        & $0.0000 \pm 0.0000$
        & $0.9470 \pm 0.0001$ \\
        \bottomrule
    \end{tabular}
\end{table}

\paragraph{ICR Performance.}

Table~\ref{tab:appendix_energy_icr} reports per-query budget
compliance, feasible quality regret, feasibility set error, and
quality--cost frontier performance. Each seed uses the saved budget grid shared
by ICR and ACR. When no candidate satisfies the predicted
per-query budget, the model with the lowest predicted cost
is selected. The per-query budget metrics are evaluated on
queries with at least one truly budget-feasible candidate;
FQR additionally requires the selected model to satisfy the
budget under the reference costs. Each metric is averaged
equally over the budget points at which it is defined.

\begin{table}[!htbp]
    \centering
    \small
    \caption{\textbf{Detailed ICR results using energy costs.}
    IBVM is reported in joules per query and, equivalently,
    grams of carbon dioxide equivalent per query.
    IBVR and FSE are reported as proportions.
    Bold values indicate the best mean performance among
    learned routing methods.}
    \label{tab:appendix_energy_icr}
    \renewcommand{\arraystretch}{1.10}
    \setlength{\tabcolsep}{4pt}
    \resizebox{\linewidth}{!}{%
    \begin{tabular}{lcccccc}
        \toprule
        \textbf{Method} &
        \textbf{IBVR $\downarrow$} &
        \shortstack{\textbf{IBVM}(J) $\downarrow$} &
        \shortstack{\textbf{IBVM}($\mathrm{gCO_2e}$) $\downarrow$} &
        \textbf{FQR $\downarrow$} &
        \textbf{FSE $\downarrow$} &
        \textbf{nAUC $\uparrow$} \\
        \midrule
        CarrotRouter & $\mathbf{0.1190 \pm 0.0021}$ & $290.24 \pm 20.50$ & $0.032249 \pm 0.002278$ & $0.1798 \pm 0.0035$ & $\mathbf{0.1169 \pm 0.0016}$ & $0.7870 \pm 0.0007$ \\
        MLP & $0.5034 \pm 0.0266$ & $1562.77 \pm 218.06$ & $0.173641 \pm 0.024229$ & $\mathbf{0.1497 \pm 0.0330}$ & $0.1891 \pm 0.0238$ & $0.7576 \pm 0.0146$ \\
        kNN & $0.1396 \pm 0.0029$ & $359.49 \pm 20.10$ & $0.039944 \pm 0.002233$ & $0.1763 \pm 0.0039$ & $0.1327 \pm 0.0019$ & $\mathbf{0.7922 \pm 0.0007}$ \\
        GraphRouter & $0.4979 \pm 0.2100$ & $8737.48 \pm 3822.59$ & $0.970831 \pm 0.424732$ & $0.2825 \pm 0.0657$ & $0.2861 \pm 0.0224$ & $0.6117 \pm 0.0265$ \\
        SaveRouter & $0.1575 \pm 0.0154$ & $393.96 \pm 46.80$ & $0.043774 \pm 0.005200$ & $0.1956 \pm 0.0109$ & $0.1215 \pm 0.0027$ & $0.7833 \pm 0.0034$ \\
        UniRoute & $0.1660 \pm 0.0098$ & $430.79 \pm 41.13$ & $0.047865 \pm 0.004570$ & $0.1926 \pm 0.0083$ & $0.1224 \pm 0.0050$ & $0.7896 \pm 0.0037$ \\
        EmbedLLM & $0.2861 \pm 0.0405$ & $472.74 \pm 57.37$ & $0.052527 \pm 0.006375$ & $0.1766 \pm 0.0067$ & $0.1491 \pm 0.0012$ & $0.7875 \pm 0.0011$ \\
        MIRT & $0.1336 \pm 0.0063$ & $\mathbf{286.21 \pm 19.16}$ & $\mathbf{0.031801 \pm 0.002129}$ & $0.2311 \pm 0.0085$ & $0.2460 \pm 0.0104$ & $0.7842 \pm 0.0010$ \\
        \midrule
        Oracle & $0.0000 \pm 0.0000$ & $0.00 \pm 0.00$ & $0.000000 \pm 0.000000$ & $0.0000 \pm 0.0000$ & $0.0000 \pm 0.0000$ & $0.9429 \pm 0.0001$ \\
        \bottomrule
    \end{tabular}
    }
\end{table}

\paragraph{ACR Performance.}

Table~\ref{tab:appendix_energy_acr} reports the allocation quality
gap, aggregate budget violation, budget utilization, and quality--cost frontier
performance. AOG is computed only at operating points satisfying the
shared budget under the reference costs, using the randomized
expected-budget oracle as the response quality reference. ABV and ABU are
computed over allocatable operating points at which the metrics
are defined. The reported ACR oracle quality--cost frontier is obtained through
deterministic integer optimization, as distinct from the
randomized reference used to compute AOG.

Since different methods may satisfy the shared budget at
different sets of operating points, AOG should be interpreted
jointly with ABV and ABU. ABU is a diagnostic ratio and is not
assigned a preferred direction.

\begin{table}[!htbp]
    \centering
    \small
    \caption{\textbf{Detailed ACR results using energy costs.}
    ABV is measured in average-cost units (joules per query
    or grams of carbon dioxide equivalent per query).
    ABU is a ratio, with $1$ indicating full budget utilization
    at a given operating point.
    Bold values indicate the best mean performance among learned
    routing methods, excluding ABU.}
    \label{tab:appendix_energy_acr}
    \renewcommand{\arraystretch}{1.10}
    \setlength{\tabcolsep}{4pt}
    \resizebox{\linewidth}{!}{%
    \begin{tabular}{lccccc}
        \toprule
        \textbf{Method} &
        \textbf{AOG $\downarrow$} &
        \shortstack{\textbf{ABV}(J) $\downarrow$} &
        \shortstack{\textbf{ABV}($\mathrm{gCO_2e}$) $\downarrow$} &
        \textbf{ABU} &
        \textbf{nAUC $\uparrow$} \\
        \midrule
        CarrotRouter & $0.2480 \pm 0.0102$ & $12.27 \pm 1.24$ & $0.001364 \pm 0.000138$ & $0.9607 \pm 0.0025$ & $0.7914 \pm 0.0005$ \\
        MLP & $0.1384 \pm 0.0349$ & $1923.82 \pm 655.04$ & $0.213758 \pm 0.072782$ & $7.3529 \pm 2.3945$ & $0.7610 \pm 0.0156$ \\
        kNN & $0.2530 \pm 0.0097$ & $\mathbf{3.34 \pm 0.10}$ & $\mathbf{0.000371 \pm 0.000011}$ & $0.9220 \pm 0.0020$ & $\mathbf{0.8016 \pm 0.0005}$ \\
        GraphRouter & $0.2168 \pm 0.1475$ & $14517.52 \pm 4875.66$ & $1.613057 \pm 0.541740$ & $8.6016 \pm 4.3611$ & $0.6225 \pm 0.0453$ \\
        SaveRouter & $0.1426 \pm 0.0033$ & $99.39 \pm 17.50$ & $0.011043 \pm 0.001945$ & $1.1766 \pm 0.0723$ & $0.8002 \pm 0.0018$ \\
        UniRoute & $0.3118 \pm 0.0210$ & $231.42 \pm 129.52$ & $0.025713 \pm 0.014392$ & $0.9844 \pm 0.0526$ & $0.7999 \pm 0.0023$ \\
        EmbedLLM & $\mathbf{0.1361 \pm 0.0103}$ & $482.97 \pm 148.05$ & $0.053663 \pm 0.016450$ & $2.6178 \pm 0.3130$ & $0.7886 \pm 0.0016$ \\
        MIRT & $0.2969 \pm 0.0156$ & $29.23 \pm 9.76$ & $0.003248 \pm 0.001085$ & $0.7409 \pm 0.0279$ & $0.7923 \pm 0.0011$ \\
        \midrule
        Oracle & $0.0000 \pm 0.0000$ & $0.00 \pm 0.00$ & $0.000000 \pm 0.000000$ & $0.7446 \pm 0.0323$ & $0.9474 \pm 0.0001$ \\
        \bottomrule
    \end{tabular}
    }
\end{table}

\subsection{Routing Performance with an Alternative Encoder}
\label{app:minilm_results}

To examine whether the main empirical observations depend on the
query encoder, we evaluate the eight routing methods using
\texttt{all-MiniLM-L6-v2} as an alternative to the main encoder,
\texttt{Qwen3-Embedding-0.6B}, in the financial-cost setting.
We retain a pool of 12 candidate LLMs and the same dataset sizes:
3,982 training queries, 996 validation queries, and 7,468 test
queries. MiniLM provides 384-dimensional frozen query representations
with a maximum sequence length of 256 tokens. Longer inputs are
truncated, and the existing frozen features are reused.
For each method and seed, the underlying response quality and inference cost predictions
are shared across MCR, ICR, and ACR.
All tabulated results are reported as mean $\pm$ standard deviation
across five random seeds. Bold values identify the best reported
mean among the learned routing methods for each directional metric.

\IfFileExists{fig/Appendix_minilm_router_frontier.pdf}{%
    \paragraph{Quality--Cost Trade-offs.}
    Figure~\ref{fig:appendix_minilm_router_frontier} presents the
    quality--cost operating curves obtained using MiniLM features.
    \begin{figure}[!htbp]
        \centering
        \includegraphics[width=\linewidth]
            {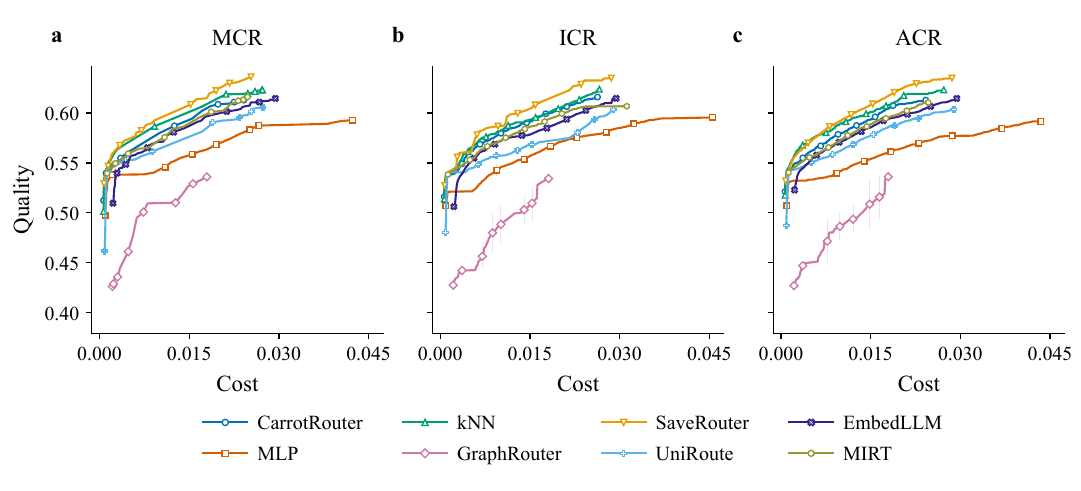}
        \caption{\textbf{Quality--cost trade-offs with the MiniLM encoder.}
        \textbf{a}, MCR. \textbf{b}, ICR. \textbf{c}, ACR.
        The horizontal axis represents average financial cost
        per query, and the vertical axis represents average response
        quality. Within each seed, operating points with identical
        realized costs are consolidated and subsequently grouped into
        bins of width $10^{-4}$ on the normalized cost scale.
        Displayed curves and variability bands use observed data only,
        with equal weighting across the available seeds in each bin.
        AUC is computed from the unbinned per-seed curves using the
        union-range integration protocol rather than directly from the
        displayed mean curves.}
        \label{fig:appendix_minilm_router_frontier}
    \end{figure}
}{}

\paragraph{Prediction Performance.}
Table~\ref{tab:appendix_minilm_prediction} reports the prediction
errors over all test query--model pairs, using the original response quality
predictions and clipped inference cost predictions. UniRoute achieves the lowest
response quality MAE ($0.3446$), SaveRouter the lowest response quality RMSE ($0.4155$),
and CarrotRouter the lowest cost MAE and RMSE ($0.008726$ and $0.025498$
USD, respectively). Thus, no learned method achieves the lowest error
across all four prediction metrics.

\begin{table}[!htbp]
    \centering
    \small
    \caption{\textbf{Prediction performance with the MiniLM encoder.} Financial cost prediction errors are expressed in USD. Results are reported over five seeds.}
    \label{tab:appendix_minilm_prediction}
    \renewcommand{\arraystretch}{1.10}
    \setlength{\tabcolsep}{4pt}
    \resizebox{\linewidth}{!}{%
    \begin{tabular}{lcccc}
        \toprule
        \textbf{Method} & \textbf{Quality MAE $\downarrow$} & \shortstack{\textbf{Cost MAE (USD)}$\downarrow$} & \textbf{Quality RMSE $\downarrow$} & \shortstack{\textbf{Cost RMSE (USD)}$\downarrow$} \\
        \midrule
        CarrotRouter & $0.3474 \pm 0.0000$ & $\mathbf{0.008726 \pm 0.000000}$ & $0.4177 \pm 0.0000$ & $\mathbf{0.025498 \pm 0.000000}$ \\
        MLP & $0.3814 \pm 0.0016$ & $0.011641 \pm 0.000180$ & $0.4393 \pm 0.0010$ & $0.030041 \pm 0.000187$ \\
        kNN & $0.3746 \pm 0.0000$ & $0.009897 \pm 0.000000$ & $0.4230 \pm 0.0000$ & $0.027435 \pm 0.000000$ \\
        GraphRouter & $0.3762 \pm 0.0014$ & $0.020089 \pm 0.004856$ & $0.4303 \pm 0.0004$ & $0.042128 \pm 0.001133$ \\
        SaveRouter & $0.3498 \pm 0.0015$ & $0.009658 \pm 0.000117$ & $\mathbf{0.4155 \pm 0.0004}$ & $0.027815 \pm 0.000051$ \\
        UniRoute & $\mathbf{0.3446 \pm 0.0019}$ & $0.014274 \pm 0.000559$ & $0.4202 \pm 0.0013$ & $0.036248 \pm 0.000764$ \\
        EmbedLLM & $0.3542 \pm 0.0003$ & $0.011842 \pm 0.000060$ & $0.4214 \pm 0.0001$ & $0.026957 \pm 0.000025$ \\
        MIRT & $0.3478 \pm 0.0038$ & $0.018188 \pm 0.000188$ & $0.4230 \pm 0.0020$ & $0.035433 \pm 0.000271$ \\
        \bottomrule
    \end{tabular}
    }
\end{table}

\paragraph{MCR Performance.}
Table~\ref{tab:appendix_minilm_mcr} reports PIR and nAUC.
PIR is computed by exact integration over the normalized cost preference
domain $\alpha\in[0,1]$, using unclipped inference cost predictions and
common ground-truth min--max normalization bounds. The reported nAUC
uses the realized operating points from the original cost preference sweep
with clipped inference cost predictions.
SaveRouter achieves the lowest PIR ($0.1016$) and the highest nAUC
($0.5975$). Although kNN has a higher response quality MAE than UniRoute,
it achieves the second-lowest PIR ($0.1066$).
Prediction accuracy, attainable quality--cost frontier performance, and
routing decision quality under a specified cost preference thus measure distinct aspects
of routing performance. Differences in preprocessing and
the weighting of cost preferences should be taken into account when
interpreting these comparisons.

\begin{table}[!htbp]
    \centering
    \small
    \caption{\textbf{Detailed MCR results with the MiniLM encoder.}
    Results are reported as mean $\pm$ standard deviation
    across five random seeds.
    Bold values indicate the best mean performance
    among learned routing methods.}
    \label{tab:appendix_minilm_mcr}
    \renewcommand{\arraystretch}{1.10}
    \setlength{\tabcolsep}{4pt}
    \begin{tabular}{lcc}
        \toprule
        \textbf{Method} &
        \textbf{PIR $\downarrow$} &
        \textbf{nAUC $\uparrow$} \\
        \midrule
        CarrotRouter
        & $0.1109 \pm 0.0000$
        & $0.5875 \pm 0.0062$ \\

        MLP
        & $0.1317 \pm 0.0012$
        & $0.5507 \pm 0.0049$ \\

        kNN
        & $0.1066 \pm 0.0000$
        & $0.5938 \pm 0.0072$ \\

        GraphRouter
        & $0.1622 \pm 0.0084$
        & $0.4332 \pm 0.0216$ \\

        SaveRouter
        & $\mathbf{0.1016 \pm 0.0009}$
        & $\mathbf{0.5975 \pm 0.0087}$ \\

        UniRoute
        & $0.1176 \pm 0.0013$
        & $0.5658 \pm 0.0090$ \\

        EmbedLLM
        & $0.1144 \pm 0.0007$
        & $0.5556 \pm 0.0153$ \\

        MIRT
        & $0.1121 \pm 0.0021$
        & $0.5734 \pm 0.0094$ \\

        \midrule
        Oracle
        & $0.0000 \pm 0.0000$
        & $0.8169 \pm 0.0009$ \\
        \bottomrule
    \end{tabular}
\end{table}

\paragraph{ICR Performance.}
Table~\ref{tab:appendix_minilm_icr} reports per-query budget compliance,
feasible quality regret, feasibility set error, and quality--cost frontier performance.
Each seed uses its saved budget grid shared by ICR and ACR. When no
candidate satisfies the predicted per-query budget, the model with
the lowest predicted cost is selected. The ICR-specific metrics are
computed on queries with at least one truly feasible candidate, with
FQR additionally restricted to decisions satisfying the true budget.
Metrics are averaged equally over the budget points at which they
are defined.

CarrotRouter achieves the lowest IBVR ($0.0916$), IBVM ($0.000726$ USD),
and FSE ($0.1062$). SaveRouter achieves the lowest FQR ($0.1669$) and
the highest nAUC ($0.5959$), but has a higher IBVR ($0.1023$) than
CarrotRouter. Hence, the method with the strongest reported quality--cost frontier
performance is not necessarily the most reliable at enforcing per-query budgets.

\begin{table}[!htbp]
    \centering
    \small
    \caption{\textbf{Detailed ICR results with the MiniLM encoder.} IBVR and FSE are proportions, and IBVM is expressed in USD per query. Results are reported over five seeds; the oracle is included as a reference.}
    \label{tab:appendix_minilm_icr}
    \renewcommand{\arraystretch}{1.10}
    \setlength{\tabcolsep}{4pt}
    \begin{tabular}{lccccc}
        \toprule
        \textbf{Method} & \textbf{IBVR $\downarrow$} & \shortstack{\textbf{IBVM (USD)}$\downarrow$} & \textbf{FQR $\downarrow$} & \textbf{FSE $\downarrow$} & \textbf{nAUC $\uparrow$} \\
        \midrule
        CarrotRouter & $\mathbf{0.0916 \pm 0.0012}$ & $\mathbf{0.000726 \pm 0.000036}$ & $0.1773 \pm 0.0015$ & $\mathbf{0.1062 \pm 0.0029}$ & $0.5889 \pm 0.0070$ \\
        MLP & $0.1225 \pm 0.0370$ & $0.001348 \pm 0.000267$ & $0.1955 \pm 0.0048$ & $0.1713 \pm 0.0105$ & $0.5546 \pm 0.0104$ \\
        kNN & $0.1002 \pm 0.0014$ & $0.000950 \pm 0.000068$ & $0.1783 \pm 0.0010$ & $0.1328 \pm 0.0038$ & $0.5934 \pm 0.0078$ \\
        GraphRouter & $0.2710 \pm 0.0902$ & $0.005621 \pm 0.002351$ & $0.3111 \pm 0.0113$ & $0.3969 \pm 0.0685$ & $0.4355 \pm 0.0174$ \\
        SaveRouter & $0.1023 \pm 0.0078$ & $0.001155 \pm 0.000119$ & $\mathbf{0.1669 \pm 0.0023}$ & $0.1134 \pm 0.0048$ & $\mathbf{0.5959 \pm 0.0092}$ \\
        UniRoute & $0.1073 \pm 0.0047$ & $0.001956 \pm 0.000349$ & $0.1991 \pm 0.0023$ & $0.1950 \pm 0.0129$ & $0.5656 \pm 0.0110$ \\
        EmbedLLM & $0.2068 \pm 0.0050$ & $0.001791 \pm 0.000076$ & $0.1937 \pm 0.0055$ & $0.2166 \pm 0.0072$ & $0.5557 \pm 0.0158$ \\
        MIRT & $0.1147 \pm 0.0231$ & $0.002121 \pm 0.000324$ & $0.1930 \pm 0.0256$ & $0.3645 \pm 0.0192$ & $0.5742 \pm 0.0102$ \\
        \midrule
        Oracle & $0.0000 \pm 0.0000$ & $0.000000 \pm 0.000000$ & $0.0000 \pm 0.0000$ & $0.0000 \pm 0.0000$ & $0.8057 \pm 0.0038$ \\
        \bottomrule
    \end{tabular}
\end{table}

\paragraph{ACR Performance.}
Table~\ref{tab:appendix_minilm_acr} reports model assignment performance under a shared budget. AOG is evaluated only at operating points
satisfying the true shared budget, with the randomized expected-budget
oracle as the reference. ABV and ABU are computed over allocatable
budget points at which the respective metrics are defined. The oracle
quality--cost frontier uses deterministic integer optimization.

SaveRouter achieves the lowest reported conditional AOG ($0.2116$)
and the highest nAUC ($0.6023$), but exhibits non-zero ABV. kNN
achieves zero ABV to the reported numerical precision. EmbedLLM
achieves a relatively small conditional AOG ($0.2170$), while its
mean ABU reaches $1.3972$ and its ABV remains non-zero. These results
highlight the importance of interpreting conditional response quality gaps
jointly with budget compliance, particularly because AOG can be
averaged over different feasible budget subsets for different methods.

\begin{table}[!htbp]
    \centering
    \small
    \caption{\textbf{Detailed ACR results with the MiniLM encoder.} AOG is conditional on realized budget compliance. ABV is expressed in USD per query; ABU is a ratio with no preferred direction. Results are reported over five seeds. The oracle is included as a reference.}
    \label{tab:appendix_minilm_acr}
    \renewcommand{\arraystretch}{1.10}
    \setlength{\tabcolsep}{4pt}
    \begin{tabular}{lcccc}
        \toprule
        \textbf{Method} & \textbf{AOG $\downarrow$} & \shortstack{\textbf{ABV (USD)}$\downarrow$} & \textbf{ABU} & \textbf{nAUC $\uparrow$} \\
        \midrule
        CarrotRouter & $0.2209 \pm 0.0014$ & $0.000194 \pm 0.000017$ & $0.9725 \pm 0.0031$ & $0.5895 \pm 0.0057$ \\
        MLP & $0.2726 \pm 0.0050$ & $0.000282 \pm 0.000293$ & $0.8821 \pm 0.0394$ & $0.5525 \pm 0.0051$ \\
        kNN & $0.2298 \pm 0.0019$ & $\mathbf{0.000000 \pm 0.000000}$ & $0.8833 \pm 0.0043$ & $0.5981 \pm 0.0062$ \\
        GraphRouter & $0.3201 \pm 0.0160$ & $0.001680 \pm 0.002049$ & $0.7589 \pm 0.3647$ & $0.4351 \pm 0.0211$ \\
        SaveRouter & $\mathbf{0.2116 \pm 0.0199}$ & $0.000600 \pm 0.000268$ & $1.0167 \pm 0.0346$ & $\mathbf{0.6023 \pm 0.0072}$ \\
        UniRoute & $0.2324 \pm 0.0109$ & $0.000514 \pm 0.000375$ & $1.0496 \pm 0.0790$ & $0.5727 \pm 0.0069$ \\
        EmbedLLM & $0.2170 \pm 0.0048$ & $0.001202 \pm 0.000297$ & $1.3972 \pm 0.0770$ & $0.5578 \pm 0.0148$ \\
        MIRT & $0.2382 \pm 0.0043$ & $0.001492 \pm 0.000966$ & $0.8590 \pm 0.1014$ & $0.5758 \pm 0.0088$ \\
        \midrule
        Oracle & $0.0000 \pm 0.0000$ & $0.000000 \pm 0.000000$ & $0.6378 \pm 0.0280$ & $0.8172 \pm 0.0008$ \\
        \bottomrule
    \end{tabular}
\end{table}

\paragraph{Comparison with the Main Encoder.}
Consistent with the main experiments using Qwen3-Embedding-0.6B,
SaveRouter and kNN rank first and second, respectively, in mean nAUC
across all three routing formulations when using MiniLM. However,
strong performance on the attainable quality--cost frontier does not necessarily translate into
reliable budget compliance. CarrotRouter achieves the lowest individual
budget violation rate with MiniLM, whereas kNN achieves the lowest rate
in the main encoder experiment (Table~\ref{tab:b_routing_results}).
These observations indicate that the distinction between attainable
quality--cost frontier performance and formulation-specific decision quality persists
under different query representations.

This experiment is not
an isolated comparison of embedding quality: the encoders differ in
representation dimensionality and handling of long inputs, and the
reported metrics use the saved experimental parameter grids. We therefore
interpret the results as a robustness check under an alternative
representation setting rather than as evidence of encoder superiority
or a causal estimate of the effect of changing the encoder alone.

\stopcontents[appendices]

\end{document}